%% file: main.tex
\documentclass{article}
\usepackage{ijcai27}

\usepackage{times}
\usepackage{microtype}
\usepackage{soul}
\usepackage{url}
\usepackage[hidelinks]{hyperref}
\usepackage[utf8]{inputenc}
\usepackage[small]{caption}
\usepackage{subcaption}
\usepackage[table]{xcolor}
\usepackage{graphicx}
\usepackage{amsmath}
\usepackage{amssymb}
\usepackage{amsthm}
\usepackage{booktabs}
\usepackage{multirow}
\usepackage{algorithm}
\usepackage{algorithmic}
\usepackage{cuted}
\title{PAVE: Paired Asymmetric Views for Efficient and Unified Medical Image Representation Learning}

\author{
Yiming Ma$^1$\and
Vicky Goh$^{1,2}$\and
Sebastien Ourselin$^1$\And
Michela Antonelli$^1$\\
\affiliations
$^1$School of Biomedical Engineering \& Imaging Sciences, King's College London, United Kingdom\\
$^2$Department of Radiology, Guy's and St Thomas' NHS Foundation Trust, United Kingdom\\
\emails
\{yiming.2.ma, vicky.goh, sebastien.ourselin, michela.antonelli\}@kcl.ac.uk
}

\newcommand{\coderepo}{\mbox{\url{https://github.com/Yiming-M/PAVE}}}

\begin{document}

\maketitle
\pagestyle{plain}
\thispagestyle{plain}

\begin{abstract}
DINOv3's multi-crop recipe makes its continued self-supervised learning (SSL) costly on high-resolution medical images.
We introduce \textbf{PAVE} (\textbf{P}aired \textbf{A}symmetric \textbf{V}iews for \textbf{E}fficient continued SSL), which eliminates local crops and pairs a masked global view with an overlapping full-context view, reusing one grid of teacher patch targets for both.
In the masked view, the student encodes only visible patches, and a lightweight predictor estimates prototype distributions for masked patches.
In the full-context view, the student matches patch predictions to teacher targets interpolated at corresponding grid locations.
Under frozen probing, PAVE significantly outperforms the DINOv3 recipe on all four single-modality benchmarks spanning MRI, CT, ultrasound, and chest X-ray, cutting peak GPU memory by $60\%$ and step time by $22\%$ at $768{\times}768$.
For joint multi-modal adaptation, \textbf{PAVE-MoE} mitigates cross-modal interference by progressively shifting expert routing from modality identity to token content.
Cross-modal anatomical correspondence \emph{emerges} from within-modality SSL losses alone: deep-layer CT routing profiles most closely match their MRI counterparts for 8 of 11 AMOS22 abdominal structures.
Trained jointly on 65 datasets, one PAVE-MoE encoder surpasses four modality-specific PAVE encoders with $47.5\%$ fewer parameters in total, and significantly outperforms the DINOv3 recipe on seven of eight benchmarks, including all six segmentation tasks.
Our code is available at \coderepo.
\end{abstract}

\input{1_introduction/main}

\input{2_related_work/main}
\input{3_method/main}
\input{4_experiment/main}
\begingroup
\widowpenalty=10000
\input{5_conclusion/main}

\par
\endgroup

\section*{Ethical Statement}
We used 64 public datasets under their respective terms and a private MRI cohort with permission for this approved study.
All downstream evaluations use public benchmarks.

\section*{Acknowledgements}
This work was supported by Prostate Cancer UK through a Research Innovation Award (RIA24-ST2-015).

\bibliographystyle{named}
\begingroup
\let\originalbibliography\thebibliography
\renewcommand{\thebibliography}[1]{%
  \originalbibliography{#1}%
  \addtolength{\itemsep}{-1pt}%
}
\bibliography{ref}
\endgroup

\clearpage
\setcounter{table}{0}
\setcounter{figure}{0}
\setcounter{algorithm}{0}
\renewcommand{\thetable}{S\arabic{table}}
\renewcommand{\thefigure}{S\arabic{figure}}
\renewcommand{\thealgorithm}{S\arabic{algorithm}}
\renewcommand{\theHtable}{supp.\arabic{table}}
\renewcommand{\theHfigure}{supp.\arabic{figure}}
\def\theHalgorithm{supp.\arabic{algorithm}}
\input{appendices/main}

\end{document}

%% file: 1_introduction/main.tex
\section{Introduction}\label{sec:intro}

\input{figures/teaser}
\input{1_introduction/1_background_and_motivation}
\input{1_introduction/2_overview_and_contributions}

%% file: figures/teaser.tex
\begin{figure}[!t]
    \centering
        \begingroup
        \setlength{\parskip}{0pt}%
        \def\teaserGap{1.8pt}%
        \def\teaserLabel{14pt}%
        \edef\teaserCell{\the\dimexpr0.210\linewidth\relax}%
        \edef\teaserHeight{\the\dimexpr\teaserCell*2+\teaserGap\relax}%
        \newcommand{\teaserHead}[1]{\makebox[\teaserCell][c]{\footnotesize\textbf{#1}}}%
        \newcommand{\teaserRow}[2]{%
            \noindent
            \parbox[b][\teaserCell][c]{\teaserLabel}{\centering\rotatebox{90}{\footnotesize\textbf{#1}}}%
            \includegraphics[width=\teaserCell,height=\teaserCell]{images/teaser/US_BUSUC/#2.png}\hspace{\teaserGap}%
            \includegraphics[width=\teaserCell,height=\teaserCell]{images/teaser/CT_TotalSegmentatorv2_Heart/#2.png}\hspace{\teaserGap}%
            \includegraphics[width=\teaserCell,height=\teaserCell]{images/teaser/MRI_BraTS23_FLAIR/#2.png}\hspace{\teaserGap}%
            \includegraphics[width=\teaserCell,height=\teaserCell]{images/teaser/X_ray_CHNCXR_0398_1/#2.png}\par
        }%
        \begin{minipage}[b]{\dimexpr\teaserLabel+\teaserCell*4+\teaserGap*3\relax}%
            \noindent
            \hspace{\teaserLabel}%
            \teaserHead{Ultrasound}\hspace{\teaserGap}%
            \teaserHead{CT}\hspace{\teaserGap}%
            \teaserHead{MRI}\hspace{\teaserGap}%
            \teaserHead{X-ray}\par
            \vspace{2.5pt}%
            \offinterlineskip
            \teaserRow{Input}{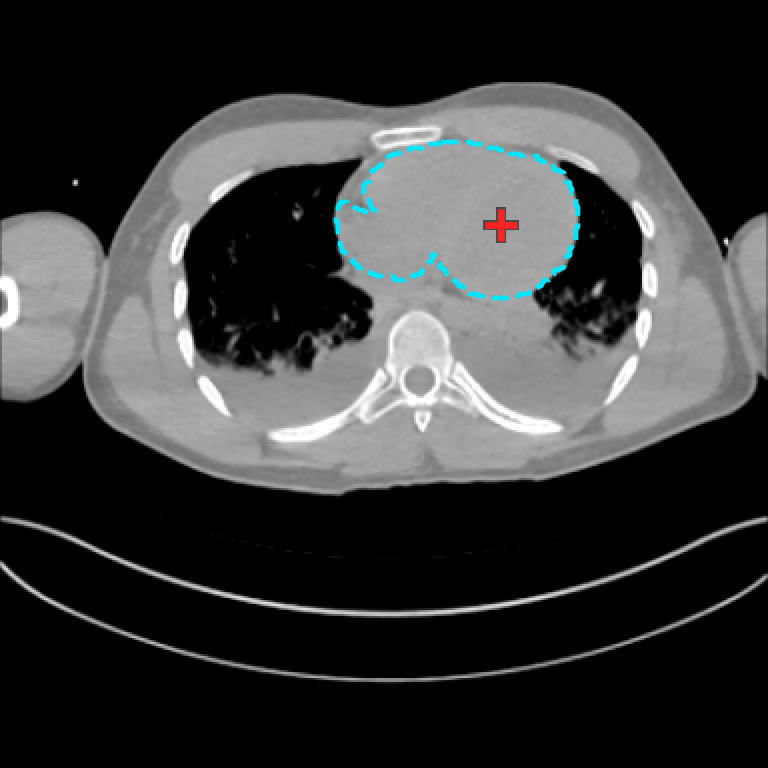}%
            \vspace{\teaserGap}%
            \teaserRow{Unadapted}{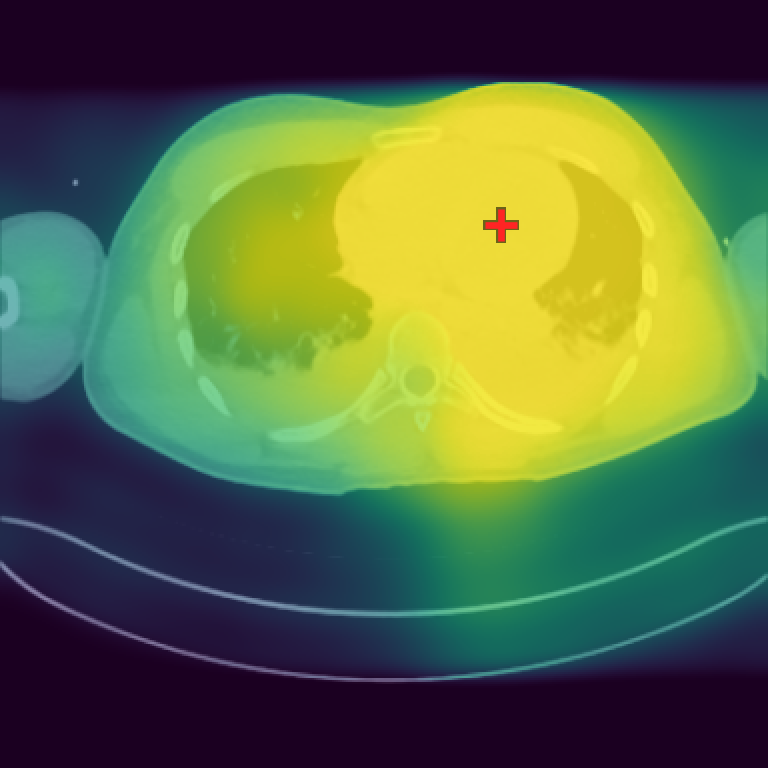}%
            \vspace{\teaserGap}%
            \teaserRow{PAVE}{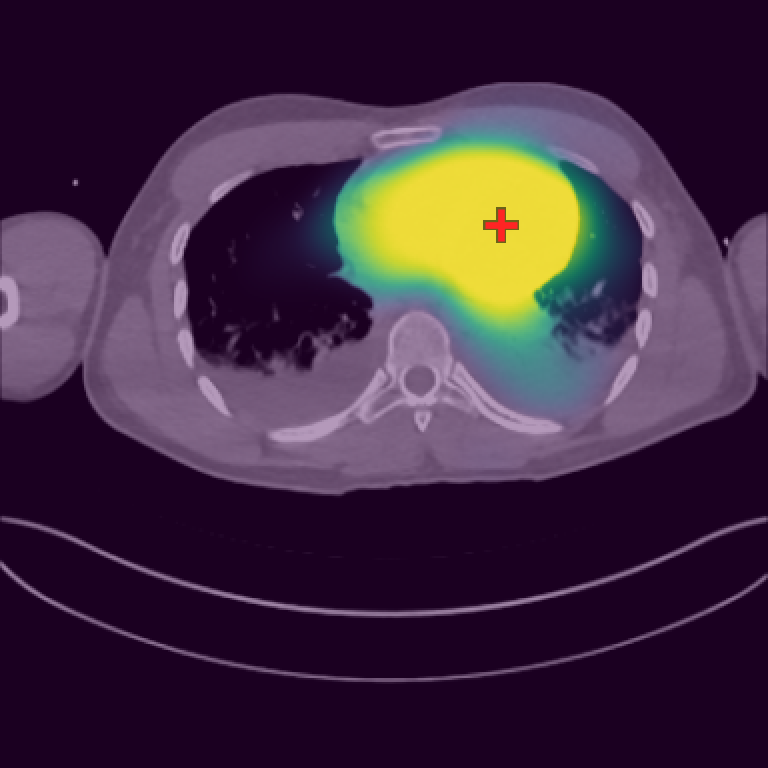}%
        \end{minipage}%
        \hfill
        \begin{minipage}[b]{18pt}%
            \centering\offinterlineskip
            \noindent
            \includegraphics[width=5pt,height=\teaserHeight]{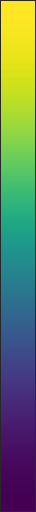}%
            \hspace{1.8pt}%
            \vbox to \teaserHeight{%
                \scriptsize\baselineskip=7pt\lineskip=0pt
                \hbox{0.8}\vfill
                \hbox{0.7}\vfill
                \hbox{0.6}\vfill
                \hbox{0.5}\vfill
                \hbox{0.4}\vfill
                \hbox{0.3}%
            }%
        \end{minipage}%
        \endgroup
    \par
    \caption{
        \textbf{Adapting DINOv3 to four medical imaging modalities with PAVE.}
        For each input image (top), we show patch feature cosine similarity maps from unadapted DINOv3 (middle) and its PAVE-adapted counterpart (bottom). Red crosses indicate query patches, and dashed cyan lines delineate reference contours.
    }
    \label{fig:teaser_similarity}
\end{figure}

%% file: 1_introduction/1_background_and_motivation.tex
DINOv2~\cite{oquab2024dinov2} and DINOv3~\cite{simeoni2025dinov3} learn general-purpose visual representations from web images.
The domain gap between these images and medical scans motivates continued self-supervised learning (SSL) on unlabeled medical data~\cite{li2025meddinov3}.
Figure~\ref{fig:teaser_similarity} compares patch feature similarity maps for the same query patch before and after PAVE adaptation.
Across all four modalities, high-similarity regions align much more tightly with the target lesion or anatomical structure after adaptation (e.g., concentrating sharply within the breast lesion in ultrasound).

Accurate medical image segmentation requires fine-grained spatial representations to delineate anatomical structures and lesion boundaries.
At a fixed patch size, increasing the input resolution provides a finer spatial grid for localization but also increases the number of tokens processed by the encoder.
DINOv3's multi-crop strategy increases this computational cost by processing multiple local crops with two global views.

\input{figures/pave_framework}

A natural first step is to remove the local crops and retain only the two high-resolution global views.
However, even when a global view is partially masked, DINOv3's student encoder processes the full token sequence because masked patches are replaced with learnable \texttt{[MASK]} tokens.
One way to shorten the sequence is to encode only visible patches and delegate the prediction of missing content to a separate predictor~\cite{he2022mae,assran2023ijepa,darcet2025capi}.
While computationally efficient, this approach restricts the spatial context available to the encoder during training.
For instance, masking patches near a lesion boundary may obscure the contrast between the lesion and surrounding tissue.
We therefore seek to complement efficient masked prediction with direct patch-level supervision under the full spatial context available at inference.

%% file: figures/pave_framework.tex
\begin{figure*}[t]
    \centering
    \includegraphics[width=0.90\textwidth]{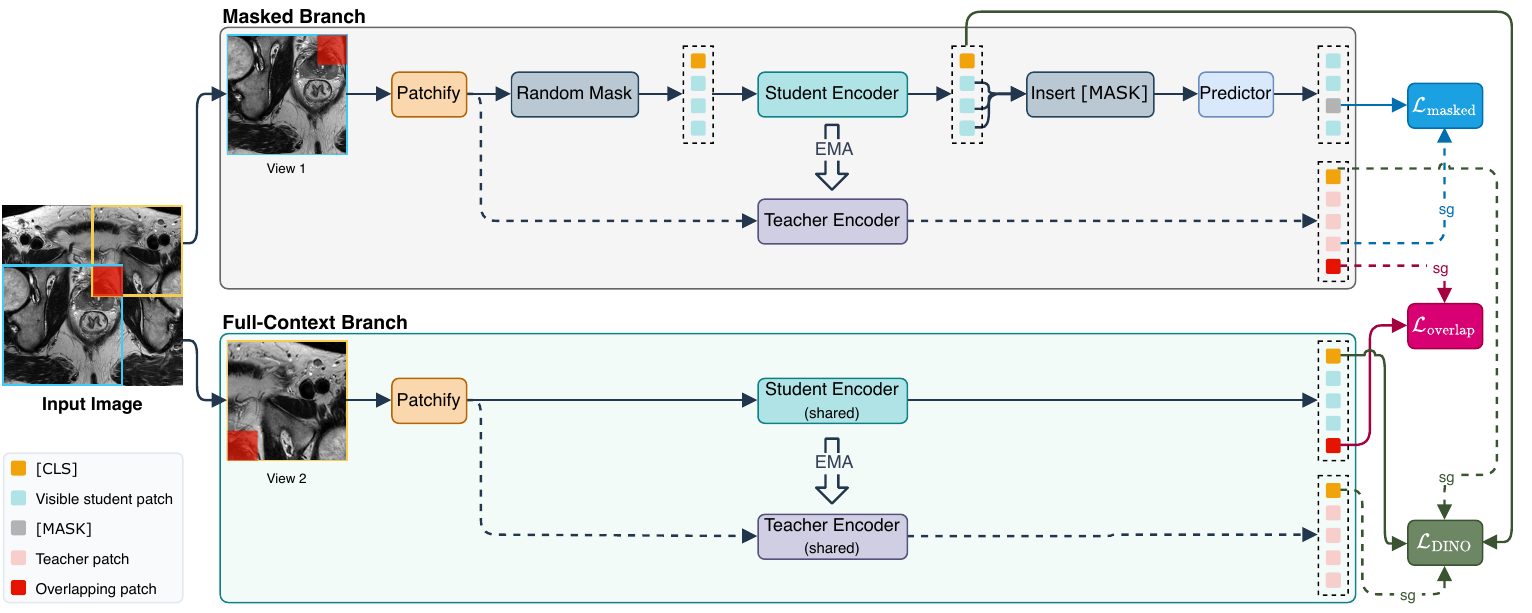}
    \caption{
        \textbf{Overview of the PAVE framework.}
        PAVE operates on two overlapping global views without local crops.
        The \textbf{Masked Branch} (top) performs masked prototype prediction with token dropping ($\mathcal{L}_{\mathrm{masked}}$), while the \textbf{Full-Context Branch} (bottom) aligns corresponding patch representations across views ($\mathcal{L}_{\mathrm{overlap}}$).
        Both branches use symmetric cross-view global distillation ($\mathcal{L}_{\mathrm{DINO}}$).
        $\mathrm{sg}$ denotes stop-gradient.
    }
    \label{fig:pave_framework}
\end{figure*}

%% file: 1_introduction/2_overview_and_contributions.tex
To this end, we introduce \textbf{PAVE} (Fig.~\ref{fig:pave_framework}), which operates on two overlapping global views without local crops.
The key idea is to reuse a single grid of teacher targets for two complementary learning objectives.
Within the masked view, the student encodes only visible patches, and a lightweight predictor learns to recover the teacher's prototype distributions at masked locations.
Across views, we interpolate the same grid of teacher targets to supervise patch predictions at corresponding locations in the unmasked view.
A region hidden from the student in one view can thus receive direct supervision under full spatial context in the other, without an additional teacher forward pass.
Both views also participate in symmetric global self-distillation.

We first adapt DINOv3 separately to magnetic resonance imaging (MRI), computed tomography (CT), ultrasound, and chest X-ray.
On all four benchmarks, PAVE improves frozen-probe scores over DINOv3's multi-crop recipe.
Many medical vision foundation models specialize in a single modality~\cite{jiao2024usfm,pai2025ctfm}.
We thus ask \emph{whether a single encoder trained on a larger, more diverse corpus pooled across modalities can outperform all four modality-specific encoders}.
However, on breast lesion segmentation, pooling all four modalities in a shared dense encoder (PAVE-Dense) lowers Dice from $84.27\%$ to $83.45\%$. More than doubling the encoder's parameter count recovers only $15\%$ of this loss.

These results motivate a closer look at how modalities share parameters.
We introduce \textbf{PAVE-MoE} (Fig.~\ref{fig:pave_moe}), a mixture of experts with hierarchical routing.
The same anatomy can differ substantially in texture and contrast across modalities.
Shallow layers therefore route tokens by modality.
Deeper layers progressively shift to token content, allowing patches that depict the same anatomy to share experts.
Consistent with this design, cross-modal anatomical correspondence \emph{emerges} without anatomical supervision, with deep layers routing CT and MRI patches of the same structure to similar experts even at identical grid coordinates (Sec.~\ref{subsec:exp_ablation}).

In summary, we make three contributions.
\begin{itemize}
    \item \textbf{PAVE} reuses one grid of teacher targets for masked prediction and full-context alignment. Under frozen probing, it significantly outperforms the DINOv3 recipe on all four single-modality benchmarks while reducing peak GPU memory by $60\%$ and step time by $22\%$ at $768{\times}768$.
    \item With hierarchical routing, \textbf{PAVE-MoE} outperforms a parameter-matched dense encoder on all four tasks while activating ${\approx}24\%$ fewer parameters per spatial token.
    It also surpasses all four modality-specific encoders, with significant gains on three tasks.
    One PAVE-MoE encoder uses $47.5\%$ fewer parameters than the four combined.
    \item Trained jointly on 65 datasets, PAVE-MoE significantly outperforms the DINOv3 recipe on seven of eight benchmarks, including all six segmentation tasks. On all four volumetric tasks, it achieves these gains with pointwise probes on frozen 2D slice features.
\end{itemize}

%% file: 2_related_work/main.tex
\section{Related Work}\label{sec:related}

\input{2_related_work/1_self_supervised_vision}
\input{2_related_work/2_medical_foundation_models}
\input{2_related_work/3_multimodal_moe}

%% file: 2_related_work/1_self_supervised_vision.tex
\subsection{Global and Patch-Level Self-Supervision}
\label{subsec:related_ssl}

\input{figures/paradigm_comparison}

DINO~\cite{caron2021dino} distills image-level predictions across crops, and iBOT~\cite{zhou2022ibot} adds masked patch prediction.
Both objectives are retained in DINOv2~\cite{oquab2024dinov2} and DINOv3~\cite{simeoni2025dinov3}.
On natural images, global self-distillation can learn semantic correspondences from just two global crops~\cite{sunagad2026two}.

Given only visible patches, MAE~\cite{he2022mae}, I-JEPA~\cite{assran2023ijepa}, and CAPI~\cite{darcet2025capi} predict pixels, latent features, and cluster assignments for masked regions, respectively.
From a masked view, MOCA~\cite{gidaris2024moca} predicts that view's patch assignments and the mean assignment of the other view.

Cross-view objectives differ in the spatial detail they retain.
Leopart~\cite{ziegler2022leopart} aligns cluster assignments across crops, while PEAC~\cite{zhou2023peac} matches corresponding patches across views of a chest radiograph.
JEM~\cite{seitzer2026scalable} aligns masked and visible patches across crops sampled on a shared patch grid.
ReCoCo~\cite{gutierrez2026recoco} instead matches the mean prototype distributions computed over the overlap in each view.

PAVE reserves cross-view patch supervision for the unmasked student view (Fig.~\ref{fig:paradigm_comparison}).
For each sampled patch in the overlap, we bilinearly interpolate a target from the teacher grid used for same-view masked prediction.

%% file: figures/paradigm_comparison.tex
\begin{figure}[t]
    \centering
    \includegraphics[width=\columnwidth]{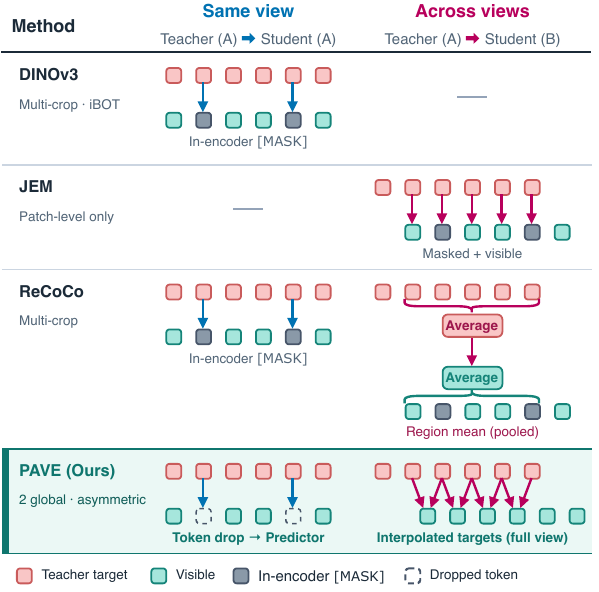}
    \caption{\textbf{Patch-level supervision in SSL.}
    Without local crops, PAVE reuses view A's teacher targets for token-dropped prediction in A and full-context interpolated alignment in B, preserving spatial correspondence.
    Global losses are omitted.}
    \label{fig:paradigm_comparison}
\end{figure}

%% file: 2_related_work/2_medical_foundation_models.tex
\subsection{Medical Vision Foundation Models}
\label{subsec:related_medfm}

USFM~\cite{jiao2024usfm}, CT-FM~\cite{pai2025ctfm}, and BrainSegFounder~\cite{cox2024brainsegfounder} specialize in ultrasound, CT, and brain MRI, respectively.
MedCoSS~\cite{ye2024continual} introduces modalities sequentially, while MerMED-FM~\cite{zhou2026mermed} combines SSL with a memory module across seven modalities.
RAD-DINO~\cite{perezgarcia2025raddino} adapts DINOv2 to chest X-rays and MedDINOv3~\cite{li2025meddinov3} adapts DINOv3 to CT slices, both retaining multi-crop self-distillation.
As released models differ in architecture and training data, we compare PAVE with DINOv3's multi-crop recipe using the same checkpoint, patch size, and corpus.

%% file: 2_related_work/3_multimodal_moe.tex
\subsection{Expert Routing in Vision Transformers}
\label{subsec:related_moe}

V-MoE~\cite{riquelme2021vmoe} routes individual patches to experts, while Mod-Squad~\cite{chen2023modsquad} promotes task specialization.
In vision-language pretraining, EVE~\cite{chen2024eve} switches from hard modality routing in shallow layers to learned top-$k$ routing in deeper layers.
For medical images, DEX~\cite{he2026dex} activates experts per image and distills their knowledge into a shared director.

In PAVE-MoE, shallow routers learn to select one expert pair per modality.
Intermediate routers also consider token content, allowing patches within the same image to select different experts.
Deep routers rely on token content alone.

%% file: 3_method/main.tex
\section{Method}\label{sec:method}


\input{figures/pave_moe}

\input{3_method/1_pave}

\input{tables/main_results}

\input{3_method/2_pave_moe}
\input{3_method/3_extension_to_3d}

%% file: figures/pave_moe.tex
\begin{figure*}[t]
    \centering
    \includegraphics[width=0.90\textwidth]{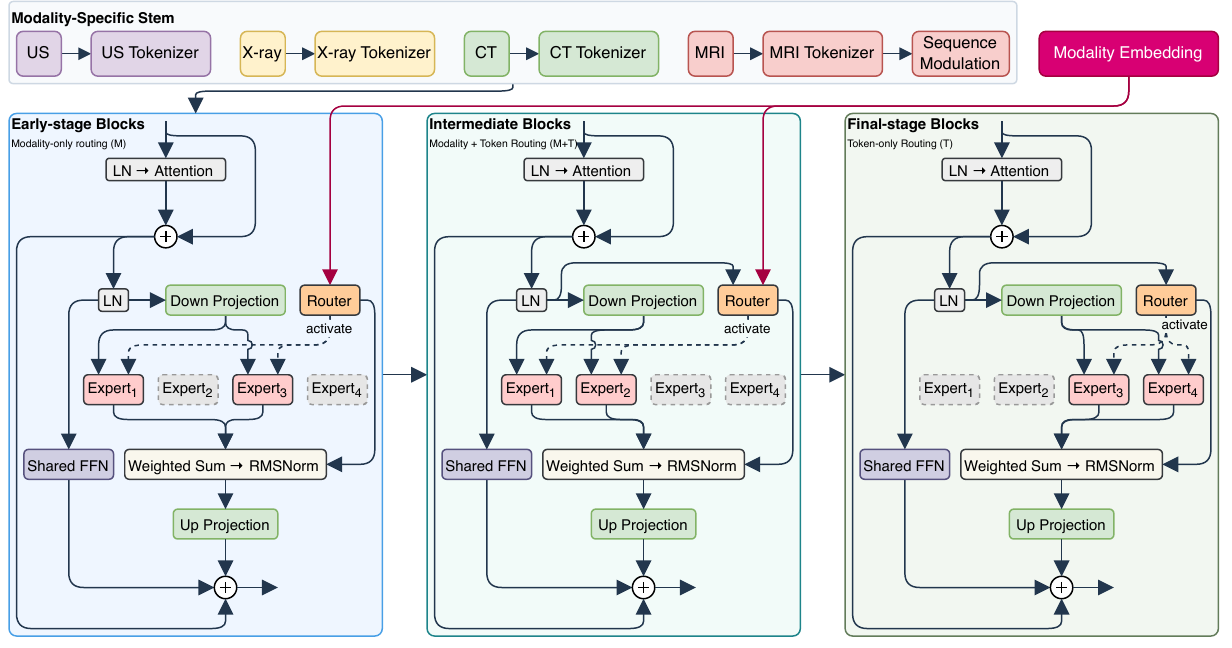}
    \caption{\textbf{Hierarchical routing in PAVE-MoE.}
    Each panel highlights the two experts that augment the shared pretrained FFN for one token.
    Early blocks select one expert pair per modality (M).
    In intermediate blocks, token content can change this pair from patch to patch (M+T).
    Final blocks route by token content alone (T), allowing patches depicting the same anatomical structure to share experts across modalities.}
    \label{fig:pave_moe}
\end{figure*}

%% file: 3_method/1_pave.tex
\subsection{PAVE: Paired Asymmetric Views}\label{subsec:method_pave}

\paragraph{Asymmetric View Encoding.}
PAVE uses two overlapping global views of the same image and no local crops.
We randomly sample and assign the views to a masked branch and a full-context branch, denoting their patch grids by $X^m$ and $X^f$, respectively.
We preserve each crop's aspect ratio and exclude fully padded patches from attention.
In the masked branch, we sample a block mask $\mathcal M$ covering $10\%$--$50\%$ of the valid patches in $X^m$, following DINOv3~\cite{simeoni2025dinov3}.
We drop the masked patches and pass only the visible patches $X_s^m$ to the student $f_\theta$, preserving their original grid coordinates.
The teacher $f_{\bar\theta}$ receives the complete grid $X_t^m=X^m$.
In the full-context branch, both encoders receive the complete grid $X_s^f=X_t^f=X^f$.
For each view $v\in\{m,f\}$, the shared encoders produce \texttt{[CLS]} and patch features
\begin{equation*}
    (z_{\mathrm{cls},s}^v,Z_s^v) = f_\theta(X_s^v), \,
    (z_{\mathrm{cls},t}^v,Z_t^v) = f_{\bar\theta}(X_t^v).
\end{equation*}

\paragraph{Teacher Targets.}
The teacher encoder and global head $\bar h_{\mathrm{cls}}$ track exponential moving averages (EMAs) of their student counterparts.
For each view, $\bar h_{\mathrm{cls}}$ maps $z_{\mathrm{cls},t}^v$ to global logits.
Following CAPI~\cite{darcet2025capi}, we obtain patch logits by applying a separate clustering head $c_\psi$ to detached teacher features $Z_t^v$.
We apply Sinkhorn--Knopp normalization~\cite{caron2020swav} separately to global and patch logits, yielding a global target $Q^v$ for each view and a prototype distribution $q_j^v$ for each valid patch $j$.
We stop gradients through both sets of targets and train $c_\psi$ separately by minimizing cross-entropy against the patch assignments.
Both patch losses use the same full grid of teacher targets $\{q_j^m\}$.
A target at a masked position can thus supervise the missing patch in view $m$ and contribute to an interpolated target for a visible patch in view $f$.

\paragraph{Masked Prototype Prediction.}
After encoding, we restore $Z_s^m$ to the original grid and insert learnable \texttt{[MASK]} tokens at the dropped positions $\mathcal M$.
A six-layer lightweight Transformer predictor $g_\phi$ estimates the missing features.
The head $h_{\mathrm{patch}}^m$ maps them to prototype distributions $p_j^m$.
We match $p_j^m$ to $q_j^m$ at the same position, weighting each patch by its share $w_j(\mathcal M)$ of valid pixels across the masked region,
\begin{equation}
    \textstyle
    \mathcal{L}_{\mathrm{masked}}
    =\sum_{j\in\mathcal M}w_j(\mathcal M)
    \mathcal{L}_{\mathrm{CE}}(q_j^m,p_j^m).
    \label{eq:masked_loss}
\end{equation}

\paragraph{Full-Context Cross-View Alignment.}
In the full-context branch, a separate head $h_{\mathrm{patch}}^f$ maps $Z_s^f$ directly to prototype distributions $p_i^f$, bypassing $g_\phi$.
We align these predictions with the teacher targets from $X_t^m$ without an additional teacher forward pass.
Crop offsets and scale changes can place a patch center in $X_s^f$ between grid points in $X_t^m$.
Let $M^v$ be the affine map from pixel coordinates in view $v$ to the original image plane.
For patch $i$ in $X_s^f$, we map its center $\mathbf{x}_i$ to $X_t^m$ via $T=(M^m)^{-1}M^f$.
Let $\mathbf{u}_i$ denote $T(\mathbf{x}_i)$ expressed in teacher patch-grid coordinates.
We consider only patch centers within the overlap whose four neighbors $\mathcal N(\mathbf{u}_i)$ on the teacher grid are valid.
To bound the cost of alignment, we uniformly sample a set $\mathcal P$ of up to $K_{o}=128$ eligible patch indices per view pair.
For each $i\in\mathcal P$, we bilinearly interpolate the neighboring teacher distributions at $\mathbf u_i$ to obtain
\begin{equation}
    \textstyle
    \tilde q_i^{m\to f}
    =\sum_{j\in\mathcal N(\mathbf{u}_i)}\alpha_{ij}q_j^m,
    \label{eq:bilinear_target}
\end{equation}
where $\alpha_{ij}\geq 0$ and $\sum_j\alpha_{ij}=1$.
For each pair with $\mathcal P\ne\varnothing$, we minimize
\begin{equation}
    \textstyle
    \mathcal L_{\mathrm{overlap}}
    ={|\mathcal P|}^{-1}\sum_{i\in\mathcal P}\mathcal{L}_\mathrm{CE}(\tilde q_i^{m\to f},p_i^f).
    \label{eq:vis_full_loss}
\end{equation}
Since cross-entropy is linear in its target, interpolating teacher distributions is equivalent to supervising the same student prediction $p_i^f$ with the four neighboring teacher targets, each contributing a loss weighted by $\alpha_{ij}$.
Near organ or lesion boundaries, these targets may favor different prototypes, yielding softer supervision (Appendix~\ref{app:subsec_patch_routing}).

\paragraph{Overall Objective.}
The global head $h_{\mathrm{cls}}$, shared across views, predicts $P^v$ from each student \texttt{[CLS]} feature $z_{\mathrm{cls},s}^v$.
Symmetric global distillation matches each prediction to the teacher target from the opposite view, giving
$\mathcal L_{\mathrm{DINO}}= 0.5 ( \mathcal{L}_\mathrm{CE} (Q^m,P^f) + \mathcal{L}_\mathrm{CE} (Q^f,P^m) )$.
The student minimizes
\begin{equation}
    \mathcal L_{\mathrm{PAVE}}=\mathcal L_{\mathrm{DINO}}
    +\lambda_m\mathcal L_{\mathrm{masked}}
    +\lambda_o\mathcal L_{\mathrm{overlap}},
    \label{eq:pave_total}
\end{equation}
where $\lambda_m=0.5$ and $\lambda_o=0.125$.
After adaptation, we retain only the EMA teacher encoder for downstream evaluation.

%% file: tables/main_results.tex
\begin{table*}[t]
    \centering
    \small
    \setlength{\tabcolsep}{4pt}
    \renewcommand{\arraystretch}{1.07}
    \resizebox{\textwidth}{!}{%
    \begin{tabular}{@{}lccccccccc@{}}
        \toprule
        & \multicolumn{2}{c}{MRI (3D Seg)}
        & \multicolumn{2}{c}{CT (3D Seg)}
        & \multicolumn{2}{c}{Ultrasound (2D)}
        & \multicolumn{2}{c}{Chest X-ray (2D)}
        & \\
        \cmidrule(lr){2-3}
        \cmidrule(lr){4-5}
        \cmidrule(lr){6-7}
        \cmidrule(lr){8-9}
        & Cardiac
        & Prostate
        & Abdomen
        & Whole body
        & Breast Seg
        & Breast Cls
        & Infection Seg
        & 14-Finding Cls
        & Avg. \\
        Method
        & ACDC
        & PI-CAI Zone
        & AMOS22
        & TotalSeg v2
        & Pooled
        & BUS-BRA$^\dagger$
        & QaTa-COV19
        & ChestMNIST$^\dagger$
        & Rank $\downarrow$ \\
        \midrule

        \multicolumn{10}{@{}l}{
            \selectfont\textit{Without continued SSL}
        } \\
        Unadapted DINOv3
        & 80.74
        & 89.92
        & 65.03
        & 47.29
        & 78.94
        & 86.10
        & 68.12
        & 76.66
        & 4.00 \\
        \midrule

        \multicolumn{10}{@{}l}{
            \textit{Continued SSL from DINOv3
            (joint training on all four modalities)}
        } \\
        DINOv3 Recipe
        & 81.78
        & 90.88
        & 65.11
        & 55.04
        & 81.71
        & 88.26
        & 72.35
        & \textbf{80.15}
        & 2.75 \\

        PAVE-Dense (Ours)
        & \textbf{82.95}
        & \underline{91.28}
        & \underline{67.55}
        & \underline{58.25}
        & \underline{83.45}
        & \textbf{91.47}
        & \underline{73.04}
        & 79.85
        & \underline{1.88} \\

        \rowcolor{gray!12}
        \textbf{PAVE-MoE (Ours)}
        & \underline{82.58}
        & \textbf{91.41}
        & \textbf{67.97}
        & \textbf{58.79}
        & \textbf{84.87}
        & \underline{91.10}
        & \textbf{73.35}
        & \underline{80.04}
        & \textbf{1.38} \\
        \midrule

        \multicolumn{9}{@{}l}{
            \textit{Performance differences (pp)}
        } & \multicolumn{1}{c@{}}{\small $+^{*}\!/\mathrm{ns}/\! -^{*}$} \\
        PAVE-Dense vs.\ DINOv3 Recipe
        & $+1.17^{*}$
        & $+0.40^{*}$
        & $+2.44^{*}$
        & $+3.21^{*}$
        & $+1.75^{*}$
        & $+3.22^{*}$
        & $+0.69^{*}$
        & $-0.31^{*}$
        & $7\,/\,0\,/\,1$ \\
        
        \rowcolor{gray!12}
        PAVE-MoE vs.\ DINOv3 Recipe
        & $+0.80^{*}$
        & $+0.53^{*}$
        & $+2.86^{*}$
        & $+3.75^{*}$
        & $+3.16^{*}$
        & $+2.84^{*}$
        & $+1.00^{*}$
        & $-0.12^{\mathrm{ns}}$
        & $\mathbf{7\,/\,1\,/\,0}$ \\
        
        PAVE-MoE vs.\ PAVE-Dense
        & $-0.37^{*}$
        & $+0.13^{*}$
        & $+0.43^{*}$
        & $+0.53^{\mathrm{ns}}$
        & $+1.42^{*}$
        & $-0.38^{\mathrm{ns}}$
        & $+0.31^{*}$
        & $+0.19^{\mathrm{ns}}$
        & $4\,/\,3\,/\,1$ \\
        \midrule

        \multicolumn{10}{@{}l}{
            \textit{Fully supervised fine-tuning reference}
        } \\
        \textcolor{gray}{\textit{DINOv3 (Full Fine-Tuning)}}
        & \textcolor{gray}{\textit{89.66}}
        & \textcolor{gray}{\textit{93.33}}
        & \textcolor{gray}{\textit{84.22}}
        & \textcolor{gray}{\textit{69.90}}
        & \textcolor{gray}{\textit{88.53}}
        & \textcolor{gray}{\textit{89.07}}
        & \textcolor{gray}{\textit{79.14}}
        & \textcolor{gray}{\textit{83.68}}
        & \textcolor{gray}{--} \\
        \bottomrule
    \end{tabular}%
    }
    \caption{\textbf{Frozen probing across eight benchmarks.}
    All continued SSL models are trained \emph{jointly across four modalities} on the same 65 datasets.
    We rank only frozen encoders and mark the \textbf{best} and \underline{second-best} scores (Dice or AUROC$^\dagger$, \%).
    Differences (pp) are computed before rounding.
    $^{*}$ and $^{\mathrm{ns}}$ denote statistically significant and non-significant differences, respectively, based on 95\% paired bootstrap CIs.}
    \label{tab:main_results}
\end{table*}

%% file: 3_method/2_pave_moe.tex
\subsection{PAVE-MoE: Hierarchical Expert Routing}
\label{subsec:method_moe}

Both PAVE-Dense and PAVE-MoE jointly adapt a single DINOv3 encoder across all four modalities using the views and objectives in Sec.~\ref{subsec:method_pave}.
The four modalities share the Transformer backbone and masked predictor $g_\phi$, while each modality has its own patch tokenizer initialized from DINOv3 and separate projection and clustering heads.
We apply Sinkhorn--Knopp normalization independently within each modality to avoid cross-modal competition for prototypes.
The joint objective averages the four modality-specific PAVE losses equally.
PAVE-MoE extends PAVE-Dense with MRI sequence conditioning and a hierarchically routed residual branch in each Transformer block (Fig.~\ref{fig:pave_moe}).
All MRI sequences share a tokenizer and a modality embedding for routing, while only the feature-wise modulation (FiLM) layer~\cite{perez2018film} uses the sequence ID to accommodate contrast differences.
We zero-initialize both residual extensions so that the initial feature mapping of the pretrained DINOv3 backbone is kept.

\paragraph{Shared FFN and Routed Experts.}
Each block retains the pretrained DINOv3 feed-forward network (FFN) $S$, which remains trainable and processes all tokens.
A parallel residual branch contains four low-rank SwiGLU experts $R_e$~\cite{shazeer2020glu,dai2024deepseekmoe} shared across modalities.
We route the \texttt{[CLS]} token and valid patch tokens, while register tokens use only $S$.
For each routed token $i$, the router selects an expert pair $\mathcal E_i$ and assigns mixing weights $g_{i,e}$.
Given the normalized token $u_i$, the feed-forward output is
\begin{align}
    r_i &= \sum_{e\in\mathcal E_i} g_{i,e} R_e(W^\downarrow u_i), \nonumber\\
    y_i &= S(u_i) + W^\uparrow\operatorname{RMSNorm}(r_i).
    \label{eq:s1rk_ffn}
\end{align}
Within each block, the experts share a down-projection $W^\downarrow$ and a zero-initialized up-projection $W^\uparrow$.

\paragraph{Expert Selection and Weighting.}
We shift routing from modality identity to token content in three stages, keeping two experts active per routed token.
Let $L$ denote the number of Transformer blocks, $e_c$ the learned embedding of modality $c$, and $u_{\ell,i}$ the normalized token before down-projection in block $\ell$.
The routing logits are
\begin{equation}
    z_{\ell,i}=
    \begin{cases}
        W_\ell^c e_c, & \ell\leq L/3,\\
        W_\ell^x u_{\ell,i}+W_\ell^c e_c, & L/3<\ell\leq 2L/3,\\
        W_\ell^x u_{\ell,i}, & \ell>2L/3.
    \end{cases}
    \label{eq:hier_router}
\end{equation}
In each early-stage block, all routed tokens of a modality share the same expert pair and mixing weights.
In the intermediate stage, $W_\ell^c e_c$ encodes modality-specific expert preferences, while $W_\ell^x u_{\ell,i}$ can change the expert ranking from patch to patch.
In the final stage, the router uses token content alone, allowing similar patches to share experts across modalities.

We apply a sigmoid to the logits to obtain expert affinities.
To balance expert usage without an auxiliary loss~\cite{wang2024lossfree}, we add a dynamic bias to these affinities only for top-2 selection (Appendix~\ref{app:subsec_patch_routing}).
We normalize the original affinities over the selected pair to obtain $g_{i,e}$.
With the bias fixed at inference, we can precompute the expert pair and mixing weights per modality for each early-stage block.

%% file: 3_method/3_extension_to_3d.tex
\subsection{Extension to 3D Medical Images}
\label{subsec:method_problem}

During continued SSL, we sample axial, coronal, or sagittal slices from CT and MRI volumes according to dataset-specific sampling policies.
We generate both global views from the same slice to enable cross-view patch alignment.
For downstream 3D segmentation, the frozen 2D encoder independently processes all valid axial slices.
We stack the resulting patch features in slice order to form a volumetric feature map.
For CT and single-sequence MRI, a pointwise $1{\times}1{\times}1$ convolution directly predicts segmentation logits at each grid location.
For multi-sequence MRI, spatially aligned sequence features are concatenated at each location and mapped directly to segmentation logits by a pointwise MLP.
In both cases, the predicted grid logits are simply trilinearly upsampled to voxel resolution, with no 3D decoder or learned cross-slice aggregation.

%% file: 4_experiment/main.tex
\section{Experiments}\label{sec:experiments}

\input{tables/ablation_architecture}

\input{4_experiment/1_experimental_setup}
\input{4_experiment/2_main_results}
\input{4_experiment/3_ablation_studies}

%% file: tables/ablation_architecture.tex
\begin{table*}[t]
    \centering
    \small
    \setlength{\tabcolsep}{3.6pt}
    \renewcommand{\arraystretch}{1.07}
    \begin{tabular}{lclc*{7}{c}}
    \toprule
    & & & \multicolumn{1}{c}{Alignment}
          & \multicolumn{4}{c}{Frozen Probing (\%) $\uparrow$}
          & \multicolumn{1}{c}{Avg.}
          & \multicolumn{2}{c}{Training Cost $\downarrow$} \\
    \cmidrule(lr){5-8}\cmidrule(lr){10-11}
    ID & Local Crops & Masked Prediction & View
       & PI-CAI Zone & AMOS22 & Breast Seg & ChestMNIST$^{\dagger}$ & Rank $\downarrow$ & GiB & s/step \\
    \midrule
    A0 & 8 & In-encoder \texttt{[MASK]} & --
       & 89.79 & 64.86 & 83.41 & 76.05 & 5.25 & 24.56 & 12.60 \\
    \midrule
    A1 & 0 & In-encoder \texttt{[MASK]} & --
       & 90.38 & 64.81 & 82.99 & \underline{79.74} & 4.75 & 10.20 & 10.96 \\
    A2 & 0 & In-encoder \texttt{[MASK]} & Masked
       & 90.48 & 64.36 & 83.07 & \textbf{79.86} & 4.50 & 10.36 & 10.97 \\
    A3 & 0 & Token drop + predictor & --
       & 90.98 & \textbf{67.75} & 83.39 & 79.41 & 3.50 & \textbf{9.66} & \textbf{9.81} \\
    A4 & 0 & Token drop + predictor & Masked
       & \underline{91.07} & 67.36 & \underline{83.87} & 79.68 & \underline{2.63} & \underline{9.82} & \underline{9.83} \\
    \midrule
    A5 & 0 & No masking & Full
       & 90.82 & 64.71 & 82.48 & 79.53 & 5.50 & 9.99 & 9.96 \\
    \midrule
    \rowcolor[gray]{0.93}
    \textbf{A6} & 0 & Token drop + predictor & Full
       & \textbf{91.10} & \underline{67.62} & \textbf{84.27} & 79.68 & \textbf{1.88} & \underline{9.82} & \underline{9.83} \\
    \bottomrule
    \end{tabular}
    \caption{\textbf{Single-modality continued SSL.}
    A0 uses the DINOv3 recipe and A6 uses PAVE.
    We average ranks across four tasks (Dice or macro-AUROC$^\dagger$, \%) for all seven variants, assigning mean ranks to ties at the displayed precision.
    Costs are peak allocated memory per GPU and median step time on two RTX~5090 GPUs with $768{\times}768$ ultrasound inputs.
    We mark \textbf{best} and \underline{second-best} results.}
  \label{tab:ablation_arch}
\end{table*}

%% file: 4_experiment/1_experimental_setup.tex
\subsection{Experimental Setup}\label{subsec:exp_setup}

\paragraph{Continued SSL.}
To better resolve anatomical structures and lesion boundaries, we apply FlexiViT's PI-resize~\cite{beyer2023flexivit} to convert all encoders, including unadapted DINOv3, from ViT-B/16 to ViT-B/8 (Appendix~\ref{app:subsec_patch_size}).
Our SSL corpus comprises 65 datasets spanning MRI (11), CT (34), ultrasound (16), and chest X-ray (4).
For single-modality and joint adaptation, \emph{DINOv3 Recipe} denotes our multi-crop baseline with two global and eight local views.
Within each setting, we match the training data, optimization, and regularization settings, running $20{,}000$ AdamW updates with an effective batch size of 32 per modality (128 jointly).
Peak learning rates range from $10^{-5}$ to $10^{-4}$ across modules.

\paragraph{Benchmarks.}
We evaluate six segmentation and two classification tasks (Table~\ref{tab:main_results} and Appendix~\ref{app:datasets}).
The MRI tasks are prostate zonal segmentation on PI-CAI~\cite{saha2024picai} and cardiac segmentation on ACDC~\cite{bernard2018acdc}.
For CT, we evaluate 16 segmentation targets on AMOS22-CT~\cite{ji2022amos} and 24 structures on TotalSegmentator~v2~\cite{wasserthal2023totalsegmentator}.
For ACDC and both CT tasks, we use the splits and label definitions from SAT-DS~\cite{zhao2025sat}.
Ultrasound tasks comprise breast lesion segmentation on 542 images pooled from five datasets~\cite{aldhabyani2020busi,gomezflores2024busbra,koleilat2026medclipseg} and malignancy classification on BUS-BRA.
On chest X-rays, we evaluate infection segmentation on QaTa-COV19~\cite{degerli2021qata} and 14-label classification on ChestMNIST~\cite{yang2023medmnist}.
All supervised splits are patient-disjoint.

\paragraph{Downstream Evaluation.}
We freeze the unadapted encoder or the final EMA teacher and train only task-specific probes.
We report Dice after $10{,}000$ updates, using the multi-sequence probe in Sec.~\ref{subsec:method_problem} for PI-CAI and a pointwise convolution for the other 3D tasks.
We report test macro-AUROC after 10 epochs on ChestMNIST and pooled out-of-fold AUROC from five-fold cross-validation on BUS-BRA (20 epochs per fold).
For reference, we fine-tune DINOv3 end to end on the same splits with a backbone learning rate of $10^{-5}$.
We report differences in percentage points (pp) with 95\% paired bootstrap confidence intervals (Appendices~\ref{app:paired_bootstrap} and~\ref{app:subsec_probing}).

%% file: 4_experiment/2_main_results.tex
\subsection{Main Results}\label{subsec:exp_main}

Under frozen probing, a single \textbf{PAVE-MoE} checkpoint significantly outperforms the jointly trained DINOv3 Recipe baseline on seven of eight benchmarks, including \emph{all six segmentation tasks} (Table~\ref{tab:main_results}).
Across these six tasks, mean Dice gains are $2.0$\,pp for PAVE-MoE and $1.6$\,pp for PAVE-Dense.
Among frozen encoders, PAVE-MoE ranks first on five benchmarks and second on three (mean rank $1.38$).
It significantly outperforms unadapted DINOv3 on all eight.

\paragraph{Transfer to Volumetric Segmentation.}
With pointwise probes on frozen 2D slice features, both PAVE variants significantly outperform the DINOv3 recipe on all four 3D tasks.
On CT, PAVE-MoE improves Dice over the DINOv3 recipe by $3.75$\,pp on TotalSegmentator~v2 and $2.86$\,pp on AMOS22.
On TotalSegmentator~v2, the gain over unadapted DINOv3 reaches $11.50$\,pp.
On ACDC, which is absent from the SSL corpus, PAVE-Dense and PAVE-MoE improve over the DINOv3 recipe by $1.17$ and $0.80$\,pp, respectively.

\paragraph{Dense and Routed Encoders.}
PAVE-MoE significantly outperforms PAVE-Dense on PI-CAI Zone, AMOS22, breast lesion segmentation, and QaTa-COV19.
The gap is largest for breast lesions ($1.42$\,pp), where PAVE-MoE leads the DINOv3 recipe by $3.16$\,pp.
PAVE-MoE also improves normalized surface Dice over the DINOv3 recipe by $3.04$\,pp on breast lesions and $1.23$\,pp on PI-CAI Zone (Appendix~\ref{app:subsec_qualitative}).

\paragraph{Cancer Assessment.}
A single frozen \textbf{PAVE-MoE} encoder outperforms directly fine-tuned DINOv3 on two cancer assessment tasks.
On BUS-BRA, a linear probe improves AUROC for breast malignancy classification by $2.02$\,pp ($95\%$ CI $[0.58,3.53]$).
On PI-CAI, PAVE-MoE achieves higher case-level AUROC for prostate cancer detection ($85.41\%$ vs.\ $82.98\%$) and lesion Dice ($44.98\%$ vs.\ $44.07\%$, Appendix~\ref{app:subsec_qualitative}).

\paragraph{End-to-End Fine-Tuning.}
We fine-tune each encoder on four 2D benchmarks and TotalSegmentator v2 (Appendix~\ref{app:fullft}).
Only \textbf{PAVE-MoE} outperforms directly fine-tuned DINOv3 on all five, with significant gains on four.
On TotalSegmentator v2, PAVE-MoE improves Dice by $0.81$\,pp over this baseline, whereas the DINOv3 recipe lowers it by $3.18$\,pp.
With only a $1{\times}1{\times}1$ head on independently encoded 2D slices, PAVE-MoE achieves $70.71\%$ Dice when evaluated on nonempty reference masks.
For comparison with published results, we also rescore the same predictions under the SAT protocol~\cite{zhao2025sat}, which assigns a Dice score of $1$ when both the predicted and reference masks are empty. 
PAVE-MoE achieves $88.99\%$ Dice, $0.14$\,pp above SwinUNETR and $2.28$\,pp above SAT-Ft.

%% file: 4_experiment/3_ablation_studies.tex
\subsection{Ablation Studies}\label{subsec:exp_ablation}

\paragraph{Asymmetric View Design.}
In single-modality SSL, \textbf{PAVE} (A6) significantly outperforms the DINOv3 recipe (A0) on all four tasks (Table~\ref{tab:ablation_arch}).
A0 trails unadapted DINOv3 on three (Table~\ref{tab:main_results}).
Removing local crops (A0$\to$A1) raises ChestMNIST AUROC by $3.69$\,pp but barely changes AMOS22 Dice.
Moving \texttt{[MASK]} tokens to a predictor (A1$\to$A3) raises AMOS22 Dice by $2.93$\,pp but lowers AUROC by $0.33$\,pp.
Full-context alignment (A3$\to$A6) recovers most of the lost AUROC ($+0.28$\,pp) while retaining nearly all of the Dice gain ($+2.81$\,pp over A1).
Together, the two branches significantly improve Dice over A1 on all three segmentation tasks.
Alignment granularity also matters.
Pointwise alignment (A6) significantly outperforms ReCoCo-style regional averaging on breast lesions and PI-CAI Zone (Appendix~\ref{app:paired_bootstrap}).

\paragraph{Computational Efficiency.}
On $768{\times}768$ ultrasound inputs, PAVE reduces peak allocated memory per GPU from $24.56$ to $9.82$\,GiB ($-60\%$) and median step time from $12.60$ to $9.83$\,s ($-22\%$) relative to A0.
Relative to A1, PAVE reduces step time by a further $10.4\%$.
At $1024{\times}1024$, PAVE uses $14.51$\,GiB per GPU while A0 runs out of memory on the same hardware (Appendix~\ref{app:subsec_efficiency}).
At all tested resolutions, full-context alignment (A3$\to$A6) increases peak memory by $0.16$\,GiB per GPU and median step time by less than $0.5\%$.

\input{figures/moe_interpretability}
\input{tables/ablation_moe}

\paragraph{Joint Adaptation and Model Capacity.}
We first apply PAVE jointly to all four modalities using a single dense encoder (PAVE-Dense, B1).
Compared with four modality-specific PAVE encoders (B0), B1 improves on PI-CAI Zone and ChestMNIST but trails on AMOS22 and breast lesions (Table~\ref{tab:ablation_moe}).
To address these gaps, we expand B1 with either wider FFNs (B2, $178.9$M parameters) or routed experts (\textbf{PAVE-MoE}, B6, $179.1$M).
B2 surpasses B0 on AMOS22 but closes only $15\%$ of the breast lesion Dice gap.
Despite activating roughly $24\%$ fewer parameters per spatial token, B6 outperforms B2 on all four tasks, with its largest gain on breast lesions ($+1.30$\,pp, $95\%$ CI $[0.41,2.27]$).
B6 also surpasses all four B0 encoders, with significant gains on three tasks and $47.5\%$ fewer parameters in total (Appendix~\ref{app:paired_bootstrap}).

\paragraph{Hierarchical Expert Routing.}
Across B3--B6, the best overall results come from introducing token content gradually.
Using token content throughout, either alone (B4) or alongside modality identity (B5), yields lower Dice than modality-only routing (B3) on all three segmentation tasks.
B6 starts with modality alone, adds token content in blocks~5--8, and relies on token content alone in blocks~9--12.
This schedule ranks first on CT, ultrasound, and X-ray, improving breast lesion Dice over B4 by $0.80$\,pp ($95\%$ CI $[0.21,1.53]$, Appendix~\ref{app:paired_bootstrap}).
As routing shifts toward token content, modalities increasingly share expert pairs.
Across 48 validation scans (12 per modality), the Jensen--Shannon divergence between modalities' expert-pair distributions falls from $1.625$ bits on average in blocks~1--4 to $0.061$ in block~12.
Despite this sharing, different regions within each image favor different experts (Fig.~\ref{fig:moe_spatial}).
To test whether these regional preferences reflect anatomy, we match CT and MRI structures in AMOS22 by routing similarity.
For each structure and modality, we average patch-level routing weights to obtain a profile over the four experts.
As B6 shifts to token-only routing, the number of correct matches rises from $1/11$ in blocks~5--8 to $8/11$ in blocks~9--12 (Fig.~\ref{fig:moe_anatomy}).
In block~11, for example, Expert~1 ranks first for $97.8\%$ of aortic patches in CT and $90.7\%$ in MRI.
Even at identical grid coordinates, CT and MRI patches depicting the same structure are more likely to favor the same expert.
To control for organ location, we subtract each modality's mean routing weights at each grid position, then repeat the analysis after horizontally flipping MRI slices.
Under both controls, \textbf{PAVE-MoE} retains significant correspondence across all four deep blocks (Holm-adjusted $p<0.036$ across 24 tests, Appendix~\ref{subsec:supp_amos_routing}).
Remarkably, this cross-modal correspondence \emph{emerges} without anatomical supervision during continued SSL.

%% file: figures/moe_interpretability.tex
\begin{figure*}[!t]
    \centering
    \subcaptionbox{Spatial routing in block~11.\label{fig:moe_spatial}}{%
        \includegraphics[height=0.346\textwidth]{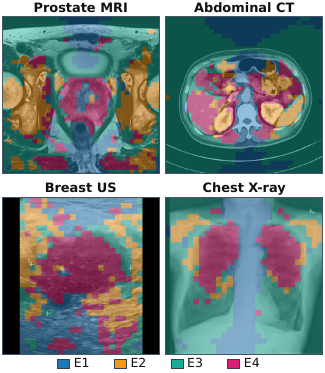}}%
    \hfill
    \subcaptionbox{CT--MRI routing similarity across 11 abdominal structures in AMOS22.\label{fig:moe_anatomy}}{%
        \includegraphics[height=0.346\textwidth]{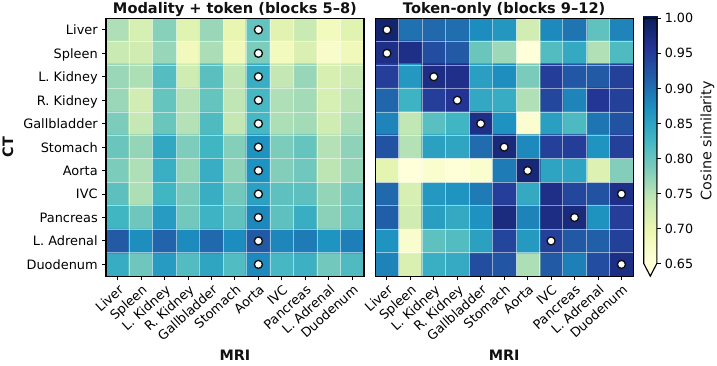}}
    \caption{\textbf{Anatomical correspondence in expert routing.}
    (a) Colors indicate each patch's highest-weighted expert.
    (b) Heatmaps show mean cosine similarity of routing profiles.
    White circles mark row maxima.
    Anatomical matches rise from 1/11 in blocks~5--8 to 8/11 in blocks~9--12.
    }
    \label{fig:moe_interpretability}
\end{figure*}

%% file: tables/ablation_moe.tex
\begin{table}[t]
    \centering
    \small
    \setlength{\tabcolsep}{2.3pt}
    \renewcommand{\arraystretch}{1.07}

    \definecolor{positivebg}{HTML}{E3F4EC}
    \definecolor{negativebg}{HTML}{FBE5E5}
    \newcommand{\poscell}{\cellcolor{positivebg}}
    \newcommand{\negcell}{\cellcolor{negativebg}}

    \begin{tabular}{llcccrrrr}
        \toprule
        & & \multicolumn{3}{c}{Router Inputs by Block}
          & \multicolumn{4}{c}{Frozen Probing (\%) $\uparrow$} \\
        \cmidrule(lr){3-5}\cmidrule(lr){6-9}
        ID & FFN
           & \makebox[2.7em]{1--4}
           & \makebox[2.7em]{5--8}
           & \makebox[2.7em]{9--12}
           & MRI & CT & US & X-ray$^{\dagger}$ \\
        \midrule
        B0 & Dense & -- & -- & --
           & 91.10 & 67.62 & 84.27 & 79.68 \\
        \midrule
        B1 & Dense & -- & -- & --
           & \poscell 91.28
           & \negcell 67.55
           & \negcell 83.45
           & \poscell 79.85 \\
        B2 & Wide & -- & -- & --
           & \poscell 91.38
           & \poscell 67.85
           & \negcell 83.57
           & \poscell 79.89 \\
        \midrule
        B3 & MoE & M & M & M
           & \poscell\textbf{91.45}
           & \poscell 67.92
           & \poscell 84.40
           & \poscell 79.94 \\
        B4 & MoE & T & T & T
           & \poscell 91.43
           & \poscell 67.87
           & \negcell 84.07
           & \poscell 79.88 \\
        B5 & MoE & M+T & M+T & M+T
           & \poscell 91.38
           & \poscell 67.73
           & \poscell 84.36 
           & \poscell 79.99 \\
        \rowcolor[gray]{0.93}
        \textbf{B6} & MoE & M & M+T & T
           & \poscell 91.41
           & \poscell\textbf{67.97}
           & \poscell\textbf{84.87}
           & \poscell\textbf{80.04} \\
        \bottomrule
    \end{tabular}
    \caption{\textbf{Joint adaptation and expert routing.}
    B0 (A6 in Table~\ref{tab:ablation_arch}) uses four modality-specific encoders.
    B1--B6 each use one joint encoder.
    M and T denote modality embeddings and token features.
    Green and red mark scores above and below B0, respectively.
    }
    \label{tab:ablation_moe}
\end{table}

%% file: 5_conclusion/main.tex
\section{Conclusion}\label{sec:conclusion}

\input{5_conclusion/1_conclusion_and_limitations}

%% file: 5_conclusion/1_conclusion_and_limitations.tex
\textbf{PAVE} adapts DINOv3 by reusing one grid of teacher targets for masked prediction and full-context alignment across two global views.
For single-modality adaptation, it improves frozen-probe scores over the DINOv3 recipe on all four benchmarks while cutting peak GPU memory by $60\%$ and step time by $22\%$ at $768{\times}768$.
For joint adaptation, \textbf{PAVE-MoE} shifts expert routing from modality identity to token content with depth, surpassing all four modality-specific PAVE encoders while using $47.5\%$ fewer parameters than the four combined.
It also outperforms a parameter-matched dense encoder on all four tasks with ${\approx}24\%$ fewer active parameters per spatial token.
Under frozen probing, PAVE-MoE significantly outperforms the jointly trained DINOv3 baseline on seven of eight benchmarks, including all six segmentation tasks.
Under full fine-tuning, PAVE-MoE surpasses DINOv3 on all five tasks.

\noindent\textbf{Limitation.} PAVE currently processes 3D scans slice-by-slice, leaving native 3D modeling for future work.

%% file: appendices/main.tex
\appendix

\input{appendices/C_extended_ablations}
\input{appendices/D_moe_routing_analysis}
\input{appendices/B_implementation_details}
\input{appendices/A_datasets_and_augmentations}

%% file: appendices/C_extended_ablations.tex
\begin{strip}
{\centering\LARGE\bfseries Appendices\par}
\vspace{1.5\baselineskip}
\input{tables/appendices/fullft}
\medskip
\end{strip}

\section{Extended Experimental Results and Ablations}\label{app:ext_ablations}

\subsection{End-to-End Fine-Tuning in 2D and 3D}
\label{app:fullft}

All four encoder initializations in Table~\ref{tab:fullft} originate from the same pretrained DINOv3 checkpoint.
We either fine-tune DINOv3 directly or first continue SSL across all four modalities using the DINOv3 recipe (two global and eight local views), PAVE-Dense, or PAVE-MoE.
We use identical fine-tuning settings within each benchmark (Appendix~\ref{app:subsec_probing}).
Only \textbf{PAVE-MoE} improves over direct fine-tuning on all five benchmarks, with statistically significant gains on four.

\paragraph{Volumetric Segmentation.}
On TotalSegmentator v2, all three continued SSL methods improve Dice over unadapted DINOv3 under frozen probing (Table~\ref{tab:main_results}).
After end-to-end fine-tuning, only \textbf{PAVE-MoE} retains a significant advantage over directly fine-tuned DINOv3, improving Dice from $69.90\%$ to $70.71\%$ ($+0.81$\,pp, $95\%$ CI $[0.70,0.92]$).
Its advantage over the DINOv3 recipe persists from frozen probing ($+3.75$\,pp) to full fine-tuning ($+3.99$\,pp, $[3.64,4.31]$).
PAVE-MoE also significantly outperforms PAVE-Dense after fine-tuning ($+1.19$\,pp, $[1.07,1.30]$).
All four models use a lightweight segmentation head
with only $20\text{K}$ parameters, applying a single
$1{\times}1{\times}1$ convolution to independently
encoded slices without a learned 3D decoder. 

\paragraph{2D Segmentation and Classification.}
Both PAVE variants improve over directly fine-tuned DINOv3 across all four 2D benchmarks, with statistically significant gains in seven of eight comparisons.
For segmentation, \textbf{PAVE-MoE} achieves the highest Dice on QaTa-COV19 ($79.98\%$), while PAVE-Dense ranks first on Breast Pooled ($89.72\%$).
Both variants achieve their largest gains on BUS-BRA, where even frozen PAVE-Dense ($91.47\%$ AUROC) and PAVE-MoE ($91.10\%$) outperform both directly fine-tuned DINOv3 ($89.07\%$) and the fine-tuned DINOv3 Recipe baseline ($90.49\%$).
End-to-end fine-tuning further raises \textbf{PAVE-MoE} to $92.03\%$ AUROC, a gain of $2.96$\,pp over directly fine-tuned DINOv3 ($95\%$ CI $[1.48,4.41]$).

\paragraph{Comparison with Published Results.} 
On QaTa-COV19 (Table~\ref{tab:qata_context}), training only $3{,}074$ parameters in a $1{\times}1$ segmentation head on frozen \textbf{PAVE-MoE} features yields $73.35\%$ Dice and $79.93\%$ normalized surface Dice (NSD), surpassing three of the seven published image-only baselines on Dice and five on NSD. 
With end-to-end fine-tuning, both PAVE variants outperform all seven image-only baselines on both metrics. 
PAVE-MoE achieves $79.98\%$ Dice and $85.44\%$ NSD, exceeding U-Net, the strongest of these baselines, by $3.01$ and $3.12$\,pp, respectively.

On TotalSegmentator~v2 (Table~\ref{tab:sat_context}), fine-tuned \textbf{PAVE-MoE} achieves $88.99\%$ Dice under the SAT evaluation protocol, exceeding the best reported SAT variant (SAT-Ft) by $2.28$\,pp and SwinUNETR by $0.14$\,pp.
These results demonstrate that independently encoded 2D slice features can support competitive volumetric segmentation without explicit cross-slice modeling.
The gain over directly fine-tuned DINOv3 remains statistically significant under both the TotalSegmentator ($+0.81$\,pp) and SAT ($+0.93$\,pp, $95\%$ CI $[0.69,1.17]$) evaluation protocols.

\suppressfloats[t]
\input{tables/appendices/external_qata}

\subsection{Segmentation and Case-Level Assessment}\label{app:subsec_qualitative}

\input{tables/appendices/external_totalseg}

\input{tables/appendices/ablation_moe_full}

Under frozen probing, the segmentation gains of \textbf{PAVE-MoE} extend to boundary accuracy.
Compared with the jointly trained DINOv3 Recipe baseline, PAVE-MoE improves NSD from $85.83\%$ to $88.87\%$ on breast lesions, from $88.77\%$ to $90.00\%$ on prostate zones, and from $86.99\%$ to $87.91\%$ on the whole prostate gland.

\paragraph{Prostate Cancer Assessment.}
On PI-CAI, a single frozen \textbf{PAVE-MoE} encoder supports segmentation of the whole prostate gland ($94.66\%$ Dice), prostate zones ($91.41\%$ Dice), and clinically significant prostate cancer lesions.
The predicted lesion map also yields a case-level AUROC of $85.41\%$ without a separate classifier.

Among frozen encoders (Table~\ref{tab:ablation_moe_full}), PAVE-Dense achieves the highest case AUROC ($85.65\%$) and PAVE-MoE the highest lesion Dice ($44.98\%$).
Relative to the DINOv3 recipe, \textbf{PAVE-MoE} significantly improves both case AUROC ($+3.28$\,pp) and lesion Dice ($+3.02$\,pp).
Despite keeping its encoder frozen, PAVE-MoE also scores higher than directly fine-tuned DINOv3 on both metrics.

\pagebreak
\paragraph{Qualitative Comparisons.}
Figure~\ref{fig:qualitative_maps} compares frozen-probe segmentation after 20K steps of joint adaptation.
Compared with the DINOv3 recipe, \textbf{PAVE-MoE} reduces false-positive regions in breast ultrasound, produces a more continuous pancreatic mask in abdominal CT, and delineates the clinically significant prostate cancer lesion more completely on MRI.
For the corresponding full volumes, Dice rises from $84.1\%$ to $88.2\%$ on CT and from $64.8\%$ to $77.4\%$ on MRI.

\input{figures/appendices/qualitative_maps}

\subsection{Paired Bootstrap Comparisons}
\label{app:paired_bootstrap}

Table~\ref{tab:paired_bootstrap} reports paired performance differences and $95\%$ bootstrap confidence intervals for the main results and ablation studies in Tables~\ref{tab:main_results}--\ref{tab:ablation_moe}, following the protocol in Appendix~\ref{app:subsec_probing}.

\paragraph{Consistency Across Benchmarks.}
Under frozen probing, a single \textbf{PAVE-MoE} encoder significantly outperforms unadapted DINOv3 on all eight benchmarks and the jointly trained DINOv3 Recipe baseline on seven, including all six segmentation tasks.

In the single-modality ablations, \textbf{PAVE} (A6) significantly outperforms the DINOv3 recipe (A0) on all four tasks and each of A1--A5 on at least two.
In the joint ablations, a single \textbf{PAVE-MoE} encoder (B6) outperforms all four modality-specific PAVE encoders (B0) on their respective tasks, with significant gains on three.

Across 48 task-level comparisons (A6 vs.\ A0--A5 and B6 vs.\ B0--B5), the full models achieve \textbf{30 statistically significant gains} and no statistically significant declines.

\paragraph{Pointwise versus Regional Alignment.}
To assess the importance of pointwise supervision, we compare PAVE with a ReCoCo-style regional averaging control~\cite{gutierrez2026recoco} at matched computational cost.
PAVE computes cross-entropy at each sampled correspondence and averages the resulting losses.
The regional control averages teacher targets and student predictions separately across the same correspondences before computing a single cross-entropy per view pair.

Preserving pointwise correspondences significantly improves Dice on breast lesion segmentation ($+0.90$\,pp, $95\%$ CI $[0.45,1.45]$) and prostate zonal segmentation ($+0.10$\,pp, $[0.04,0.16]$).
Regional averaging achieves significantly higher Dice on AMOS22-CT by $0.13$\,pp, with no significant difference in ChestMNIST AUROC.

\begin{samepage}
\subsection{Asymmetric Views and Alignment Design}
\label{app:full_ablations}

Table~\ref{tab:ablation_arch_full} examines how masked prediction and spatial alignment interact across three segmentation benchmarks, extending the single-modality ablations in Table~\ref{tab:ablation_arch}.
We compute performance differences before rounding and estimate $95\%$ confidence intervals using the paired bootstrap protocol in Appendix~\ref{app:subsec_probing}.
\par
\end{samepage}

\pagebreak
\paragraph{Complementary Patch Objectives.}
Replacing one of two unmasked views with a masked prediction branch (A5$\to$A6) significantly improves Dice by $1.79$\,pp on Breast Pooled, $2.91$\,pp on AMOS22-CT, and $0.28$\,pp on PI-CAI Zone (Table~\ref{tab:paired_bootstrap}(b)).
NSD also improves on all three tasks, with the largest gain on AMOS22-CT ($+4.05$\,pp).

On the two benchmarks with the largest Dice gaps between A5 and A6, we test whether stronger alignment can compensate for the absence of masked prediction.
Quadrupling $\lambda_o$ in A5 from $0.125$ to $0.5$ leaves breast lesion Dice virtually unchanged ($82.48\%$ vs.\ $82.47\%$).
On AMOS22-CT, the same change significantly reduces both Dice ($-1.04$\,pp, $95\%$ CI $[-1.25,-0.83]$) and NSD ($-1.76$\,pp, $[-2.02,-1.51]$).
A6 outperforms this higher-weight variant in both metrics on all 16 target structures.
Conversely, adding full-context alignment to masked prediction (A3$\to$A6) significantly improves Dice on breast lesions ($+0.89$\,pp) and prostate zones ($+0.12$\,pp), with no significant change in AMOS22-CT Dice.

\input{tables/appendices/paired_bootstrap}

\input{tables/appendices/ablation_arch_full}

\input{tables/appendices/patch_size}

\paragraph{Alignment Direction and Weight.}
We first apply alignment to the masked student view.
At $\lambda_o{=}0.5$, switching from same-view to cross-view teacher targets (A7$\to$A8) improves both Dice and NSD on all three benchmarks.
Reducing $\lambda_o$ to $0.125$ (A8$\to$A4) further improves all six scores.
On AMOS22-CT, switching targets raises Dice by $1.20$\,pp and NSD by $1.17$\,pp, while reducing the alignment weight yields additional gains of $1.18$ and $1.90$\,pp, respectively.
All four gains are statistically significant.

\begingroup
\widowpenalty=10000
\paragraph{Which View to Align?}
At fixed $\lambda_o{=}0.125$, moving cross-view alignment from the masked to the full-context view (A4$\to$A6) improves all six scores at essentially unchanged computational cost (Table~\ref{tab:efficiency}).
Dice improves significantly on breast lesions ($+0.40$\,pp) and AMOS22-CT ($+0.26$\,pp), where NSD also increases significantly ($+0.17$\,pp, $95\%$ CI $[0.03,0.31]$).\par
\endgroup

Applying alignment to both student views (A9) doubles the total alignment weight to $0.25$ but improves each metric on Breast Pooled and PI-CAI Zone by less than $0.1$\,pp over A6.
On AMOS22-CT, \textbf{PAVE} (A6) significantly outperforms A9 in both Dice ($+0.47$\,pp, $95\%$ CI $[0.39,0.56]$) and NSD ($+0.72$\,pp, $[0.61,0.83]$).

\pagebreak
Across all ten variants, A6 is the only one to rank among the top two on every metric across all three benchmarks, supporting the assignment of masked prediction and cross-view alignment to separate student views.

\begin{samepage}
\subsection{Effect of Patch Size on Frozen DINOv3}
\label{app:subsec_patch_size}

To assess the effect of patch granularity before continued SSL, we compare native DINOv3 ViT-B/16 with its ViT-B/8 counterpart obtained via FlexiViT's PI-resize~\cite{beyer2023flexivit} under frozen probing on the four ablation benchmarks.
Table~\ref{tab:patch_size} shows that halving the patch size from $16{\times}16$ to $8{\times}8$ significantly improves \textbf{all seven reported scores across four modalities}.
Across all three segmentation benchmarks, NSD gains exceed Dice gains, most notably on AMOS22-CT ($+13.91$ vs.\ $+9.53$\,pp) and PI-CAI Zone ($+6.08$ vs.\ $+2.66$\,pp).
On AMOS22-CT, Dice improves across all 16 target structures, with particularly large gains for small or slender structures such as the left adrenal gland ($+16.96$\,pp), esophagus ($+14.13$\,pp), and inferior vena cava ($+13.37$\,pp), compared with $+2.54$\,pp for the liver.
\par
\end{samepage}

\input{figures/appendices/moe_routing_depth}

\input{figures/appendices/moe_pair_js}

With the patch size fixed at $8{\times}8$, both single-modality \textbf{PAVE} and jointly trained \textbf{PAVE-MoE} improve on the unadapted PI-resized ViT-B/8 across all four benchmarks (Tables~\ref{tab:main_results} and~\ref{tab:ablation_arch}).
On AMOS22-CT, for example, Dice rises from $65.03\%$ after resizing alone to $67.62\%$ with PAVE and $67.97\%$ with PAVE-MoE.
The finer grid, however, quadruples the number of patch tokens per view at a fixed input resolution.
PAVE limits the resulting memory cost by omitting local crops and dropping masked tokens before student encoding.
On ultrasound images, its peak memory savings per GPU over the DINOv3 recipe increase from $49\%$ at $512{\times}512$ to $60\%$ at $768{\times}768$.
At $1024{\times}1024$, the DINOv3 recipe runs out of memory, whereas PAVE requires only $14.51$\,GiB per GPU on the same hardware (Table~\ref{tab:efficiency}).

%% file: tables/appendices/fullft.tex
\noindent\begin{minipage}{\textwidth}\captionsetup{type=table}
    \centering
    \small
    \setlength{\tabcolsep}{2pt}
    \renewcommand{\arraystretch}{1.04}
    \newcommand{\ftCI}[3]{{\footnotesize $#1\,[#2,#3]$}}
    \begin{tabular*}{\linewidth}{@{\extracolsep{\fill}}lccccc@{}}
        \toprule
        Initialization & QaTa-COV19 & Breast Pooled & BUS-BRA$^\dagger$ & ChestMNIST$^\dagger$ & TotalSeg.~v2 \\
        \midrule
        Unadapted DINOv3 & 79.14 & 88.53 & 89.07 & 83.68 & 69.90 \\
        DINOv3 Recipe & 79.91 & 89.50 & 90.49 & \textbf{84.21} & 66.71 \\
        PAVE-Dense (B1) & 79.82 & \textbf{89.72} & 91.71 & 84.19 & 69.52 \\
        \textbf{PAVE-MoE (B6)} & \textbf{79.98} & 89.30 & \textbf{92.03} & 83.87 & \textbf{70.71} \\
        \midrule
        \multicolumn{6}{@{}l}{\textit{Paired differences relative to directly fine-tuned DINOv3 (pp) [95\% bootstrap CI]}} \\
        \addlinespace[2pt]
        DINOv3 Recipe
        & \ftCI{+0.77}{0.35}{1.23} & \ftCI{+0.96}{0.10}{1.85}
        & \ftCI{+1.42}{0.19}{2.63} & \ftCI{+0.53}{0.22}{0.83}
        & \ftCI{-3.18}{-3.50}{-2.82} \\
        PAVE-Dense (B1)
        & \ftCI{+0.67}{0.24}{1.21} & \ftCI{+1.19}{0.53}{2.02}
        & \ftCI{+2.63}{1.36}{3.87} & \ftCI{+0.51}{0.22}{0.82}
        & \ftCI{-0.38}{-0.49}{-0.26} \\
        \textbf{PAVE-MoE (B6)}
        & \ftCI{+0.84}{0.37}{1.35} & \ftCI{+0.77}{0.19}{1.46}
        & \ftCI{+2.96}{1.48}{4.41} & \ftCI{+0.19}{-0.17}{0.58}
        & \ftCI{+0.81}{0.70}{0.92} \\
        \bottomrule
    \end{tabular*}
    \caption{\textbf{End-to-end fine-tuning on four 2D benchmarks and TotalSegmentator~v2.}
    We use the same splits and metrics as in Table~\ref{tab:main_results} (Dice or AUROC$^\dagger$, \%).
    Bold marks the highest score per benchmark.
    We compute paired differences before rounding (Appendix~\ref{app:subsec_probing}).}
    \label{tab:fullft}
\end{minipage}\par

%% file: tables/appendices/external_qata.tex
\begin{table}[!t]
    \centering
    \small
    \setlength{\tabcolsep}{2pt}
    \renewcommand{\arraystretch}{1.19}
    \begin{tabular*}{\linewidth}{@{\extracolsep{\fill}}llcc@{}}
        \toprule
        Method & Inputs & Dice & NSD \\
        \midrule
        \multicolumn{4}{@{}l}{\textit{Published image-only baselines}} \\
        U-Net       & X-ray & 76.97 & 82.32 \\
        U-Net++     & X-ray & 73.52 & 78.23 \\
        DeepLabv3   & X-ray & 69.63 & 75.67 \\
        AttnUNet    & X-ray & 73.57 & 78.71 \\
        nnU-Net     & X-ray & 75.43 & 81.00 \\
        Swin-UNet   & X-ray & 69.69 & 72.43 \\
        TransUNet   & X-ray & 68.74 & 71.99 \\
        \midrule
        MedCLIPSeg  & X-ray + text & 83.41 & 89.17 \\
        \midrule
        \multicolumn{4}{@{}l}{\textit{Frozen encoder with a $1{\times}1$ head}} \\
        PAVE-Dense  & X-ray & 73.04 & 79.53 \\
        \textbf{PAVE-MoE} & X-ray & 73.35 & 79.93 \\
        \midrule
        \multicolumn{4}{@{}l}{\textit{Full fine-tuning with a $1{\times}1$ head}} \\
        PAVE-Dense  & X-ray & 79.82 & \textbf{85.49} \\
        \textbf{PAVE-MoE} & X-ray & \textbf{79.98} & 85.44 \\
        \bottomrule
    \end{tabular*}
    \caption{
    \textbf{QaTa-COV19 infection segmentation (\%).} 
    Following MedCLIPSeg~\protect\cite{koleilat2026medclipseg}, we evaluate Dice and normalized surface Dice (NSD) at the original image resolution, with a two-pixel tolerance for NSD. 
    Published results are from their Supplementary Table~S17. 
    Bold marks the best image-only result per metric.}
    \label{tab:qata_context}
\end{table}

%% file: tables/appendices/external_totalseg.tex
\begin{table}[t]
    \centering
    \small
    \setlength{\tabcolsep}{2pt}
    \renewcommand{\arraystretch}{1.1}
    \begin{tabular*}{\linewidth}{@{\extracolsep{\fill}}llc@{}}
        \toprule
        Method & Architecture & Dice \\
        \midrule
        \multicolumn{3}{@{}l}{\textit{Published text-prompted models}} \\
        SAT-Nano & 3D U-Net + text & 72.48 \\
        SAT-Pro  & 3D U-Net + text & 78.46 \\
        SAT-Ft   & 3D U-Net + text & 86.71 \\
        \midrule
        \multicolumn{3}{@{}l}{\textit{Published specialist models}} \\
        SwinUNETR & 3D Swin Transformer & 88.85 \\
        U-Mamba   & 3D CNN + Mamba & 91.53 \\
        nnU-Net   & 3D U-Net & \textbf{92.39} \\
        \midrule
        \multicolumn{3}{@{}l}{\textit{Full fine-tuning with a $1{\times}1{\times}1$ head}} \\
        PAVE-Dense & Slice-wise 2D ViT & 87.99 \\
        \textbf{PAVE-MoE} & Slice-wise 2D ViT & 88.99 \\
        \bottomrule
    \end{tabular*}
    \caption{\textbf{TotalSegmentator~v2 segmentation (Dice, \%).}
    For direct comparison with Supplementary Table~6 of \protect\cite{zhao2025sat}, we rescore the predictions from Table~\ref{tab:fullft} using SAT's Dice evaluation protocol.
    Bold marks the highest image-only Dice.}
    \label{tab:sat_context}
\end{table}

%% file: tables/appendices/ablation_moe_full.tex
\begin{table}[!t]
    \centering
    \small
    \setlength{\tabcolsep}{2pt}
    \renewcommand{\arraystretch}{1.07}
    \newcommand{\caseCI}[3]{{\footnotesize #1\,[#2,\,#3]}}
    \begin{tabular*}{\columnwidth}{@{\extracolsep{\fill}}lcc@{}}
        \toprule
        Method & Case AUROC & Lesion Dice \\
        \midrule
        \multicolumn{3}{@{}l}{\textit{Frozen probing}} \\
        Unadapted DINOv3 & 81.88 & 40.00 \\
        DINOv3 Recipe & 82.13 & 41.96 \\
        PAVE-Dense & \textbf{85.65} & 43.70 \\
        \rowcolor{gray!12}
        \textbf{PAVE-MoE} & 85.41 & \textbf{44.98} \\
        \midrule
        \multicolumn{3}{@{}l}{\textit{Gains over DINOv3 Recipe (pp) [95\% CI]}} \\
        PAVE-Dense & \caseCI{+3.51}{0.91}{6.38} & \caseCI{+1.74}{$-$0.55}{4.30} \\
        \rowcolor{gray!12}
        \textbf{PAVE-MoE} & \caseCI{+3.28}{0.07}{6.68} & \caseCI{+3.02}{0.11}{6.17} \\
        \midrule
        \multicolumn{3}{@{}l}{\textit{Fully supervised fine-tuning reference}} \\
        \textcolor{gray}{\textit{DINOv3 (Full Fine-Tuning)}} & \textcolor{gray}{\textit{82.98}} & \textcolor{gray}{\textit{44.07}} \\
        \bottomrule
    \end{tabular*}
    \caption{\textbf{Prostate cancer assessment on PI-CAI (\%).}
    We report case AUROC on 299 studies from 295 patients and mean lesion Dice on 85 positive studies.
    Gains over the jointly trained DINOv3 Recipe baseline and patient-level bootstrap confidence intervals use unrounded scores.
    Bold marks the best frozen score per metric.}
    \label{tab:ablation_moe_full}
\end{table}

%% file: figures/appendices/qualitative_maps.tex
\begin{figure*}[t]
    \centering
    \begingroup
    \setlength{\parskip}{0pt}%
    \definecolor{segRed}{RGB}{250,71,71}%
    \definecolor{segLiver}{RGB}{230,56,69}%
    \definecolor{segKidney}{RGB}{255,184,3}%
    \definecolor{segPancreas}{RGB}{217,64,245}%
    \definecolor{segLesion}{RGB}{250,46,71}%
    \edef\segCell{\the\dimexpr0.224\textwidth\relax}
    \def\segGap{4pt}
    \edef\segBadgeLift{\the\dimexpr\segCell-12.5pt\relax}
    \newcommand{\pavebadge}[1]{%
        \llap{\raisebox{\segBadgeLift}{\makebox[\segCell][l]{\hspace{2.5pt}\setlength{\fboxsep}{1.8pt}\colorbox{black!75}{\textcolor{white}{\scriptsize\textbf{#1}}}}}}%
    }%
    \noindent
    \hspace{0.042\textwidth}%
    \makebox[\segCell][c]{\footnotesize\textbf{Input Image}}\hspace{\segGap}%
    \makebox[\segCell][c]{\footnotesize\textbf{DINOv3 Recipe}}\hspace{\segGap}%
    \makebox[\segCell][c]{\footnotesize\textbf{PAVE-MoE (Ours)}}\hspace{\segGap}%
    \makebox[\segCell][c]{\footnotesize\textbf{Ground Truth}}\par
    \vspace{3pt}%
    \offinterlineskip
    \noindent
    \parbox[b][\segCell][c]{0.042\textwidth}{\centering\rotatebox{90}{\footnotesize\textbf{Ultrasound}}}%
    \begin{subfigure}[b]{\segCell}\centering\includegraphics[width=\segCell,height=\segCell]{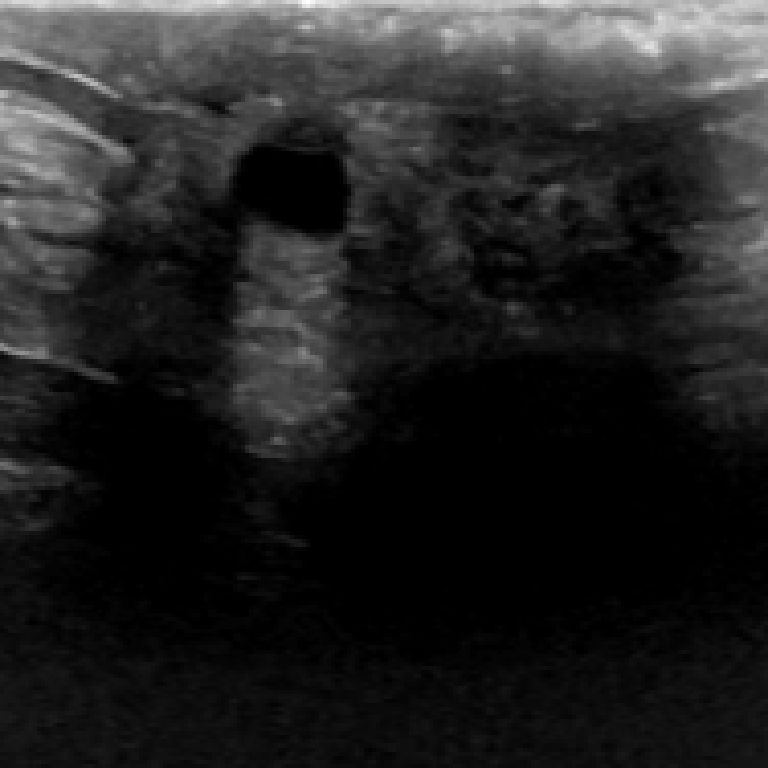}\end{subfigure}\hspace{\segGap}%
    \begin{subfigure}[b]{\segCell}\centering\leavevmode\includegraphics[width=\segCell,height=\segCell]{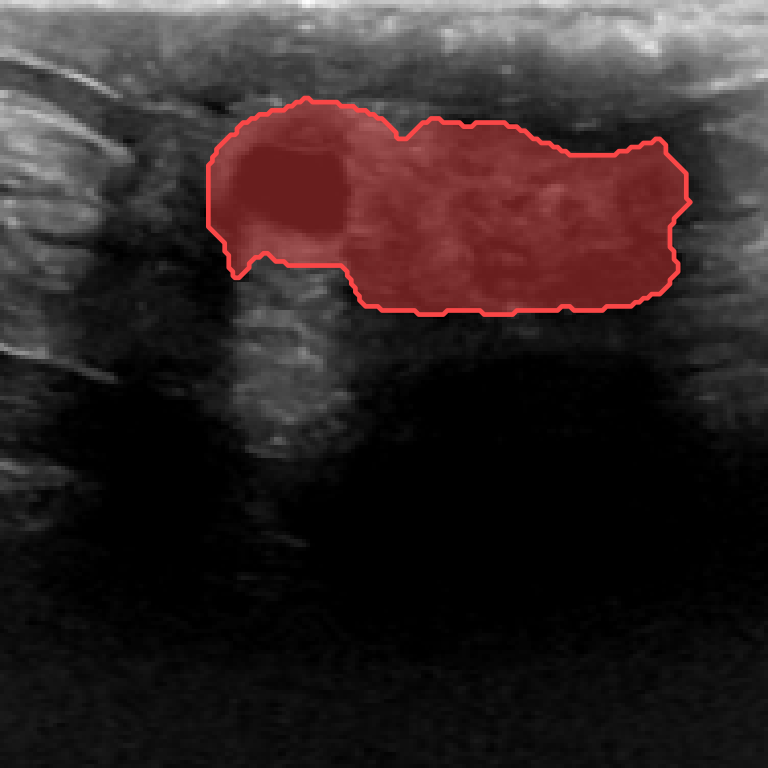}\pavebadge{Dice: 27.3\%}\end{subfigure}\hspace{\segGap}%
    \begin{subfigure}[b]{\segCell}\centering\leavevmode\includegraphics[width=\segCell,height=\segCell]{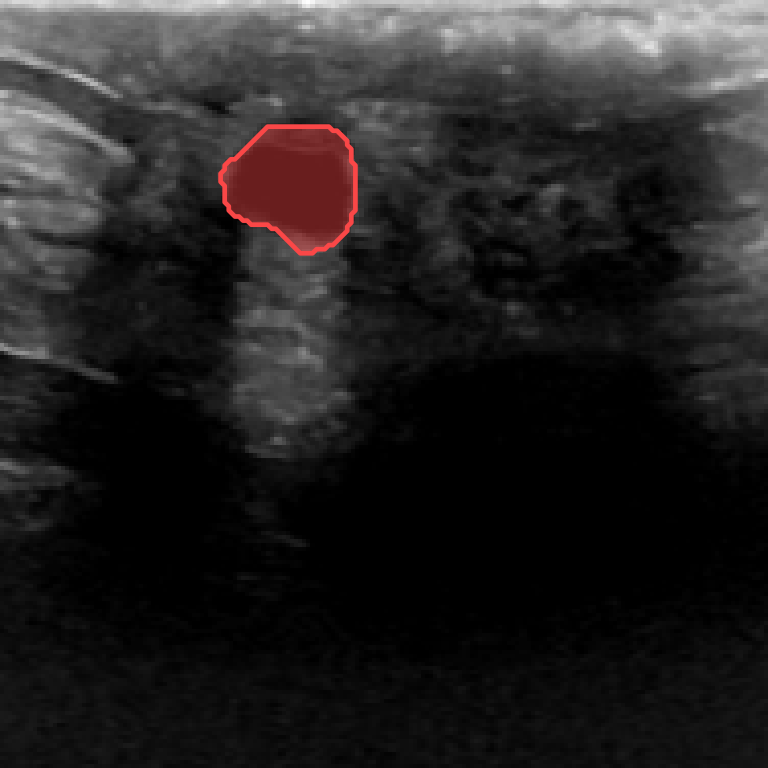}\pavebadge{Dice: 89.8\%}\end{subfigure}\hspace{\segGap}%
    \begin{subfigure}[b]{\segCell}\centering\includegraphics[width=\segCell,height=\segCell]{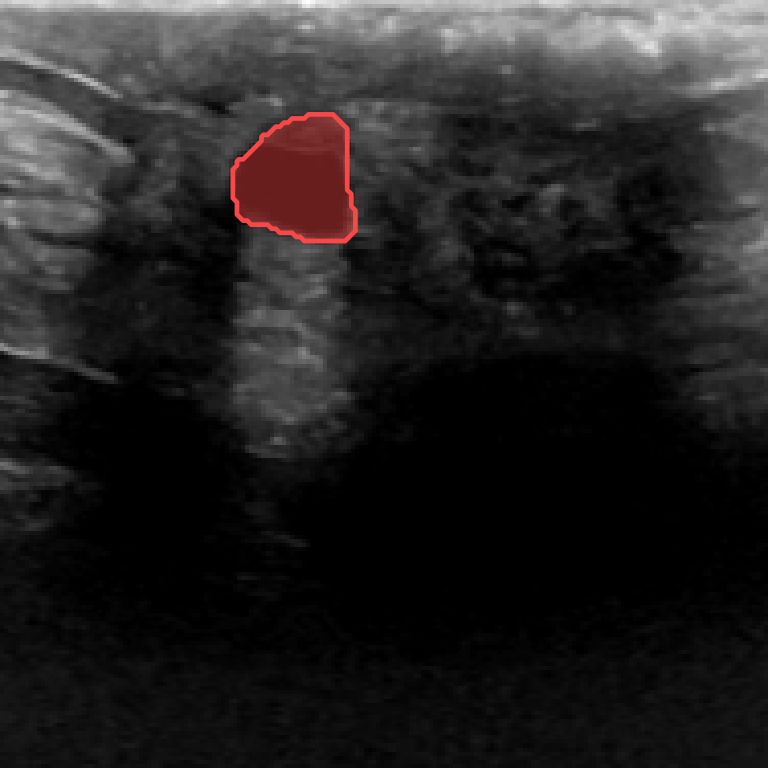}\end{subfigure}\par
    \vspace{\segGap}%
    \noindent
    \parbox[b][\segCell][c]{0.042\textwidth}{\centering\rotatebox{90}{\footnotesize\textbf{Abdominal CT}}}%
    \begin{subfigure}[b]{\segCell}\centering\includegraphics[width=\segCell,height=\segCell]{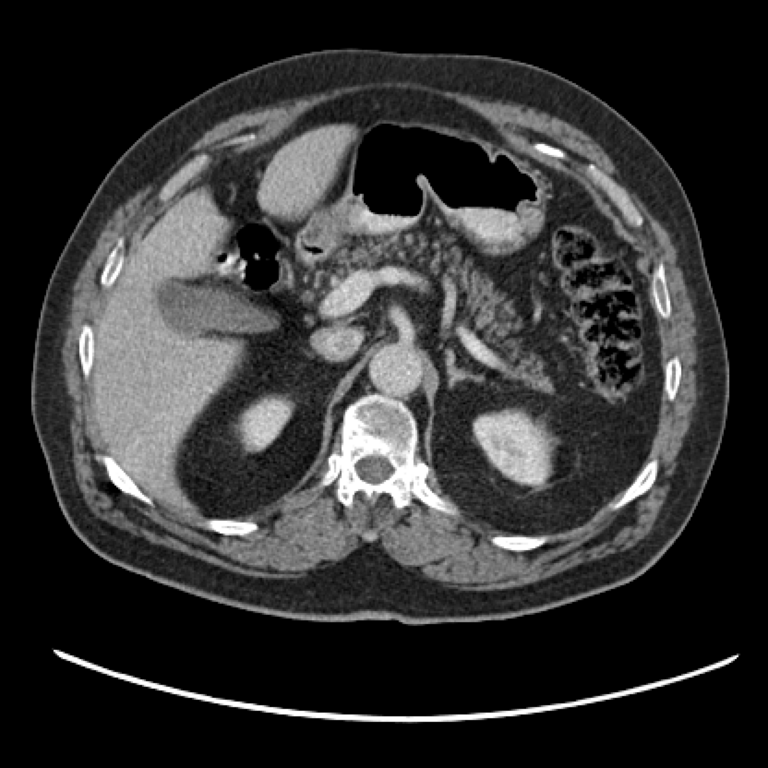}\end{subfigure}\hspace{\segGap}%
    \begin{subfigure}[b]{\segCell}\centering\leavevmode\includegraphics[width=\segCell,height=\segCell]{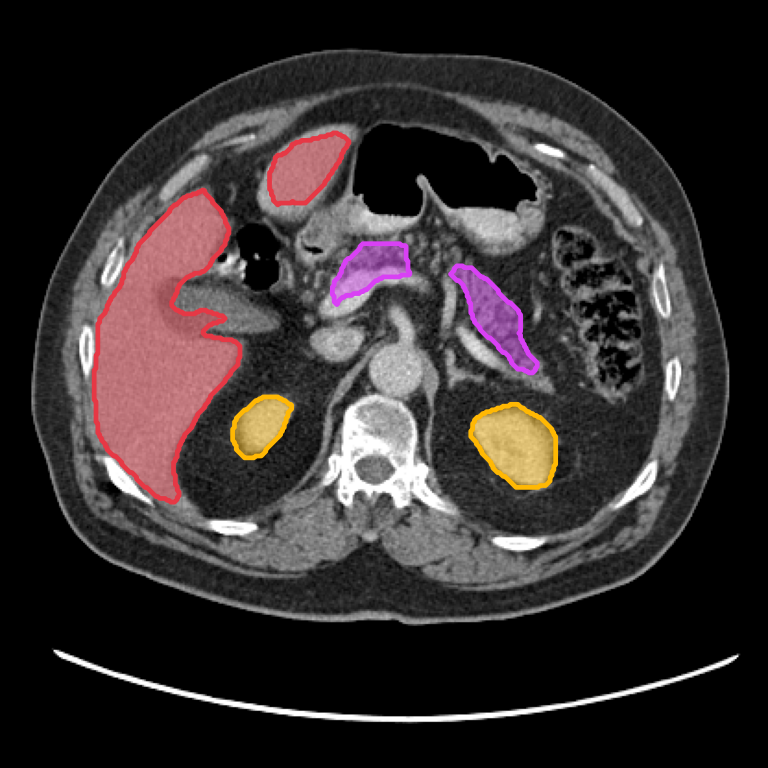}\pavebadge{Dice: 82.4\%}\end{subfigure}\hspace{\segGap}%
    \begin{subfigure}[b]{\segCell}\centering\leavevmode\includegraphics[width=\segCell,height=\segCell]{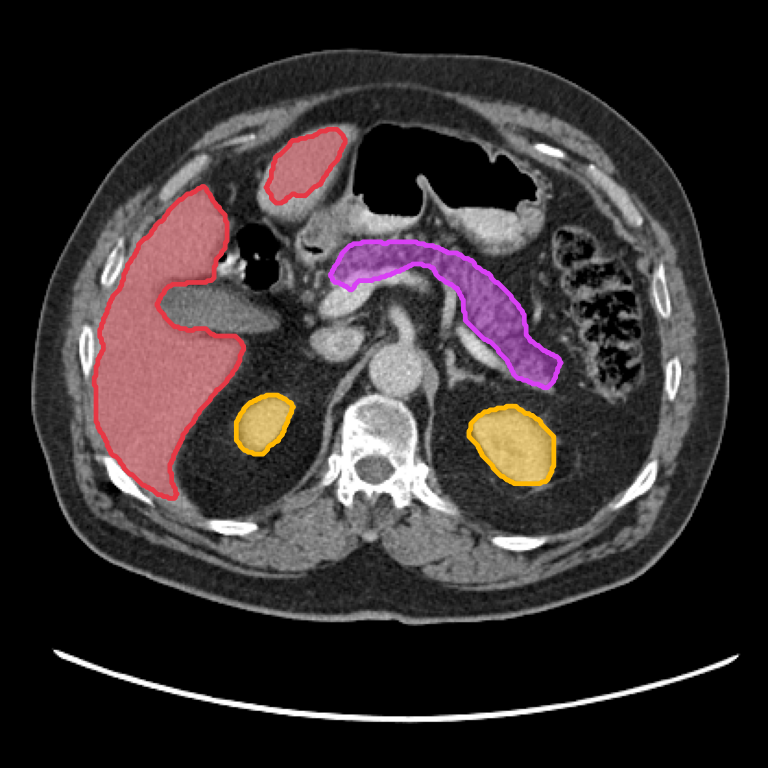}\pavebadge{Dice: 90.3\%}\end{subfigure}\hspace{\segGap}%
    \begin{subfigure}[b]{\segCell}\centering\includegraphics[width=\segCell,height=\segCell]{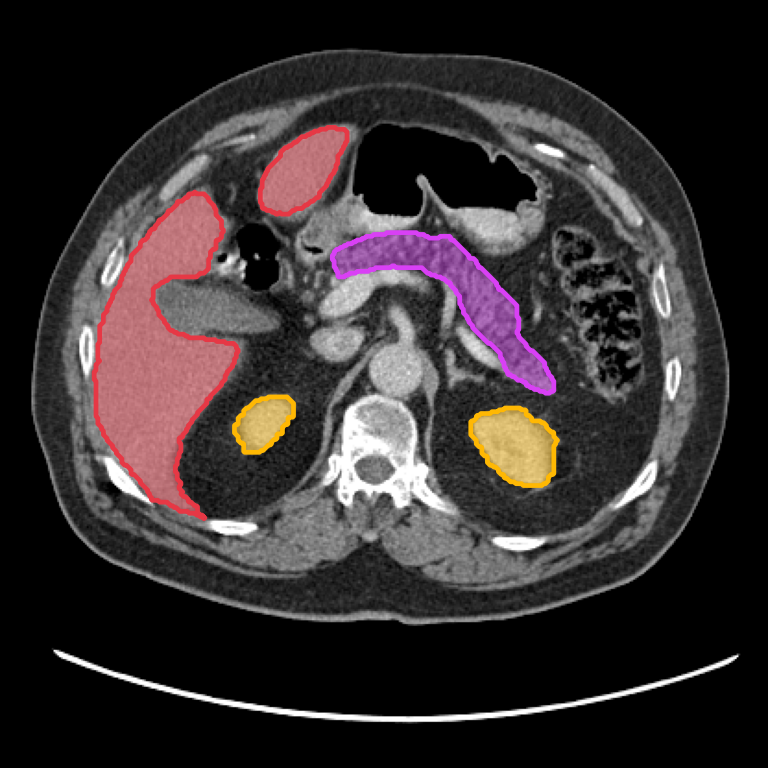}\end{subfigure}\par
    \vspace{\segGap}%
    \noindent
    \parbox[b][\segCell][c]{0.042\textwidth}{\centering\rotatebox{90}{\footnotesize\textbf{Prostate MRI}}}%
    \begin{subfigure}[b]{\segCell}\centering\includegraphics[width=\segCell,height=\segCell]{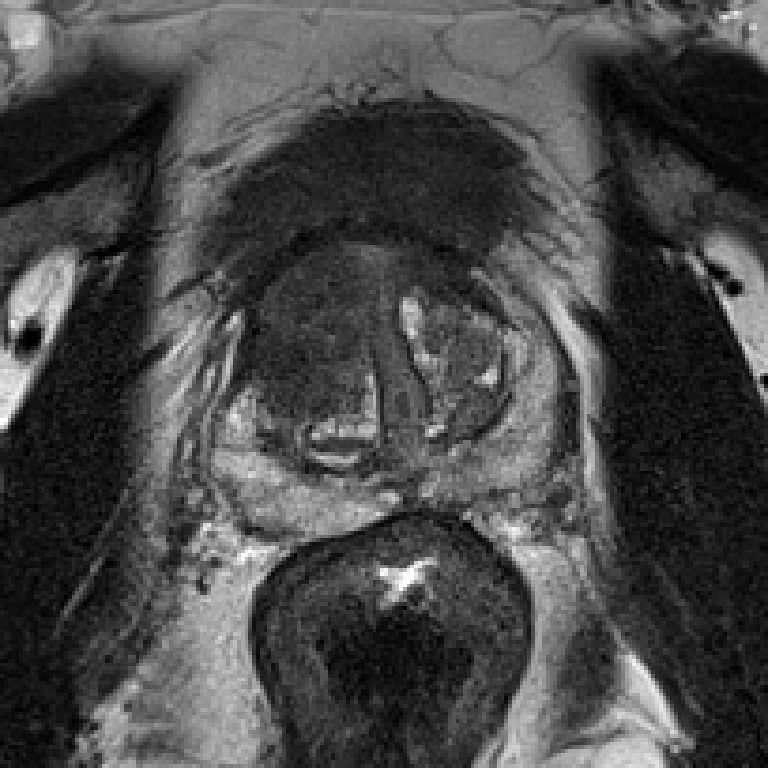}\end{subfigure}\hspace{\segGap}%
    \begin{subfigure}[b]{\segCell}\centering\leavevmode\includegraphics[width=\segCell,height=\segCell]{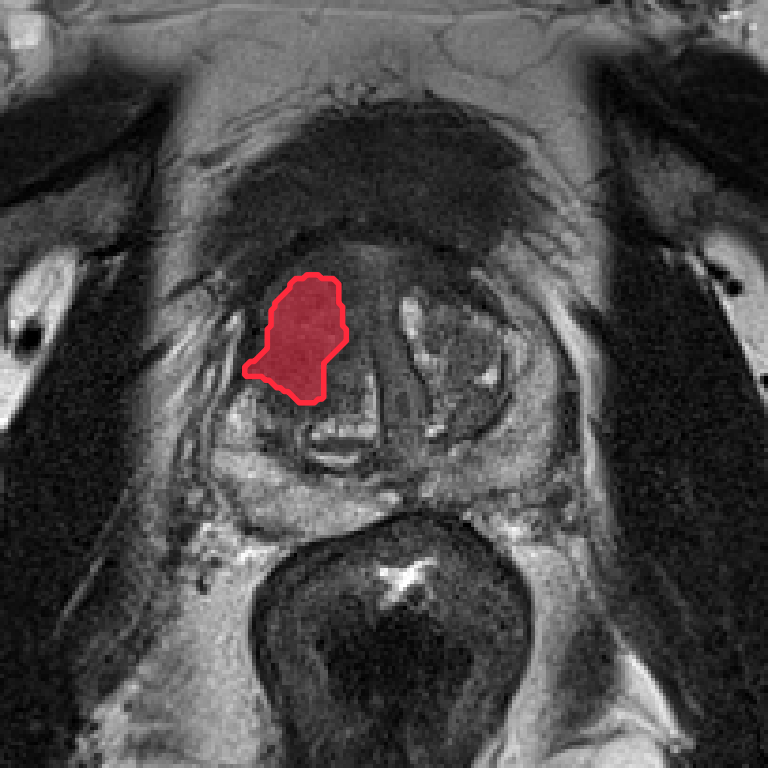}\pavebadge{Dice: 56.1\%}\end{subfigure}\hspace{\segGap}%
    \begin{subfigure}[b]{\segCell}\centering\leavevmode\includegraphics[width=\segCell,height=\segCell]{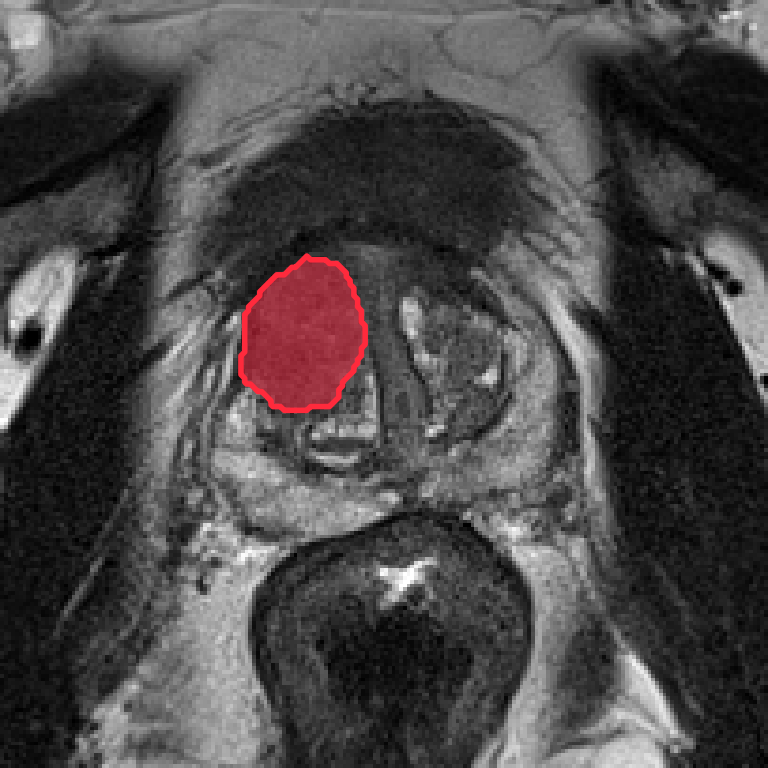}\pavebadge{Dice: 82.9\%}\end{subfigure}\hspace{\segGap}%
    \begin{subfigure}[b]{\segCell}\centering\includegraphics[width=\segCell,height=\segCell]{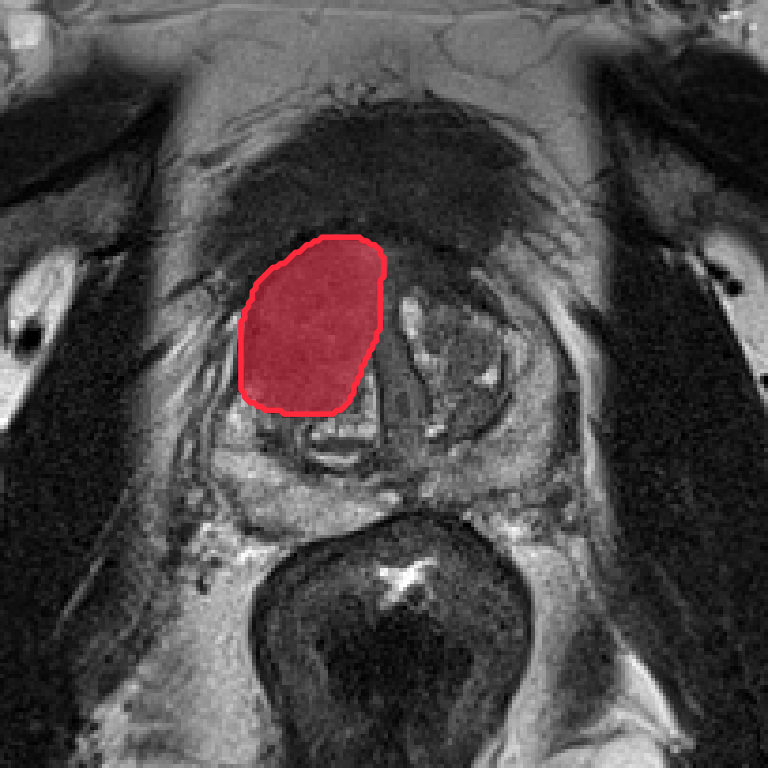}\end{subfigure}\par
    \vspace{4.5pt}%
    {\scriptsize
    \textbf{US:}~\textcolor{segRed}{\rule{6pt}{4.5pt}}\,Breast Lesion
    \qquad
    \textbf{CT:}~\textcolor{segLiver}{\rule{6pt}{4.5pt}}\,Liver\;
    \textcolor{segKidney}{\rule{6pt}{4.5pt}}\,Kidney\;
    \textcolor{segPancreas}{\rule{6pt}{4.5pt}}\,Pancreas
    \qquad
    \textbf{MRI:}~\textcolor{segLesion}{\rule{6pt}{4.5pt}}\,csPCa Lesion\par}
    \endgroup
    \caption{\textbf{Frozen-probe segmentation after 20K steps of joint adaptation.} We compare the DINOv3 recipe and PAVE-MoE on breast ultrasound (BUSI), abdominal CT (AbdomenCT-1K), and prostate MRI (PI-CAI). Dice scores refer to the displayed image or slice.}
    \label{fig:qualitative_maps}
\end{figure*}

%% file: tables/appendices/paired_bootstrap.tex
\begin{table*}[tp]
  \centering
  \small
  \setlength{\tabcolsep}{2pt}
  \renewcommand{\arraystretch}{1.13}
  \newcommand{\paveCI}[3]{$#1\,[#2, #3]$}
  \begin{tabular*}{\textwidth}{@{\extracolsep{\fill}}lccccc@{}}
    \toprule
    \textbf{(a) Main results} & PAVE-Dense vs. & \multicolumn{4}{c}{PAVE-MoE vs.} \\
    \cmidrule(lr){2-2}\cmidrule(lr){3-6}
    Benchmark & DINOv3 Recipe & \textbf{DINOv3 Recipe} & PAVE-Dense & Unadapted DINOv3 & Fine-tuned DINOv3 \\
    \midrule
    ACDC
      & \paveCI{+1.17}{0.79}{1.59} & \paveCI{+0.80}{0.40}{1.24} & \paveCI{-0.37}{-0.60}{-0.16}
      & \paveCI{+1.84}{1.42}{2.32} & \paveCI{-7.08}{-7.56}{-6.60} \\
    PI-CAI Zone
      & \paveCI{+0.40}{0.30}{0.50} & \paveCI{+0.53}{0.41}{0.64} & \paveCI{+0.13}{0.06}{0.20}
      & \paveCI{+1.49}{1.35}{1.64} & \paveCI{-1.92}{-2.03}{-1.80} \\
    AMOS22-CT
      & \paveCI{+2.44}{2.08}{2.80} & \paveCI{+2.86}{2.45}{3.28} & \paveCI{+0.43}{0.27}{0.59}
      & \paveCI{+2.94}{2.50}{3.36} & \paveCI{-16.25}{-16.87}{-15.65} \\
    TotalSeg v2
      & \paveCI{+3.21}{2.06}{4.63} & \paveCI{+3.75}{2.23}{5.37} & \paveCI{+0.53}{-0.0025}{1.16}
      & \paveCI{+11.50}{10.24}{12.73} & \paveCI{-11.11}{-12.44}{-9.83} \\
    Breast (pooled)
      & \paveCI{+1.75}{1.00}{2.59} & \paveCI{+3.16}{2.11}{4.32} & \paveCI{+1.42}{0.59}{2.38}
      & \paveCI{+5.93}{4.48}{7.35} & \paveCI{-3.66}{-5.03}{-2.43} \\
    BUS-BRA
      & \paveCI{+3.22}{2.19}{4.33} & \paveCI{+2.84}{1.61}{4.20} & \paveCI{-0.38}{-1.05}{0.32}
      & \paveCI{+5.00}{3.28}{6.91} & \paveCI{+2.02}{0.58}{3.53} \\
    QaTa-COV19
      & \paveCI{+0.69}{0.39}{1.01} & \paveCI{+1.00}{0.67}{1.36} & \paveCI{+0.31}{0.12}{0.50}
      & \paveCI{+5.23}{4.75}{5.71} & \paveCI{-5.79}{-6.40}{-5.21} \\
    ChestMNIST
      & \paveCI{-0.31}{-0.59}{-0.06} & \paveCI{-0.12}{-0.43}{0.14} & \paveCI{+0.19}{-0.01}{0.37}
      & \paveCI{+3.38}{2.84}{3.83} & \paveCI{-3.64}{-4.20}{-3.14} \\
    \midrule
  \end{tabular*}\par
  \begin{tabular*}{\textwidth}{@{\extracolsep{\fill}}lcccc@{}}
    \multicolumn{5}{@{}l}{
        \textbf{(b) Single-modality PAVE.}
        A6 is the full model.
        The ReCoCo-style control replaces pointwise alignment with regional averaging.
    }\\
    \addlinespace[2pt]
    Contrast & PI-CAI Zone & AMOS22-CT & Breast (pooled) & ChestMNIST \\
    \midrule
    \textbf{A6 vs.\ A0}
      & \paveCI{+1.31}{1.18}{1.46} & \paveCI{+2.76}{2.40}{3.17} & \paveCI{+0.87}{0.09}{1.64} & \paveCI{+3.63}{3.14}{4.10} \\
    A6 vs.\ A1
      & \paveCI{+0.72}{0.62}{0.83} & \paveCI{+2.81}{2.45}{3.17} & \paveCI{+1.29}{0.67}{1.93} & \paveCI{-0.05}{-0.25}{0.13} \\
    A6 vs.\ A2
      & \paveCI{+0.62}{0.52}{0.72} & \paveCI{+3.25}{2.88}{3.63} & \paveCI{+1.20}{0.47}{2.03} & \paveCI{-0.18}{-0.38}{0.01} \\
    A6 vs.\ A3
      & \paveCI{+0.12}{0.06}{0.19} & \paveCI{-0.13}{-0.29}{0.05} & \paveCI{+0.89}{0.24}{1.49} & \paveCI{+0.28}{0.19}{0.36} \\
    A6 vs.\ A4
      & \paveCI{+0.02}{-0.03}{0.08} & \paveCI{+0.26}{0.14}{0.38} & \paveCI{+0.40}{0.07}{0.88} & \paveCI{0.00}{-0.03}{0.03} \\
    A6 vs.\ A5
      & \paveCI{+0.28}{0.19}{0.37} & \paveCI{+2.91}{2.57}{3.30} & \paveCI{+1.79}{0.90}{2.75} & \paveCI{+0.15}{-0.02}{0.32} \\
    \addlinespace[3pt]
    A6 vs.\ ReCoCo-style
      & \paveCI{+0.10}{0.04}{0.16} & \paveCI{-0.13}{-0.26}{-0.0031} & \paveCI{+0.90}{0.45}{1.45} & \paveCI{+0.06}{-0.0005}{0.12} \\
    \addlinespace[3pt]
    A3 vs.\ A1
      & \paveCI{+0.60}{0.49}{0.71} & \paveCI{+2.93}{2.54}{3.33} & \paveCI{+0.40}{-0.33}{1.20} & \paveCI{-0.33}{-0.54}{-0.14} \\
    A4 vs.\ A2
      & \paveCI{+0.59}{0.49}{0.69} & \paveCI{+3.00}{2.63}{3.39} & \paveCI{+0.80}{0.20}{1.49} & \paveCI{-0.18}{-0.38}{0.01} \\
    A2 vs.\ A1
      & \paveCI{+0.10}{0.04}{0.17} & \paveCI{-0.45}{-0.55}{-0.35} & \paveCI{+0.08}{-0.54}{0.65} & \paveCI{+0.13}{0.07}{0.18} \\
    A4 vs.\ A3
      & \paveCI{+0.10}{0.03}{0.16} & \paveCI{-0.38}{-0.53}{-0.22} & \paveCI{+0.49}{-0.19}{1.11} & \paveCI{+0.28}{0.19}{0.37} \\
    \midrule
    \multicolumn{5}{@{}l}{\textbf{(c) Expert routing.} B6 is PAVE-MoE. B0 uses separate encoders for each modality.}\\
    \addlinespace[2pt]
    Contrast & PI-CAI Zone & AMOS22-CT & Breast (pooled) & ChestMNIST \\
    \midrule
    \textbf{B6 vs.\ B0}
      & \paveCI{+0.31}{0.23}{0.40} & \paveCI{+0.35}{0.14}{0.58} & \paveCI{+0.60}{-0.20}{1.42} & \paveCI{+0.36}{0.15}{0.56} \\
    B6 vs.\ B1
      & \paveCI{+0.13}{0.06}{0.20} & \paveCI{+0.43}{0.27}{0.59} & \paveCI{+1.42}{0.59}{2.38} & \paveCI{+0.19}{-0.01}{0.37} \\
    B6 vs.\ B2
      & \paveCI{+0.03}{-0.03}{0.09} & \paveCI{+0.12}{-0.03}{0.27} & \paveCI{+1.30}{0.41}{2.27} & \paveCI{+0.15}{0.0006}{0.30} \\
    B6 vs.\ B3
      & \paveCI{-0.04}{-0.10}{0.02} & \paveCI{+0.05}{-0.08}{0.18} & \paveCI{+0.47}{-0.17}{1.22} & \paveCI{+0.09}{0.0014}{0.18} \\
    B6 vs.\ B4
      & \paveCI{-0.02}{-0.07}{0.04} & \paveCI{+0.11}{-0.01}{0.22} & \paveCI{+0.80}{0.21}{1.53} & \paveCI{+0.15}{0.07}{0.24} \\
    B6 vs.\ B5
      & \paveCI{+0.03}{-0.02}{0.09} & \paveCI{+0.25}{0.14}{0.35} & \paveCI{+0.52}{-0.08}{1.25} & \paveCI{+0.05}{-0.03}{0.13} \\
    \bottomrule
  \end{tabular*}
  \caption{\textbf{Paired performance differences ($\Delta$, pp) with $95\%$ bootstrap confidence intervals.}
    Differences are computed before rounding by subtracting the second model's score from the first.
    Metrics are pooled out-of-fold AUROC for BUS-BRA, macro-AUROC for ChestMNIST, and Dice otherwise.
    Brackets show percentile confidence intervals from $2{,}000$ paired bootstrap replicates (Appendix~\ref{app:subsec_probing}).
    A difference is statistically significant when its interval excludes zero.
    Bold comparison labels highlight the primary contrasts in Tables~\ref{tab:main_results}--\ref{tab:ablation_moe}.}
  \label{tab:paired_bootstrap}
\end{table*}

%% file: tables/appendices/ablation_arch_full.tex
\begin{table*}[tp]
    \centering
    \small
    \setlength{\tabcolsep}{3.5pt}
    \resizebox{\textwidth}{!}{%
    \begin{tabular}{ll*{3}{w{c}{36.25pt}@{}w{c}{36.25pt}}}
        \toprule
        & & \multicolumn{2}{c}{Breast Pooled (542)} & \multicolumn{2}{c}{AMOS22-CT (100)} & \multicolumn{2}{c}{PI-CAI Zone (299)} \\
        \cmidrule(lr){3-4} \cmidrule(lr){5-6} \cmidrule(lr){7-8}
        Variant & Alignment / Masking Setting & Dice & NSD & Dice & NSD & Dice & NSD \\
        \midrule
        A0: DINOv3 Recipe & 2 global + 8 local views & 83.41 & 87.50 & 64.86 & 45.44 & 89.79 & 86.35 \\
        \midrule
        A1: In-Encoder Masking & In-encoder \texttt{[MASK]}, $\lambda_o{=}0$ & 82.99 & 87.04 & 64.81 & 45.67 & 90.38 & 87.85 \\
        A2: In-Encoder Masking + Alignment & Masked view, $\lambda_o{=}0.125$ & 83.07 & 87.11 & 64.36 & 44.83 & 90.48 & 88.02 \\
        \midrule
        A3: No Alignment & Token dropping, $\lambda_o{=}0$ & 83.39 & 87.49 & \textbf{67.75} & \textbf{49.65} & 90.98 & 89.20 \\
        A5: No Masking & Two full views, $\lambda_o{=}0.125$ & 82.48 & 86.57 & 64.71 & 44.92 & 90.82 & 88.76 \\
        \midrule
        A7: Same-View Alignment & Masked view, $\lambda_o{=}0.5$ & 83.13 & 87.13 & 64.99 & 45.72 & 90.94 & 89.00 \\
        A8: Cross-View Alignment & Masked view, $\lambda_o{=}0.5$ & 83.66 & 87.71 & 66.18 & 46.89 & 90.97 & 89.08 \\
        A4: Masked-View Alignment & Cross-view, $\lambda_o{=}0.125$ & 83.87 & 87.93 & 67.36 & 48.79 & 91.07 & 89.35 \\
        A9: Both-View Alignment & Cross-view, $\lambda_o{=}0.125$ per view ($0.25$ total) & \textbf{84.35} & \textbf{88.41} & 67.14 & 48.25 & \textbf{91.13} & \textbf{89.46} \\
        \rowcolor[gray]{0.93}
        \textbf{A6: PAVE (Ours)} & Full-context view, $\lambda_o{=}0.125$ & \underline{84.27} & \underline{88.32} & \underline{67.62} & \underline{48.97} & \underline{91.10} & \underline{89.43} \\
        \bottomrule
    \end{tabular}%
    }
    \caption{\textbf{Single-modality ablations of masked prediction and spatial alignment.}
    We report Dice and normalized surface Dice (NSD) in percent after 20K continued SSL steps and 10K frozen-probe training steps.
    Bold and underlining mark the best and second-best scores in each column, respectively.}
    \label{tab:ablation_arch_full}
\end{table*}

%% file: tables/appendices/patch_size.tex
\begin{table*}[tp]
    \centering
    \small
    \setlength{\tabcolsep}{2pt}
    \renewcommand{\arraystretch}{1.07}
    \newcommand{\patchCI}[2]{\makebox[.111\textwidth]{$[#1, #2]$}}
    \begin{tabular*}{\textwidth}{@{\extracolsep{\fill}}l*{7}{c}@{}}
        \toprule
        & \multicolumn{2}{c}{PI-CAI Zone}
        & \multicolumn{2}{c}{AMOS22-CT}
        & \multicolumn{2}{c}{Breast (pooled)}
        & ChestMNIST \\
        \cmidrule(lr){2-3}\cmidrule(lr){4-5}\cmidrule(lr){6-7}\cmidrule(l){8-8}
        Patch size & Dice & NSD & Dice & NSD & Dice & NSD & Macro-AUROC \\
        \midrule
        Native $16{\times}16$
        & 87.26 & 80.98 & 55.51 & 32.59 & 74.97 & 79.09 & 76.20 \\
        PI-resized $8{\times}8$
        & \textbf{89.92} & \textbf{87.06} & \textbf{65.03} & \textbf{46.50} & \textbf{78.94} & \textbf{83.16} & \textbf{76.66} \\
        \midrule
        $\Delta$ (pp)
        & $+2.66$ & $+6.08$ & $+9.53$ & $+13.91$ & $+3.97$ & $+4.07$ & $+0.46$ \\
        $95\%$ CI (pp)
        & \patchCI{2.51}{2.81}
        & \patchCI{5.71}{6.46}
        & \patchCI{9.03}{10.03}
        & \patchCI{13.28}{14.56}
        & \patchCI{2.64}{5.23}
        & \patchCI{2.74}{5.36}
        & \patchCI{0.08}{0.87} \\
        \bottomrule
    \end{tabular*}
    \caption{\textbf{Effect of patch size on frozen DINOv3 before continued SSL.}
    PI-resized ViT-B/8 is the unadapted baseline in Table~\ref{tab:main_results}.
    Bold marks higher scores (\%).
    We compute $\Delta$ ($8{\times}8$ minus $16{\times}16$) before rounding and estimate $95\%$ CIs from $2{,}000$ paired bootstrap replicates.}
    \label{tab:patch_size}
\end{table*}

%% file: figures/appendices/moe_routing_depth.tex
\begin{figure*}[t]
    \centering
    \captionsetup[subfigure]{font=small,skip=3pt}
    \begin{subfigure}[b]{\linewidth}
        \centering
        \includegraphics[page=1,width=\linewidth]{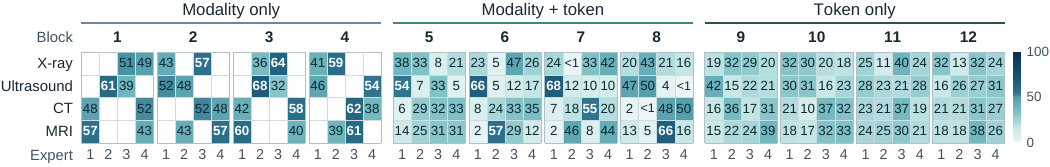}
        \caption{Routing weight by modality and expert, $p_c(e)$ (\%).}
        \label{fig:supp_moe_gate_share}
    \end{subfigure}\par\medskip
    \begin{subfigure}[b]{0.485\linewidth}
        \centering
        \includegraphics[page=2,width=\linewidth]{images/moe_routing_depth_full.pdf}
        \caption{$\mathrm{JS}_4$ and mean effective number of experts per modality.}
        \label{fig:supp_moe_marginal_js}
    \end{subfigure}\hfill
    \begin{subfigure}[b]{0.485\linewidth}
        \centering
        \includegraphics[page=3,width=\linewidth]{images/moe_routing_depth_full.pdf}
        \caption{Frobenius norm of the shared output projection.}
        \label{fig:supp_moe_projection}
    \end{subfigure}
    \caption{\textbf{Individual expert usage in PAVE-MoE after $20{,}000$ steps of continued SSL.}
    Expert indices are local to each block.
    Blank cells indicate zero routing weight.
    Each block's shared output projection $W_\ell^{\uparrow}$ was initialized to zero.}
    \label{fig:supp_moe_depth}
\end{figure*}

%% file: figures/appendices/moe_pair_js.tex
\begin{figure*}[!t]
    \centering
    \captionsetup[subfigure]{font=small,skip=3pt}
    \begin{subfigure}[b]{0.485\linewidth}
        \centering
        \includegraphics[page=1,width=\linewidth]{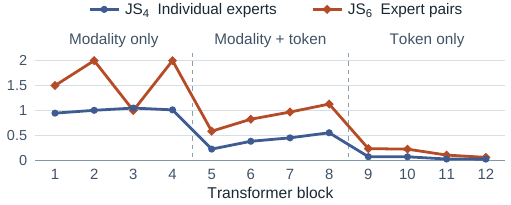}
        \caption{Cross-modal divergence ($\mathrm{JS}_4$ and $\mathrm{JS}_6$, in bits).}
        \label{fig:supp_moe_pair_js}
    \end{subfigure}\hfill
    \begin{subfigure}[b]{0.485\linewidth}
        \centering
        \includegraphics[page=2,width=\linewidth]{images/moe_pair_js_supp.pdf}
        \caption{Mean effective number of expert pairs per modality.}
        \label{fig:supp_moe_pair_diversity}
    \end{subfigure}\par\medskip
    \begin{subfigure}[b]{\linewidth}
        \centering
        \includegraphics[page=3,width=\linewidth]{images/moe_pair_js_supp.pdf}
        \caption{Selection frequency by modality and expert pair, $q_c(a,b)$ (\%).}
        \label{fig:supp_moe_pair_frequency}
    \end{subfigure}
    \caption{\textbf{Cross-modal sharing of expert pairs in PAVE-MoE.}
    In (c), $a{+}b$ denotes the unordered expert pair $\{a,b\}$.
    Blank cells indicate zero selections.
    Values below each heatmap give $\mathrm{JS}_6$ in bits.}
    \label{fig:supp_moe_pairs}
\end{figure*}

%% file: appendices/D_moe_routing_analysis.tex
\section{Extended PAVE-MoE Routing Analysis}\label{app:moe_routing}

\subsection{Expert Sharing Across Depth}\label{subsec:supp_expert_sharing}

After $20{,}000$ steps of continued SSL, we evaluate the PAVE-MoE teacher on the 48 validation images from Sec.~\ref{subsec:exp_ablation} (12 per modality).
For CT and MRI, we use the central slice of each volume.
We retain patches with more than $50\%$ valid pixels and pool them by modality ($44{,}160$ patches per block in total).

\paragraph{Individual Experts and Expert Pairs.}
Quantile balancing regulates the overall selection frequency of each expert across the joint training batch (Appendix~\ref{app:subsec_patch_routing}).
It imposes no explicit constraint on which experts are selected together within each modality or how they are distributed across regions of an image.
Yet similar usage of individual experts can mask different expert pairings, and modalities selecting the same pair may assign different weights to its members.
To capture both aspects, we construct two distributions for each modality and block.
Let $\mathcal{V}_c$ denote the set of valid patches from modality $c$.
Using the selected expert pair $\mathcal{E}_i$ and mixing weights $g_{i,e}$ defined in Sec.~\ref{subsec:method_moe}, we compute
\begin{align}
    p_c(e) &= \frac{1}{|\mathcal{V}_c|}
    \sum_{i\in\mathcal{V}_c} g_{i,e}, \\
    q_c(a,b) &= \frac{1}{|\mathcal{V}_c|}
    \sum_{i\in\mathcal{V}_c}
    \mathbf{1}[\mathcal{E}_i=\{a,b\}],
\end{align}
where $g_{i,e}=0$ for unselected experts and $a<b$.
The distribution $p_c$ captures how each modality allocates routing weight among the four experts (Fig.~\ref{fig:supp_moe_gate_share}), while $q_c$ captures how frequently it selects each of the six unordered expert pairs, irrespective of mixing weights (Fig.~\ref{fig:supp_moe_pair_frequency}).
For example, suppose two patches select expert pairs $\{1,2\}$ and $\{1,3\}$ with mixing weights $(0.8,0.2)$ and $(0.6,0.4)$, respectively.
Averaging their routing weights gives $p_c=(0.7,0.1,0.2,0)$.
Since each pair is selected once, $q_c(1,2)=q_c(1,3)=0.5$.

We denote the Jensen--Shannon divergences across modalities for $\{p_c\}$ and $\{q_c\}$ by $\mathrm{JS}_4$ and $\mathrm{JS}_6$, respectively.
With four equally weighted modalities, both divergences are bounded above by $\log_2 4=2$ bits and vanish when the four distributions coincide.
Lower values thus indicate greater cross-modal sharing.
To quantify routing diversity within each modality, we also compute the effective number of experts or pairs as $2^{H(p)}$, where $H(p)$ is the Shannon entropy in bits of the corresponding distribution $p$.
We then average these counts across modalities.

Comparing blocks~2 and~3 illustrates why both measures are needed (Fig.~\ref{fig:supp_moe_pair_js}).
Across these two blocks, $\mathrm{JS}_4$ remains close to one bit, whereas $\mathrm{JS}_6$ falls from two bits to one.
In both blocks, each expert serves two modalities, and each modality distributes its routing weight roughly evenly between two experts (Fig.~\ref{fig:supp_moe_gate_share}).
What changes is how these experts are paired (Fig.~\ref{fig:supp_moe_pair_frequency}).
In block~2, each modality selects a distinct pair, so the selected pair uniquely identifies the input modality ($\mathrm{JS}_6=2$ bits).
CT and MRI, for example, both select Expert~4 but pair it with Experts~3 and~2, respectively.
In block~3, CT and MRI share Experts~1 and~4, while ultrasound and chest X-ray share Experts~2 and~3.
Knowing the selected pair now narrows the input modality down to two possibilities ($\mathrm{JS}_6=1$ bit).
Even within a shared pair, modalities retain distinct preferences.
Although $q_{\mathrm{CT}}(1,4)=q_{\mathrm{MRI}}(1,4)=1$, CT assigns $58\%$ of its routing weight to Expert~4, whereas MRI assigns $60\%$ to Expert~1.

\paragraph{Cross-Modal Sharing in Deep Blocks.}
In block~3, $\mathrm{JS}_6$ decreases even though each modality still uses a single expert pair.
To examine whether deeper blocks share a broader set of pairs, we track $\mathrm{JS}_6$ alongside the mean effective number of pairs per modality (Figs.~\ref{fig:supp_moe_pair_js} and~\ref{fig:supp_moe_pair_diversity}).
From block~5 to block~8, cross-modal divergence increases while the effective number of pairs declines.
Both trends reverse sharply in block~9, the first block to route solely by token content.
$\mathrm{JS}_6$ drops by $79\%$ from $1.130$ to $0.236$ bits, while the effective number of pairs increases in all four modalities, nearly doubling on average from $2.39$ to $4.54$.
The shift is particularly pronounced in CT and ultrasound (Fig.~\ref{fig:supp_moe_pair_frequency}).
The most frequently selected pair accounts for $95\%$ of CT patches and $92\%$ of ultrasound patches in block~8, but only $42\%$ and $39\%$, respectively, in block~9.
Every modality uses all six expert pairs in each of blocks~9--12.
By block~12, $\mathrm{JS}_6$ falls to $0.061$ bits while the mean effective number of pairs reaches $5.47$ out of six.
Thus, deep routing combines extensive cross-modal sharing with diverse expert selection within each modality.

\input{figures/appendices/moe_spatial_routing}

\subsection{Spatial Expert Specialization}\label{subsec:supp_spatial_specialization}

A modality can use all six expert pairs even if each image uses just one.
We therefore examine whether the diversity observed in Appendix~\ref{subsec:supp_expert_sharing} also emerges within individual images.

Figure~\ref{fig:supp_moe_spatial_maps} visualizes the expert with the highest bias-adjusted selection score at each patch.
In the breast ultrasound example, Expert~1 ranks first throughout the image in block~6.
In block~10, Expert~4 ranks first over most of the lesion and Expert~2 over much of the surrounding tissue, even though continued SSL uses no lesion annotations.
This spatial differentiation is consistent with the routing rule in \mbox{Eq.~\eqref{eq:hier_router}}.
In blocks~5--8, the modality term adds the same expert-specific offsets to the routing logits of every patch in an image, potentially favoring a common set of experts across regions.
In blocks~9--12, this shared term disappears, and the router computes its logits from token content alone.

\paragraph{Expert Pair Diversity.}
For each of the 48 validation images in Appendix~\ref{subsec:supp_expert_sharing}, we compute the distribution of selected expert pairs over valid patches independently in each block.
Each four-block stage yields $48\times4=192$ image--block combinations.
All six expert pairs are used in $99$ of $192$ cases in blocks~5--8.
In blocks~9--12, every image uses at least five expert pairs in every block, with all six used in $184$ of $192$ cases.
Since any given expert belongs to only three of the six possible pairs, this rules out a routing pattern in which one expert remains fixed across the image while only its partner varies.

To account for differences in pair frequencies, we compute the effective number of expert pairs as in Appendix~\ref{subsec:supp_expert_sharing}, now separately for each image.
We average these counts over the four blocks of each stage.
From blocks~5--8 to blocks~9--12, the effective number of pairs increases in \emph{all 48 images}, from $3.06$ to $4.80$ on average (Fig.~\ref{fig:supp_moe_pairs_image}).
This increase extends to frequently selected pairs.
Even when counting only pairs selected by at least $5\%$ of valid patches, the number of qualifying pairs increases in every image, from $3.26$ to $5.11$ on average.
In block~12, each of the six pairs is selected by at least $1\%$ of valid patches in every validation image.

\paragraph{Individual Expert Diversity.}
Although expert pairs vary across patches, one expert could still dominate the routing weights over most of an image.
We therefore examine how evenly individual experts rank first across patches.
The balancing bias used for expert selection can reverse the ranking of the two selected experts, since their mixing weights are computed from the original affinities (Sec.~\ref{subsec:method_moe}).
We assess both rankings to determine whether the observed spatial differentiation also extends to the weights used to combine expert outputs.

For each image and block, we compute the fraction of valid patches on which each expert ranks first, separately for selection scores and mixing weights.
The Shannon entropy of these four fractions ranges from zero when one expert ranks first everywhere to two bits when all four do so equally often.
We again average over the four blocks of each stage.

Under both rankings, mean entropy is higher in blocks~9--12 than in blocks~5--8 for \emph{all 48 images} (Figs.~\ref{fig:supp_moe_entropy_select} and~\ref{fig:supp_moe_entropy_weight}).
Across images, it rises from $1.004$ to $1.762$ bits by selection score and from $0.952$ to $1.689$ bits by mixing weight.
Thus, different experts increasingly receive the larger mixing weight in different parts of the same image, consistent with the spatial patterns in Fig.~\ref{fig:supp_moe_spatial_maps}.

\paragraph{Consistency Across Modalities.}
All three measures show the largest increase in ultrasound, followed by MRI, CT, and chest X-ray (Figs.~\ref{fig:supp_moe_pairs_image}--\ref{fig:supp_moe_entropy_weight}).
Ultrasound exhibits particularly concentrated routing in the intermediate blocks.
For each ultrasound image and block, we identify the dominant expert as the one that most frequently receives the highest mixing weight.
Its mean share of valid patches falls from $88.1\%$ in blocks~5--8 to $44.6\%$ in blocks~9--12.

Despite these differences in the magnitude of the increase, the four modalities reach similar levels of within-image expert-pair diversity in the deep blocks.
The mean effective number of pairs per image ranges from $2.35$ to $3.70$ across modalities in blocks~5--8, but only from $4.69$ to $4.97$ in blocks~9--12.

Together with Appendix~\ref{subsec:supp_expert_sharing}, these findings suggest that deep routing becomes less dependent on modality identity while remaining sensitive to regional differences within an image.
This combination of cross-modal sharing and within-image diversity is not explicitly enforced by batch-level expert balancing.
We next examine whether corresponding anatomical structures favor the same experts across modalities.

\input{tables/appendices/amos_ct_mri_routing}

\subsection{Cross-Modal Anatomical Correspondence}
\label{subsec:supp_amos_routing}

If the regional preferences in Appendix~\ref{subsec:supp_spatial_specialization} reflect anatomy, CT and MRI routing profiles should be more similar for the same structure than for different structures.
We test this prediction on AMOS22 with the frozen PAVE-MoE teacher.
We take the first 50 CT validation volumes after sorting by sample name and all 20 MRI validation volumes.
Sampling two slices per CT volume and five per MRI volume yields 100 slices per modality.
For this analysis, we use reference masks to prioritize slices covering multiple structures and to label each valid patch by its center pixel.
The encoder receives no anatomical labels during continued SSL or inference.

\paragraph{Structure-level routing profiles.}
Of 13 candidate structures, 11 have at least 25 valid patches in each modality.
These are the liver, spleen, left and right kidneys, gallbladder, stomach, aorta, inferior vena cava, pancreas, left adrenal gland, and duodenum.
For each structure, we average the four mixing weights over its patches within each modality and block, assigning zero weight to unselected experts.
Let $C_{ab}^{(\ell)}$ be the cosine similarity between the profiles of CT structure $a$ and MRI structure $b$ in block~$\ell$.
In block~1, modality-only routing gives every CT--MRI structure pair the same high similarity ($0.985$), regardless of anatomy.
We therefore compare the mean similarities of the 11 matched and 110 mismatched pairs using the gap
\begin{equation}
  \Delta_\ell =
  \frac{1}{11}\sum_a C^{(\ell)}_{aa}
  -\frac{1}{110}\sum_{a\ne b} C^{(\ell)}_{ab}.
  \label{eq:supp_amos_gap}
\end{equation}

\begin{samepage}
\paragraph{The transition at block~9.}
Across blocks~5--12, the largest rise in $\Delta_\ell$ (Table~\ref{tab:amos_organ_routing}) and the largest drop in $\mathrm{JS}_6$ (Appendix~\ref{subsec:supp_expert_sharing}) both occur at the transition to token-only routing.
From block~8 to block~9, mean similarity increases by $0.122$ for matched structures and just $0.014$ for mismatched structures.
This selectivity persists throughout the deep blocks.
Even the smallest gap in blocks~9--12 ($0.0957$) exceeds the largest in blocks~5--8 ($0.0373$).
\par
\end{samepage}

\paragraph{Matching structures across modalities.}
Because expert indices are local to each block, we average the four similarity matrices within each stage, then independently select the most similar MRI structure for each CT structure (Fig.~\ref{fig:moe_anatomy}).
In blocks~5--8, the MRI aorta is the closest match for all 11 CT structures, yielding one correct match.
In blocks~9--12, the closest matches span nine distinct MRI structures.
Eight of the 11 matches are correct, including both kidneys on their respective sides.
With the row maxima fixed, only 128 of the $11!$ permutations of MRI labels yield at least eight correct matches (one-sided exact $p=3.21\times10^{-6}$).

\paragraph{Shared experts and relative weights.}
In block~11, Expert~1 receives the highest mixing weight on $97.8\%$ of aortic patches in CT and $90.7\%$ in MRI.
The kidneys illustrate how shared experts can receive different weights.
Experts~2 and~4 receive the two largest mean weights for each kidney in both modalities, with Expert~4 leading in CT and Expert~2 in MRI.

\paragraph{Controlling for organ location.}
Could the predictable locations of the kidneys explain their correct matches?
We first compare CT and MRI patches at identical grid coordinates across all 13 candidate structures.
At each of the 321 coordinates with both matched and mismatched patch pairs, we compute the difference in agreement on the highest-weighted expert.
Averaged equally across coordinates, this difference favors matched structures by $3.2$--$11.7$\,pp in the deep blocks.

We next subtract the mean routing weights at each grid position separately for CT and MRI before recomputing the 11 structure profiles.
To disrupt left--right alignment, we repeat this analysis after horizontally flipping MRI slices and masks, rerunning the encoder and recomputing the MRI means.

For each block and condition, we compute the fraction of all $11!$ permutations of MRI labels that yield a gap at least as large as observed.
After Holm correction across all 24 tests in Table~\ref{tab:amos_organ_routing}, the gap remains positive and significant in every deep block under both controls (adjusted $p<0.036$).
These results suggest that shared location alone cannot explain the anatomical correspondence.
We next examine how this correspondence varies with router inputs.

\input{tables/appendices/moe_routing_ablation}

\subsection{Comparing Routing Schedules}
\label{subsec:supp_moe_ablation}

To understand the transition in Appendix~\ref{subsec:supp_amos_routing}, we compare PAVE-MoE (B6) with three fixed routing schedules.
Each uses the same router inputs as B6 at a different stage (Table~\ref{tab:moe_routing_ablation}).
B3 matches its early blocks, B5 its intermediate blocks, and B4 its deep blocks.
We evaluate all four teachers after $20{,}000$ steps on the 48 images from Appendix~\ref{subsec:supp_expert_sharing} and the AMOS22 slices from Appendix~\ref{subsec:supp_amos_routing}.
For consistency across variants, we recompute all routing statistics using a common inference device and batch size, resulting in minor numerical differences from Table~\ref{tab:amos_organ_routing}.

\paragraph{When routing schedules diverge.}
Like B3, B6 assigns a single expert pair to each modality in each early block.
B3 retains this constraint throughout, so all structures within a modality have identical routing profiles.
B6 introduces token content in block~5 while retaining the modality embedding.

B5 and B6 thus use the same inputs in blocks~5--8.
By block~8, their cross-modal expert-pair divergences are nearly identical ($1.124$ and $1.129$ bits, respectively).
In block~9, $\mathrm{JS}_6$ falls by $6\%$ to $1.061$ bits in B5, which retains the modality input, and by $79\%$ to $0.236$ bits in B6, which switches to token content alone.
Across blocks~9--12, B6 combines the lowest mean divergence ($0.157$ bits) with the largest effective number of pairs per modality ($5.06$ of six).
Thus, the modalities share a wide range of expert pairs.

\paragraph{Anatomical correspondence.}
B4 and B6 both route by token content alone in blocks~9--12 and correctly match eight of the 11 CT structures to their MRI counterparts.
To assess how strongly the routing profiles favor the correct pairing after controlling for position, we average $\Delta_\ell$ over blocks~9--12 under each spatial control from Appendix~\ref{subsec:supp_amos_routing}.
We use this stage mean, $\bar\Delta$, for both the label permutation tests and the direct comparisons between models.

For each variant and control, we rank the true CT--MRI pairing among all $11!$ one-to-one pairings by $\bar\Delta$, applying the same permutation of MRI labels to all four blocks.
This evaluates each pairing as a whole, whereas the row-wise matches in Figure~\ref{fig:moe_anatomy} allow multiple CT structures to select the same MRI structure.

After subtracting mean routing weights at each grid position, the true anatomical pairing ranks first among all $11!$ permutations for B6, compared with 326th for B4.
After horizontally flipping MRI slices and recomputing the residuals, it ranks third for B6 and 578th for B4.
Both rankings for B6 are highly significant (one-sided exact tests, Holm-adjusted $p<4\times10^{-7}$ across three variants and two controls).

\paragraph{Comparing models directly.}
We resample CT and MRI volumes independently with replacement, using the same sampled volumes across models and retaining all selected slices.
We recompute the spatial means and structure profiles in each of $10{,}000$ replicates and report paired $95\%$ percentile intervals.
B6 exceeds B5 in mean residual gap by $0.300$ in the original orientation and $0.277$ after flipping MRI, with both intervals excluding zero.
The estimated differences between B6 and B4 are smaller and both intervals include zero.

\paragraph{Downstream transfer.}
B6 improves AMOS22 CT Dice over B5 by $0.25$\,pp ($95\%$ CI $[0.14,0.35]$, Table~\ref{tab:paired_bootstrap}).
B4 and B6 differ only in their routing inputs before block~9.
Despite matching the same number of anatomical structures across CT and MRI, B6 significantly improves breast lesion Dice over B4 by $0.80$\,pp ($95\%$ CI $[0.21,1.53]$) and ChestMNIST AUROC by $0.15$\,pp ($[0.07,0.24]$).
These results suggest that introducing token content gradually preserves deep cross-modal anatomical correspondence while improving transfer to ultrasound and chest X-ray.

\input{figures/appendices/mri_film}

\subsection{MRI Sequence Conditioning}

All MRI sequences share a tokenizer and, within each early block, the same expert pair and mixing weights.
PAVE-MoE uses the sequence ID only in a residual FiLM layer that accounts for $0.66\%$ of the encoder parameters (Table~\ref{tab:appendix_hparams}).
Its scale and shift vectors, $\gamma_s$ and $\beta_s$, start at zero.
Figure~\ref{fig:supp_mri_film} compares these vectors across seven groups after $20{,}000$ steps of continued SSL.

The three PI-CAI inputs (T2, DWI, and ADC) correspond to the three groups with the largest scale and shift norms.
Despite similar scale norms ($2.40$ and $2.38$), T2 and ADC have the lowest cosine similarities of all 21 pairs for both scale ($0.528$) and shift ($0.691$).
DWI and ADC are mutual nearest neighbors for both scale ($0.873$) and shift ($0.942$).

For every pair, the scale vectors are less aligned than the shift vectors.
In Eq.~\eqref{eq:mri_film}, $\beta_s$ adds a fixed offset to each token, while $\gamma_s$ reweights its normalized features channel by channel.
FiLM can thus emphasize different channels across MRI sequences even when they share the same early experts.

%% file: figures/appendices/moe_spatial_routing.tex
\begin{figure*}[p]
    \centering
    \captionsetup[subfigure]{font=small,skip=3pt}
    \begin{subfigure}[b]{\linewidth}
        \centering
        {\small\sffamily
        \hspace*{0.038\linewidth}%
        \makebox[0.192\linewidth]{Input}%
        \makebox[0.192\linewidth]{Block 6 (M+T)}%
        \makebox[0.192\linewidth]{Block 8 (M+T)}%
        \makebox[0.192\linewidth]{Block 10 (T)}%
        \makebox[0.192\linewidth]{Block 12 (T)}\par}
        \smallskip
        \includegraphics[width=\linewidth,trim=0 0 0 26bp,clip]{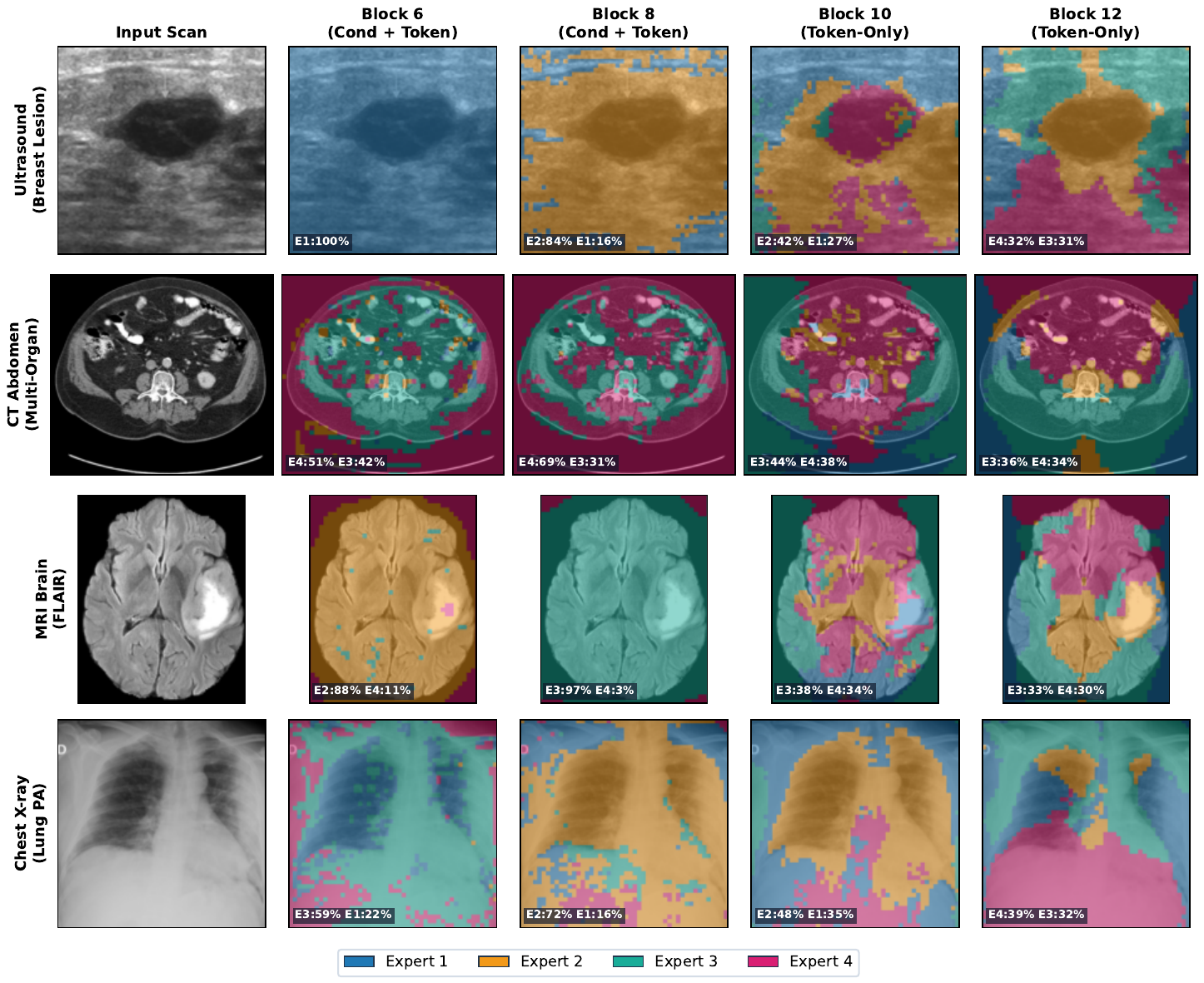}
        \caption{Spatial routing in four examples at $384{\times}384$ resolution.}
        \label{fig:supp_moe_spatial_maps}
    \end{subfigure}\par\medskip
    \begin{subfigure}[b]{0.375\linewidth}
        \centering
        \includegraphics[page=1,width=\linewidth]{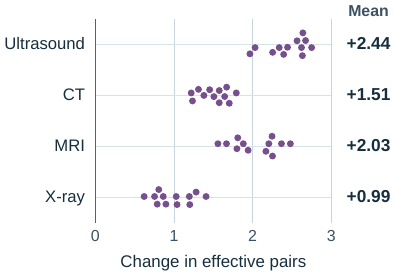}
        \captionsetup{margin={0.226667\linewidth,0.143\linewidth},singlelinecheck=false,justification=centering}
        \caption{Expert-pair diversity.}
        \label{fig:supp_moe_pairs_image}
    \end{subfigure}\hfill
    \begin{subfigure}[b]{0.29\linewidth}
        \centering
        \includegraphics[page=2,width=\linewidth]{images/moe_spatial_entropy.pdf}
        \captionsetup{margin={0pt,0.185\linewidth},singlelinecheck=false,justification=centering}
        \caption{Top-1 by selection score.}
        \label{fig:supp_moe_entropy_select}
    \end{subfigure}\hfill
    \begin{subfigure}[b]{0.29\linewidth}
        \centering
        \includegraphics[page=3,width=\linewidth]{images/moe_spatial_entropy.pdf}
        \captionsetup{margin={0pt,0.185\linewidth},singlelinecheck=false,justification=centering}
        \caption{Top-1 by mixing weight.}
        \label{fig:supp_moe_entropy_weight}
    \end{subfigure}
    \caption{\textbf{Within-image expert diversity in PAVE-MoE.}
    In (a), colors indicate the expert with the highest bias-adjusted selection score.
    Percentages show the area shares of up to two leading experts after padding removal.
    Expert indices are local to each block.
    In (b)--(d), each dot represents one validation image ($256{\times}256$, 12 per modality).
    The horizontal position gives the mean over blocks~9--12 minus the mean over blocks~5--8.
    Vertical offsets separate nearby points. All three measures increase in every image.}
    \label{fig:supp_moe_spatial}
\end{figure*}

%% file: tables/appendices/amos_ct_mri_routing.tex
\begin{table*}[t]
  \centering
  \small
  \setlength{\tabcolsep}{3pt}
  \renewcommand{\arraystretch}{1.12}
  \begin{tabular*}{\linewidth}{@{\extracolsep{\fill}}lcccccccccc@{}}
  \toprule
  & & \multicolumn{4}{c}{Original profiles} & \multicolumn{2}{c}{Residual profiles} &
  \multicolumn{2}{c}{Residuals after flip} & Same location \\
  \cmidrule(lr){3-6}\cmidrule(lr){7-8}\cmidrule(lr){9-10}\cmidrule(l){11-11}
  Block & Router & Matched & Mismatched & $\Delta_\ell$ & $p_{\rm Holm}$ &
  $\Delta_\ell$ & $p_{\rm Holm}$ & $\Delta_\ell$ & $p_{\rm Holm}$ & Top-1 gap (pp) \\
  \midrule
  5 & \multirow{4}{*}{M+T} & 0.918 & 0.881 & 0.0373 & $<0.001$ & $0.577$ & 0.0175 & $0.530$ & 0.0236 & $+5.68$ \\
  6 &  & 0.744 & 0.736 & 0.0081 & 0.0177 & $0.439$ & 0.0336 & $0.274$ & 0.2356 & $+0.40$ \\
  7 &  & 0.692 & 0.676 & 0.0164 & 0.0166 & $0.470$ & 0.0336 & $0.381$ & 0.0983 & $+0.07$ \\
  8 &  & 0.851 & 0.850 & 0.0002 & 0.7423 & $0.106$ & 0.7423 & $-0.029$ & 0.7423 & $+2.32$ \\
  \midrule
  9 & \multirow{4}{*}{T} & 0.973 & 0.864 & 0.1091 & $<0.001$ & $0.682$ & $<0.001$ & $0.547$ & 0.0163 & $+11.72$ \\
  10 &  & 0.972 & 0.876 & 0.0957 & $<0.001$ & $0.382$ & 0.0358 & $0.415$ & 0.0336 & $+3.19$ \\
  11 &  & 0.957 & 0.833 & 0.1243 & $<0.001$ & $0.474$ & 0.0123 & $0.441$ & 0.0020 & $+6.59$ \\
  12 &  & 0.953 & 0.841 & 0.1123 & $<0.001$ & $0.633$ & 0.0123 & $0.629$ & 0.0123 & $+7.79$ \\
  \bottomrule
  \end{tabular*}
  \caption{\textbf{CT--MRI anatomical correspondence in PAVE-MoE on AMOS22.}
  $\Delta_\ell$ is the difference in mean cosine similarity between matched and mismatched structures, computed before rounding.
  We subtract each modality's mean weights at each grid position and recompute them after flipping MRI slices.
  We apply Holm correction to one-sided exact permutation $p$-values across all 24 tests.
  The last column compares top-1 agreement for matched and mismatched patches at identical grid coordinates.}
  \label{tab:amos_organ_routing}
\end{table*}

%% file: tables/appendices/moe_routing_ablation.tex
\begin{table*}[t]
  \centering
  \small
  \setlength{\tabcolsep}{3pt}
  \renewcommand{\arraystretch}{1.09}
  \begin{tabular*}{\linewidth}{@{\extracolsep{\fill}}lccccccccc@{}}
    \toprule
    & \multicolumn{3}{c}{Router inputs} & \multicolumn{3}{c}{Cross-modal $\mathrm{JS}_6$ (bits)} &
      \multicolumn{3}{c}{Effective pairs per modality} \\
    \cmidrule(lr){2-4}\cmidrule(lr){5-7}\cmidrule(l){8-10}
    Variant & 1--4 & 5--8 & 9--12 & 1--4 & 5--8 & 9--12 & 1--4 & 5--8 & 9--12 \\
    \midrule
    B3 & M & M & M & 1.625 & 1.625 & 1.875 & 1.00 & 1.00 & 1.00 \\
    B4 & T & T & T & 0.272 & 0.277 & 0.220 & 4.57 & 4.85 & 4.77 \\
    B5 & M+T & M+T & M+T & 0.784 & 0.866 & 0.725 & 3.29 & 3.21 & 3.53 \\
    \textbf{B6} & M & M+T & T & 1.625 & 0.877 & \textbf{0.157} & 1.00 & 3.16 & \textbf{5.06} \\
    \bottomrule
  \end{tabular*}\par\smallskip
  \begin{tabular*}{\linewidth}{@{\extracolsep{\fill}}lcccccccc@{}}
    \toprule
    & \multicolumn{2}{c}{Original profiles} & \multicolumn{3}{c}{Residual profiles} &
      \multicolumn{3}{c}{Residuals after MRI flip} \\
    \cmidrule(lr){2-3}\cmidrule(lr){4-6}\cmidrule(l){7-9}
    Variant & Matches & $\bar\Delta$ & $\bar\Delta$ & Rank & B6 $-$ row [95\% CI] &
      $\bar\Delta$ & Rank & B6 $-$ row [95\% CI] \\
    \midrule
    B3 & -- & 0.000 & -- & -- & -- & -- & -- & -- \\
    B4 & 8/11 & 0.135 & 0.422 & 326 & $+0.121\,[-0.002,0.217]$ &
      0.391 & 578 & $+0.121\,[-0.003,0.192]$ \\
    B5 & 3/11 & 0.099 & 0.244 & 134,989 & $+0.300\,[0.136,0.337]$ &
      0.235 & 169,635 & $+0.277\,[0.119,0.303]$ \\
    \textbf{B6} & 8/11 & 0.111 & \textbf{0.544} & \textbf{1} & -- &
      \textbf{0.512} & \textbf{3} & -- \\
    \bottomrule
  \end{tabular*}
  \caption{\textbf{Expert sharing and CT--MRI anatomical correspondence across routing schedules.}
    The upper panel reports four-block means. M denotes modality identity and T denotes token content.
    In the lower panel, $\bar\Delta$ is the mean matched-minus-mismatched cosine similarity gap across blocks~9--12 on AMOS22.
    Matches count rows with a diagonal maximum. Rank orders the true anatomical pairing among all $11!$ one-to-one pairings by decreasing $\bar\Delta$.
    Brackets give paired volume bootstrap intervals for differences in $\bar\Delta$.
    In B3 all matches tie and residual cosine similarity is undefined.}
  \label{tab:moe_routing_ablation}
\end{table*}

%% file: figures/appendices/mri_film.tex
\begin{figure}[th]
    \centering
    \includegraphics[width=\linewidth]{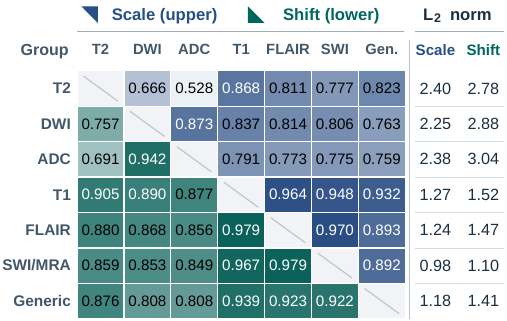}
    \caption{\textbf{FiLM vectors by MRI sequence group.}
    Darker cells indicate higher cosine similarity.
    T1 includes in-phase and opposed-phase images, T2 includes T2-SPIR, and SWI and MRA share one embedding.
    Generic is the fallback group.}
    \label{fig:supp_mri_film}
\end{figure}

%% file: appendices/B_implementation_details.tex
\input{tables/appendices/hyperparams_params}

\section{Implementation Details, Algorithm, and Probing Protocols}\label{app:impl}

\subsection{Architecture Specifications and Parameter Budget}\label{app:subsec_arch_specs}

Table~\ref{tab:appendix_hparams} summarizes the architecture, training hyperparameters, and inference parameter counts of PAVE and PAVE-MoE.
PAVE-Dense~(B1) introduces modality-specific patch tokenizers with minimal parameter overhead ($85.64$M vs.\ $85.20$M for single-modality PAVE), retaining the same active parameter count per input.

To examine whether increased dense capacity alone accounts for the gains of PAVE-MoE, we construct PAVE-Wide~(B2) with the same modality-specific tokenizers and MRI sequence conditioning as PAVE-MoE~(B6).
We widen the FFN hidden dimension from $3{,}072$ to $8{,}064$ in every block using function-preserving initialization.
The resulting dense encoder matches PAVE-MoE in total parameter count to within $0.1\%$ ($178.90$M vs.\ $179.07$M).
Through Top-2 routing among four low-rank SwiGLU experts per block, PAVE-MoE activates approximately \textbf{24\% fewer parameters per spatial token} than PAVE-Wide across all four modalities while achieving higher scores on all four ablation benchmarks.

Across B3--B6, we vary only the router inputs at each depth while keeping the backbone, expert architecture, quantile balancing mechanism, and training protocol fixed.
All four variants have nearly identical parameter counts ($179.05$--$179.07$M).

For continued SSL, we sample square global views from dataset-specific resolution pools spanning $160$--$624$\,px (X-ray), $128$--$512$\,px (ultrasound), $96$--$448$\,px (CT), and $192$--$512$\,px (MRI).
The DINOv3 recipe additionally uses eight local views per image.
For joint training with this recipe, we sample four local crops within each global crop window, covering $25$--$50\%$ of its area for CT and MRI, with dataset-specific ranges from $[0.20,0.50]$ to $[0.35,0.60]$ for X-ray and ultrasound.
Local views use half the global side length, rounded down to a multiple of eight.

During continued SSL, the student backbone uses stochastic depth with a drop rate of $0.1$.
We apply weight decay ($0.04$) to matrix weights, excluding normalization parameters, biases, special tokens, MRI FiLM parameters, and zero-initialized $W_\ell^{\uparrow}$ projections.

\paragraph{Regularization during Continued SSL.}
All methods retain image-level DINO self-distillation.
We omit KoLeo and Gram anchoring throughout, including in both DINOv3 multi-crop baselines (Table~\ref{tab:appendix_hparams}).
With four samples per modality per GPU, computing KoLeo locally would leave only three candidate neighbors per sample for each global view.
We use a single EMA teacher throughout the $20{,}000$ adaptation steps, avoiding the additional Gram teacher used during DINOv3's refinement stage~\cite{simeoni2025dinov3}.
MedDINOv3~\cite{li2025meddinov3} likewise reports little change in AMOS22 Dice after introducing Gram anchoring.

Under these settings, the jointly trained DINOv3 recipe improves over unadapted DINOv3 on all eight benchmarks (Table~\ref{tab:main_results}).
In single-modality adaptation, all three variants that combine token dropping with a predictor (A3, A4, and A6) improve over the same initialization on all four benchmarks (Tables~\ref{tab:main_results} and~\ref{tab:ablation_arch}).

\subsection{Joint Training Across Modalities}\label{app:subsec_algorithm}

Algorithm~\ref{alg:pave} summarizes one joint training step for PAVE-Dense and PAVE-MoE.

We train the shared encoder and predictor by giving equal weight to the PAVE loss of each modality.
To avoid cross-modal competition for prototypes, we apply Sinkhorn--Knopp normalization~\cite{caron2020swav} independently within each modality.
For global targets, we pool teacher logits across all $A{=}4$ accumulation rounds.
For patch targets, we pool valid patches from both views within each microbatch.

Both patch objectives reuse the same teacher target grid $q^m$, so cross-view alignment requires no additional teacher forward pass.
We accumulate gradients one modality microbatch at a time, releasing student activations before processing the next microbatch.
This limits peak activation memory while maintaining an effective batch size of $32$ per modality ($128$ in total).

\input{algorithms/appendices/joint_training}

\subsection{Patch Validity, Targets, and Routing}\label{app:subsec_patch_routing}

\paragraph{Spatial Coordinates and Patch Validity.}
For each input $X\in\mathbb R^{3\times H\times W}$, we average the binary field-of-view mask over each $8\times8$ patch to obtain its valid fraction $v_i$.
The encoder excludes fully padded patches ($v_i{=}0$) from attention.
We compute 2D RoPE~\cite{su2024roformer} coordinates before token dropping by mapping patch centers in each unpadded view to $[-1,1]^2$.
Visible tokens retain their original spatial coordinates, and the predictor restores the full grid by inserting learnable mask tokens at the dropped positions.

\paragraph{Teacher Targets and Clustering.}
For a set $I$ of valid patches ($v_i{>}0$), we define the normalized area weight $w_i(I)=v_i/\sum_{j\in I}v_j$.
Let $\bar z_i$ denote the detached teacher feature at patch $i$ and $c_\psi$ the bias-free linear clustering head.
Over all valid patches $I$ of each view, we minimize
\begin{equation}
    \mathcal L_{\mathrm{cluster}}
    =\sum_{i\in I}w_i(I)
    \mathcal L_{\mathrm{CE}}\!\left(
    q_i,\operatorname{softmax}
    \left(\frac{c_\psi(\bar z_i)}{\tau_s}\right)
    \right).
    \label{eq:cluster_loss}
\end{equation}
We average over views and samples, treating the Sinkhorn assignments $q_i$ as fixed and updating only $\psi$.
Masked prediction uses the same area weighting $w_j(\mathcal M)$ over the masked subset to account for partially padded patches.

\paragraph{Bilinear Cross-View Supervision.}
Let $M^v$ map pixel centers in view $v$ to the original image plane.
We map each valid full-view patch center to the teacher grid of $X^m$ via $(M^m)^{-1}M^f$, retaining correspondences with four valid neighbors.
We uniformly sample up to $K_o{=}128$ such correspondences per view pair.
The overlap loss averages equally over sampled correspondences within each pair and then over nonempty pairs.

For neighboring teacher distributions $q_j^m$ and nonnegative bilinear weights $\alpha_j$ summing to one, let $\tilde q=\sum_j\alpha_j q_j^m$.
The entropy of the interpolated target satisfies the weighted Jensen--Shannon identity
\[
    H(\tilde q)-\sum_j\alpha_j H(q_j^m)
    =\sum_j\alpha_j
    D_{\mathrm{KL}}(q_j^m\Vert\tilde q)\geq 0,
\]
where $H$ denotes Shannon entropy.
Interpolation preserves the common target when the contributing teacher distributions agree.
Where they differ, as may occur near organ or lesion boundaries, the interpolated target has higher entropy than the weighted mean of their individual entropies, providing softer supervision in regions of local prototype disagreement.

\paragraph{MRI Sequence Conditioning.}
We group MRI sequences into T1, T2, FLAIR, SWI, DWI, ADC, and a generic fallback.
Given a sequence embedding $e_s$, we apply residual FiLM~\cite{perez2018film} to MRI tokens only,
\begin{align}
    [\gamma_s,\beta_s]
    &=W_{\mathrm{FiLM}}e_s+b_{\mathrm{FiLM}},\nonumber\\
    \tilde x_i
    &=x_i+\gamma_s\odot\operatorname{RMSNorm}(x_i)+\beta_s,
    \label{eq:mri_film}
\end{align}
with affine-free RMS normalization~\cite{zhang2019rmsnorm}.
We zero-initialize $W_{\mathrm{FiLM}}$ and $b_{\mathrm{FiLM}}$ so that the modulation starts as an identity mapping and learns sequence-specific adjustments during adaptation.

\paragraph{Expert Routing and Quantile Balancing.}
In the intermediate blocks (5--8), we zero-initialize $W_\ell^c$ so that the routers initially rely on token features and learn an explicit modality contribution during adaptation.
Given router affinities $a_{\ell,i}=\sigma(z_{\ell,i})$, we select experts using biased affinities and compute their mixing weights from the original affinities,
\begin{align}
    \mathcal E_{\ell,i}
    &=\operatorname{Top2}(a_{\ell,i}+b_\ell^{\mathrm{QB}}),
    \nonumber\\
    g_{\ell,i,e}
    &=\frac{a_{\ell,i,e}}
    {\sum_{j\in\mathcal E_{\ell,i}}a_{\ell,i,j}},
    \quad e\in\mathcal E_{\ell,i}.
    \label{eq:qb_gate}
\end{align}

We balance expert usage across the joint batch without an auxiliary loss.
Each block maintains a single bias vector shared across all four modalities, allowing individual modalities to develop distinct expert preferences.

Let $c_{\ell,i}$ denote the $(k{+}1)$-th largest biased affinity for token $i$ in block $\ell$.
The bias required for expert $e$ to reach this threshold is $r_{\ell,i,e}=c_{\ell,i}-a_{\ell,i,e}$.
After the 2,000-step warmup, we estimate the $(k/E)$-quantile $\hat b_{\ell,e}$ of these values over all routed tokens in each optimizer step and center the resulting biases,
\[
    b_{\ell,e}^{\mathrm{QB}}
    \leftarrow
    \hat b_{\ell,e}
    -\frac{1}{E}\sum_{e'=1}^{E}\hat b_{\ell,e'}.
\]
With $k{=}2$ and $E{=}4$, each expert targets half of the routed tokens across the joint batch.
The teacher copies the selection biases directly and updates continuous parameters via EMA.

\subsection{Downstream Evaluation Protocols}
\label{app:subsec_probing}

\paragraph{Frozen Probing Protocol.}
All encoders in the main experiments, including unadapted DINOv3, use $8{\times}8$ patches.
Within each benchmark, we match the data splits, augmentations, prediction head architectures, and training budgets across encoders.
We freeze the entire encoder and train only the task-specific prediction heads.
For continued-SSL models, we use the EMA teacher after $20{,}000$ updates.

\paragraph{2D Classification.}
We concatenate the final-layer \texttt{[CLS]} embedding with the validity-weighted mean of patch features.
Following DINOv3~\cite{simeoni2025dinov3}, we train 13 linear classifiers in parallel using SGD (momentum $0.9$, cosine decay), with learning rates ranging from $10^{-5}$ to $10^{-1}$ scaled by $\mathrm{batch\ size}/256$.
At the final epoch, we select a single classifier using validation performance.

For ChestMNIST, we train for 10 epochs with batch size 64 and unweighted binary cross-entropy over 14 findings, reporting test macro-AUROC.
For BUS-BRA, we follow the official patient-disjoint five-fold protocol, using fold $k$ for testing, the next fold cyclically for validation, and the remaining three for training.
We train for 20 epochs per fold with batch size 32 and two-class cross-entropy, and report pooled out-of-fold AUROC.

\paragraph{2D Segmentation.}
For breast lesion and chest X-ray segmentation, we apply a pointwise $1{\times}1$ convolution to frozen patch features after dropout ($0.1$) and validity-aware batch normalization.
We optimize equally weighted cross-entropy and Dice losses using AdamW for $10{,}000$ updates, with batch size 16, learning rate $10^{-3}$, weight decay $10^{-3}$, and a one-cycle schedule with $1{,}000$ warmup steps.
We restore predicted masks to the original image resolution by nearest-neighbor interpolation and compute normalized surface Dice (NSD) with a two-pixel tolerance.

For the independent MontShen-Lung benchmark, we stratify 704 radiographs by data source and tuberculosis status, using 563 for training and 141 for validation (28 Montgomery and 113 Shenzhen).
We apply the same frozen segmentation protocol.

\paragraph{3D Segmentation.}
We independently encode axial slices with the frozen 2D backbone and stack their spatial features in slice order, preserving one feature plane per slice ($z{=}1$).
A single pointwise $1{\times}1{\times}1$ convolution predicts segmentation logits for CT and cardiac MRI, followed by trilinear upsampling to voxel resolution.
This enables volumetric segmentation without a learned 3D decoder or cross-slice aggregation.

We train the segmentation heads for $10{,}000$ updates with batch size 8, learning rate $10^{-3}$, weight decay $10^{-3}$, and $1{,}000$ warmup steps.
For AMOS22-CT, TotalSegmentator~v2, and ACDC, we use binary cross-entropy and foreground soft Dice losses with the SAT-DS label definitions.
The four ACDC targets comprise the right ventricular cavity, left ventricular myocardium, left ventricular cavity, and the union of both ventricular cavities.
Following the TotalSegmentator evaluation code~\cite{wasserthal2023totalsegmentator}, we average Dice for each structure over scans in which it is present in the ground truth, then equally across structures (Tables~\ref{tab:main_results} and~\ref{tab:fullft}).

For the qualitative abdominal CT comparison in Fig.~\ref{fig:qualitative_maps}, we pool AbdomenCT-1K (790 training and 198 validation scans) and AMOS22-CT (200 training and 100 validation scans) to segment the liver, kidneys, spleen, and pancreas.
We train with equally weighted cross-entropy and Dice losses and average Dice and NSD (1\,mm tolerance) over the four organs within each scan, then across all 298 validation scans.

\input{tables/appendices/efficiency}

\paragraph{Multi-Sequence Prostate MRI.}
For PI-CAI, we independently encode co-registered T2W, ADC, and high-$b$-value DWI slices using the same frozen encoder.
We concatenate their features at each spatial location and jointly train three separate pointwise MLP heads, each with two hidden layers of width 384.
The whole-gland and clinically significant prostate cancer (csPCa) lesion heads use binary cross-entropy and Dice losses.
The zonal segmentation head uses masked cross-entropy and foreground macro soft Dice.
We train for $10{,}000$ updates with batch size 8, learning rate $10^{-3}$, and weight decay $10^{-3}$.

For zonal segmentation, we average Dice over the peripheral and transition zones within each study, then across all 299 validation studies.
We use a 1\,mm tolerance for NSD.

For case-level AUROC, we rank studies by the highest score among lesion candidates extracted with \texttt{dynamic-fast}.
We score each candidate using the negative log of its minimum background probability to preserve ranking when lesion probabilities round to one.

\paragraph{End-to-End Fine-Tuning.}
We directly fine-tune DINOv3 on all eight main benchmarks.
On the four 2D benchmarks and TotalSegmentator~v2, we compare all four initializations (Appendix~\ref{app:fullft}).
We retain the data splits, augmentations, task losses, prediction head architectures, and training budgets used for frozen probing.
For classification, we jointly optimize a single linear head with the encoder.

All initializations follow the same fine-tuning protocol within each task.
We use AdamW with a common peak backbone learning rate of $10^{-5}$, gradient clipping at $1.0$, and linear warmup over the first $10\%$ of training followed by cosine decay.
Segmentation uses a peak head learning rate of $10^{-3}$ and weight decay $0.01$, while classification uses $10^{-4}$ and $0.05$, respectively.
For PAVE-MoE, we optimize the router weights while keeping the quantile balancing biases fixed.
We evaluate all models at the final training epoch or update.

\paragraph{Statistical Analysis.}
We estimate $95\%$ confidence intervals for performance differences using paired percentile bootstrap resampling with $2{,}000$ replicates (seed~0).
Within each replicate, we evaluate both models on the same resampled units with trained checkpoints held fixed.
We resample patients for ACDC, PI-CAI, BUS-BRA, QaTa-COV19, and ChestMNIST, patient clusters for pooled breast ultrasound, and scans for AMOS22-CT and TotalSegmentator~v2.

For the sensitivity analyses in Appendix~\ref{app:datasets}, we resample 231 patient clusters for BreastUS-Clean, 5,552 patients for ChestMNIST-Clean, and 155 and 26 patients for the image-filtered and patient-filtered QaTa-COV19 subsets, respectively.
For MontShen-Lung, we resample radiographs within each data source to preserve the Montgomery and Shenzhen cohort proportions.
For the BUS-BRA sensitivity analysis, we resample patients independently within each test fold and average the five fold-wise AUROC differences equally.
We compute percentile intervals from the $1{,}997$ of $2{,}000$ replicates in which all five folds contain both classes.

\subsection{Training Efficiency Across Resolutions}
\label{app:subsec_efficiency}

Table~\ref{tab:efficiency} compares the training efficiency of all seven architectural variants on ultrasound inputs at three resolutions under matched training conditions.

\paragraph{Eliminating Local Crops.}
Removing the eight local crops (A0 $\to$ A1) reduces peak allocated memory per GPU by $50.6\%$ at $512{\times}512$ and $58.5\%$ at $768{\times}768$.
Combining local-crop removal with token dropping, \textbf{PAVE} (A6) reduces peak memory to $9.82$\,GiB ($-60\%$) and median step time to $9.827$\,s ($-22\%$) at $768{\times}768$ relative to the DINOv3 recipe (A0).
At $1024{\times}1024$, PAVE requires only $14.51$\,GiB per GPU, whereas A0 runs out of memory on the same hardware.

\paragraph{Token Dropping and Latent Prediction.}
Replacing in-encoder \texttt{[MASK]} tokens with token dropping and a lightweight predictor while retaining masked-view alignment (A2 $\to$ A4) reduces median step time by $8.7\%$, $10.5\%$, and $12.4\%$ at $512{\times}512$, $768{\times}768$, and $1024{\times}1024$, respectively.
The corresponding peak memory savings grow with resolution, from no change at $512{\times}512$ to $5.2\%$ at $768{\times}768$ and $11.3\%$ at $1024{\times}1024$.
Compared with encoding two complete views (A5), PAVE reduces peak memory by $8.1\%$ and step time by $3.7\%$ at $1024{\times}1024$, while improving frozen probing performance on all four downstream tasks, with significant gains on three (Table~\ref{tab:ablation_arch}).

\paragraph{Full-Context Alignment.}
Moving cross-view alignment from the masked view to the full-context view (A4 $\to$ A6) preserves both peak allocated and reserved memory across all three resolutions, with reported median step times differing by at most $1$\,ms.
At this matched cost, full-context alignment significantly improves Dice on AMOS22-CT ($+0.26$\,pp) and breast lesion segmentation ($+0.40$\,pp).

%% file: tables/appendices/hyperparams_params.tex
\begin{table*}[t]
    \centering
    \small
    \setlength{\tabcolsep}{2.5pt}
    \begin{tabular*}{\linewidth}{@{\extracolsep{\fill}}llp{4.6cm}p{6.6cm}@{}}
        \toprule
        Category & Parameter / Component & PAVE (Single / Dense) & PAVE-MoE (MoE + MRI-FiLM) \\
        \midrule
        \multirow{4}{*}{Backbone}
        & Architecture & ViT-B/8, $L{=}12$, $D{=}768$, 4 registers & Same trunk + 4 private 2D patch-8 tokenizers \\
        & Conditioning & None & MRI-only FiLM (7 seq.\ groups, zero-init, 1.19M) \\
        & MoE FFN & Dense DINOv3 FFN ($S_\ell$) only & $S_\ell$ + $E{=}4$ Top-2 SwiGLU ($d_r{=}384, h{=}1536$) \\
        & Routing \& Balancing & -- & $4{+}4{+}4$ hierarchical, dynamic QB (from Step~2K) \\
        \midrule
        \multirow{5}{*}{SSL Heads}
        & Global head ($h_{\mathrm{cls}}$) & \multicolumn{2}{l}{3-layer MLP ($768{\to}2048{\to}2048{\to}256$) + 65,536-way projection (23.07M/modality)} \\
        & Latent predictor ($g_\phi$) & \multicolumn{2}{l}{6-layer Transformer, 6 heads, width 384, 2D RoPE, shared across modalities (11.24M)} \\
        & Patch heads ($h_{\mathrm{patch}}^m, h_{\mathrm{patch}}^f$) & \multicolumn{2}{l}{Separate 3-layer MLPs ($K_p{=}16{,}384$, 10.49M each/modality), student-only} \\
        & Clustering head ($c_\psi$) & \multicolumn{2}{l}{Bias-free linear ($768{\to}16{,}384$, $\mathrm{std}{=}0.02$, 12.58M/modality), no EMA copy} \\
        & Sinkhorn \& Temps & \multicolumn{2}{l}{3 iters (isolated per modality); $\tau_s{=}0.1$, $\tau_t: 0.04{\to}0.07$ (2K steps)} \\
        \midrule
        \multirow{6}{*}{Optimization}
        & Budget \& Batch & \multicolumn{2}{l}{20,000 updates; eff.\ batch 32/modality ($4/\text{rank} \times 2\,\text{GPUs} \times 4\,\text{accum}$); BF16} \\
        & Optimizer \& Clip & \multicolumn{2}{l}{AdamW ($\beta_1{=}0.9, \beta_2{=}0.999$, $\mathrm{WD}{=}0.04$, grad clip $3.0$); EMA $m{=}0.998$} \\
        & Learning Rates & \multicolumn{2}{l}{Backbone/$S_\ell$: $10^{-5}$; MoE/Router/FiLM: $3{\times}10^{-5}$; $c_\psi$: $5{\times}10^{-5}$; Heads/$g_\phi$: $10^{-4}$} \\
        & Schedule & \multicolumn{2}{l}{Heads-only 2K (warmup 1K, last-layer freeze 450); trunk unfreeze warmup 1K; cosine decay} \\
        & Regularization & \multicolumn{2}{l}{KoLeo weight $0$, Gram anchoring disabled (including the DINOv3 recipe)} \\
        & Loss Weights & \multicolumn{2}{l}{$\mathcal{L}_{\mathrm{DINO}} + 0.5\,\mathcal{L}_{\mathrm{masked}} + 0.125\,\mathcal{L}_{\mathrm{overlap}}$ (1 full + 1 block-masked $10\%$--$50\%$, $K_o{=}128$)} \\
    \end{tabular*}\par
    \nointerlineskip
    \begin{tabular*}{\linewidth}{@{\extracolsep{\fill}}lrrr@{}}
        \midrule
        \textbf{Encoder} & \textbf{Total} & \textbf{Active per token (non-MRI)} & \textbf{Active per token (MRI)} \\
        \midrule
        PAVE (Single) & 85.20M & 85.20M & 85.20M \\
        PAVE-Dense (B1) & 85.64M & 85.20M & 85.20M \\
        PAVE-Wide (B2) & 178.90M & 177.27M & 178.46M \\
        \textbf{PAVE-MoE (B6)} & \textbf{179.07M} & \textbf{134.88M} & \textbf{136.07M} \\
        \bottomrule
    \end{tabular*}
    \caption{\textbf{Architecture, training hyperparameters, and parameter counts of PAVE and PAVE-MoE.} Inference uses the EMA teacher encoder without the SSL heads or latent predictor.}
    \label{tab:appendix_hparams}
\end{table*}

%% file: algorithms/appendices/joint_training.tex
\begin{algorithm}[!t]
    \caption{Joint Update for PAVE-Dense and PAVE-MoE}
    \label{alg:pave}
    \small
    \textbf{Inputs}\quad Training step~$t$, modalities~$\mathcal C$, $A$ accumulation rounds, student~$f_\theta$, EMA teacher~$f_{\bar\theta}$, modality-specific heads, shared predictor~$g_\phi$.
    \begin{algorithmic}[1]
        \STATE \textbf{Teacher targets}
        \FOR{each $(a,c)\in\{1,\ldots,A\}\times\mathcal C$}
            \STATE Sample two global views per image and randomly assign them to $X^m$ and $X^f$.
            \STATE Encode both complete views with $f_{\bar\theta}$ and cache detached patch features and global logits.
        \ENDFOR
        \FOR{each modality $c\in\mathcal C$}
            \STATE Compute global targets $Q^m,Q^f$ via Sinkhorn--Knopp over all $A$ rounds for modality $c$.
        \ENDFOR
        \STATE \textbf{Asymmetric student learning}
        \FOR{each $(a,c)\in\{1,\ldots,A\}\times\mathcal C$}
            \STATE Apply $c_\psi$ to both views' detached patch features.
            \STATE Run Sinkhorn--Knopp jointly over all valid patches in the microbatch to obtain fixed targets $q^m,q^f$.
            \STATE Compute $\mathcal L_{\mathrm{cluster}}$ to train only $c_\psi$.
            \STATE Form $X_s^m$ by dropping patches under a block mask $\mathcal M$.
            \STATE Encode $X_s^m$ and the complete view $X^f$ with $f_\theta$. PAVE-MoE uses MRI sequence conditioning via FiLM~\cite{perez2018film} and hierarchical expert routing.
            \STATE Predict prototype distributions with $g_\phi$ followed by $h_{\mathrm{patch}}^m$ and compute $\mathcal L_{\mathrm{masked}}$ against $q^m$ at masked positions.
            \STATE Apply $h_{\mathrm{patch}}^f$ directly to $Z_s^f$ and compute $\mathcal L_{\mathrm{overlap}}$ using bilinearly interpolated targets from the same $q^m$ grid.
            \STATE Compute $\mathcal L_{\mathrm{DINO}}$ by matching each global prediction to the opposite view's teacher target.
            \STATE Accumulate gradients of $(\mathcal L_{\mathrm{PAVE}}+\mathcal L_{\mathrm{cluster}})/(A|\mathcal C|)$.
        \ENDFOR
        \STATE \textbf{Parameter updates}
        \STATE Clip gradients and take one AdamW step.
        \STATE Update the teacher encoder and global heads by EMA.
        \IF{PAVE-MoE and $t\geq2{,}000$}
            \STATE Update the quantile balancing biases $\{b_\ell^{\mathrm{QB}}\}$ and copy them to the teacher.
        \ENDIF
    \end{algorithmic}
\end{algorithm}

%% file: tables/appendices/efficiency.tex
\begin{table*}[t]
    \centering
    \small
    \setlength{\tabcolsep}{3.5pt}
    \begin{tabular}{lrrrrrr}
        \toprule
        & \multicolumn{2}{c}{$512{\times}512$}
        & \multicolumn{2}{c}{$768{\times}768$}
        & \multicolumn{2}{c}{$1024{\times}1024$} \\
        \cmidrule(lr){2-3}
        \cmidrule(lr){4-5}
        \cmidrule(lr){6-7}
        Framework
        & Peak A/R (GiB) & Step (s)
        & Peak A/R (GiB) & Step (s)
        & Peak A/R (GiB) & Step (s) \\
        \midrule
        A0: DINOv3 Recipe (2 global + 8 local)
        & 12.78 / 13.42 & 3.851
        & 24.56 / 26.58 & 12.598
        & OOM & OOM \\
        \midrule
        A1: In-encoder \texttt{[MASK]}
        & 6.31 / 6.87 & 3.417
        & 10.20 / 11.09 & 10.963
        & 16.20 / 17.58 & 28.060 \\
        A2: In-encoder \texttt{[MASK]} + Masked Align
        & 6.47 / 7.07 & 3.422
        & 10.36 / 11.29 & 10.974
        & 16.36 / 17.78 & 28.081 \\
        A3: Token Drop + Predictor
        & 6.31 / 6.40 & 3.109
        & 9.66 / 9.78 & 9.809
        & 14.35 / 14.46 & 24.584 \\
        A4: Token Drop + Masked Align
        & 6.47 / 6.56 & 3.123
        & 9.82 / 9.92 & 9.827
        & 14.51 / 14.61 & 24.598 \\
        A5: No Masking + Full Align
        & 5.89 / 6.00 & 3.119
        & 9.99 / 10.51 & 9.963
        & 15.78 / 16.75 & 25.542 \\
        \midrule
        \rowcolor[gray]{0.93}
        \textbf{A6: PAVE (Full Align, Ours)}
        & 6.47 / 6.56 & 3.123
        & 9.82 / 9.92 & 9.827
        & 14.51 / 14.61 & 24.599 \\
        \bottomrule
    \end{tabular}
    \caption{\textbf{Training efficiency across resolutions for the architectural variants in Table~\ref{tab:ablation_arch}.}
    All variants use the same ultrasound inputs on two RTX~5090 GPUs with BF16 mixed precision, FP32 states, activation checkpointing, and an effective batch size of 32.
    A/R denotes peak allocated and reserved memory per GPU, taking the maximum across GPUs.
    We report median step time over six measured updates following two warm-up updates, using the slower GPU's wall-clock time for each update.}
    \label{tab:efficiency}
\end{table*}

%% file: appendices/A_datasets_and_augmentations.tex
\input{tables/appendices/datasets}

\section{Datasets and Data Augmentation Details}\label{app:datasets}

\subsection{Pretraining and Downstream Probing Datasets}\label{app:subsec_datasets}

Table~\ref{tab:appendix_datasets} lists 65 sources used for continued SSL across chest X-ray (4), ultrasound (16), CT (34), and MRI (11).
Each source denotes a separately sampled dataset or subset, and multiple sources may draw from the same image collection.
Within each experimental setting, all continued-SSL methods use the same data pool and sampling policy.
We assess cross-cohort overlap with downstream evaluation sets in Section~\ref{app:subsec_overlap_audit}.
We use 64 public sources and one private prostate MRI cohort. The private cohort contributes only to continued SSL, and all eight downstream benchmarks use public data.
We sample the training partitions or the eligible SSL-only pools specified in Table~\ref{tab:appendix_datasets}, with fixed training subsets for CT-RATE and MR-RATE.
Both views in each SSL pair come from the same image or slice. SSL uses no classification labels, segmentation masks, or clinical reports.

Within each modality, we sample 2D images or 3D volumes without replacement per cycle, selecting datasets in proportion to their remaining records.
For CT and MRI, volume-level sampling prevents scans with more slices from dominating training.
From each sampled volume, we randomly draw up to eight eligible slices to reduce I/O and decoding overhead.
We obtain BUSI, BUID, BUS-BRA, BUSUC, and UDIAT through MedCLIPSeg~\cite{koleilat2026medclipseg}.

The lower panel of Table~\ref{tab:appendix_datasets} summarizes the eight downstream benchmarks. The 3D tasks cover prostate zonal segmentation on PI-CAI~\cite{saha2024picai}, cardiac segmentation on ACDC~\cite{bernard2018acdc}, and multi-organ segmentation on AMOS22-CT~\cite{ji2022amos} and TotalSegmentator~v2~\cite{wasserthal2023totalsegmentator}. We follow the SAT-DS~\cite{zhao2025sat} splits and label definitions for ACDC and both CT tasks. The breast lesion segmentation benchmark pools 542 images from BUSI~\cite{aldhabyani2020busi}, BUID~\cite{ardakani2023buid,hamyoon2022birads,homayoun2022radiomics}, BUS-BRA~\cite{gomezflores2024busbra}, BUSUC~\cite{iqbal2024busuc}, and UDIAT~\cite{yap2018udiat}. We also evaluate malignancy classification on BUS-BRA using five-fold cross-validation. The chest X-ray tasks comprise infection segmentation on the 2,113-image test set of the extended QaTa-COV19 dataset~\cite{degerli2022osegnet} and multi-label classification on ChestMNIST~\cite{yang2023medmnist}.

Below we describe the imaging protocols and original tasks of the public sources in Table~\ref{tab:appendix_datasets}.

\paragraph{Chest X-ray (4 sources).}
\begin{itemize}
    \item \textbf{ChestMNIST-224}~\cite{yang2023medmnist,wang2017chestxray}. This derivative of NIH ChestX-ray14 provides frontal radiographs resized to $224\times224$ for classification of 14 thoracic findings.
    \item \textbf{PneumoniaMNIST-224}~\cite{yang2023medmnist,kermany2018pneumonia}. Pediatric chest radiographs support binary classification of pneumonia versus normal findings.
    \item \textbf{RSNA-Pneumonia}~\cite{shih2019rsna}. Radiologists annotated a subset of the NIH chest radiographs with bounding boxes for lung opacities suggestive of pneumonia.
    \item \textbf{COVID-QU-EX-Lung}~\cite{tahir2021covidqu}. The lung segmentation subset provides lung-field masks for radiographs with COVID-19, other infections, and normal findings.
\end{itemize}

\paragraph{Ultrasound (16 sources).}
The breast ultrasound sources range from single B-mode images to video frames and complementary Doppler and elastography views.
\begin{itemize}
    \item \textbf{BreastMNIST-224}~\cite{yang2023medmnist,aldhabyani2020busi}. The $224\times224$ breast ultrasound images support binary classification of malignant lesions versus benign or normal findings.
    \item \textbf{BUSI}~\cite{aldhabyani2020busi}. B-mode images include normal examinations and benign and malignant lesions, with lesion masks for segmentation.
    \item \textbf{MedCLIPSeg-BUID}~\cite{ardakani2023buid}. MedCLIPSeg provides breast ultrasound images paired with pixel-level lesion masks for segmentation.
    \item \textbf{MedCLIPSeg-BUSBRA}~\cite{gomezflores2024busbra}. BUS-BRA pairs lesion contours with pathology and BI-RADS assessments, supporting segmentation and malignancy classification.
    \item \textbf{MedCLIPSeg-BUSUC}~\cite{iqbal2024busuc}. BUS-UC adds tumor contours to benign and malignant cases from the Ultrasound Cases archive for segmentation and classification.
    \item \textbf{MedCLIPSeg-UDIAT}~\cite{yap2018udiat}. Dataset~B provides B-mode images with outlined benign and malignant masses for lesion detection and segmentation.
    \item \textbf{Breast-Lesions-USG}~\cite{pawlowska2024breast}. BrEaST pairs lesion masks with radiological descriptors and diagnoses for lesion characterization.
    \item \textbf{BreastVid}~\cite{lin2022breastvid}. We sample frames from breast ultrasound videos annotated with lesion bounding boxes for detection.
    \item \textbf{BUS-UCLM}~\cite{vallez2025busuclm}. Multiple cross-sections from each examination include normal tissue and expert contours of benign and malignant lesions.
    \item \textbf{BUSI-WHU}~\cite{huang2025busiwhu}. This Wuhan University dataset provides segmentation masks for benign and malignant breast masses.
    \item \textbf{GDPH-SYSUCC}~\cite{mo2023hover}. This two-center dataset supports breast cancer classification from full ultrasound images without manual lesion cropping.
    \item \textbf{HMSS}~\cite{shareef2023hmss}. This breast ultrasound classification dataset draws images from the Ultrasound Cases archive.
    \item \textbf{QAMEBI}~\cite{ardakani2023buid,hamyoon2022birads,homayoun2022radiomics}. Radiologist-drawn masks and histopathological diagnoses support breast lesion segmentation and characterization.
    \item \textbf{S1}~\cite{guo2021s1}. The S1 Data supplement provides sonograms and breast tumor masks for lesion segmentation and recognition.
    \item \textbf{STU-Hospital}~\cite{zhuang2019rdau}. Sonograms from a hospital affiliated with Shantou University include lesion masks for segmentation.
    \item \textbf{US3M}~\cite{yan2024us3m}. This collection combines B-mode, Doppler, and elastography images for breast cancer diagnosis. We sample each image separately.
\end{itemize}

\paragraph{CT (34 sources).}
We sample each Medical Segmentation Decathlon (MSD) task separately. For PET/CT studies, we use only CT.
\begin{itemize}
    \item \textbf{AbdomenCT-1K}~\cite{ma2022abdomenct1k}. This benchmark harmonizes liver, kidney, spleen, and pancreas masks across multiple public abdominal CT cohorts.
    \item \textbf{AMOS22-CT}~\cite{ji2022amos}. SAT-DS adds a bilateral kidney mask and a bilateral adrenal mask to 14 abdominal labels, yielding 16 segmentation targets.
    \item \textbf{BTCV}~\cite{landman2015btcv}. The abdominal track of the Beyond the Cranial Vault challenge targets 13 structures, including abdominal organs and major vessels.
    \item \textbf{BTCV-Cervix}~\cite{landman2015btcv}. The pelvic track uses radiotherapy planning scans from patients with cervical cancer to segment the bladder, uterus, rectum, and small bowel.
    \item \textbf{CHAOS-CT}~\cite{kavur2021chaos}. Portal-phase contrast-enhanced CT of prospective liver donors supports liver segmentation.
    \item \textbf{COVID19-CT-Seg}~\cite{ma2020covidct}. Chest CT volumes include masks of both lungs and pulmonary infection for COVID-19 lesion segmentation.
    \item \textbf{CT-ORG}~\cite{rister2020ctorg,bilic2023lits}. This multi-organ CT benchmark provides segmentation masks for the liver, lungs, bladder, kidneys, bones, and brain.
    \item \textbf{CTPelvic1K}~\cite{liu2021ctpelvic1k}. Subsets 6 and 7 from SAT-DS distinguish the left and right hip bones, sacrum, and lumbar vertebrae for pelvic bone segmentation.
    \item \textbf{DAP-Atlas}~\cite{jaus2024dap,gatidis2022autopet}. Dense anatomical annotations spanning 142 structures support whole-body CT segmentation.
    \item \textbf{FLARE22}~\cite{ma2024flare22}. The labeled training collection contains abdominal scans of patients with pancreatic disease for segmentation of 13 organs.
    \item \textbf{FUMPE}~\cite{masoudi2018fumpe}. CT pulmonary angiograms with annotated emboli support detection and delineation of filling defects in the pulmonary arteries.
    \item \textbf{HaN-Seg}~\cite{podobnik2023hanseg}. We use the planning CT scans from this paired CT and MRI collection for head and neck organs-at-risk segmentation.
    \item \textbf{KiPA22}~\cite{yang2022kipa,he2021kipa,he2020artery}. Renal CT angiograms delineate kidneys, tumors, arteries, and veins for partial nephrectomy planning~\cite{shao2011clamping,shao2012clamping}.
    \item \textbf{KiTS23}~\cite{heller2023kits,heller2023kits21}. Contrast-enhanced abdominal CT supports joint segmentation of the kidneys, renal tumors, and cysts.
    \item \textbf{LNDb}~\cite{pedrosa2021lndb}. Radiologists marked and characterized pulmonary nodules on chest CT for nodule detection and patient management assessment.
    \item \textbf{LUNA16}~\cite{setio2017luna,armato2011lidc}. This subset of LIDC-IDRI chest CT supports pulmonary nodule detection and false-positive reduction.
    \item \textbf{MSD-Colon}~\cite{antonelli2022msd}. Portal-venous CT scans contain primary colon tumors annotated for volumetric segmentation.
    \item \textbf{MSD-HepaticVessel}~\cite{antonelli2022msd}. Portal-venous liver CT supports segmentation of branching intrahepatic vessels and tumors.
    \item \textbf{MSD-Liver}~\cite{antonelli2022msd}. Portal-venous CT scans support segmentation of liver parenchyma and tumors.
    \item \textbf{MSD-Lung}~\cite{antonelli2022msd}. Thoracic CT from patients with non-small cell lung cancer supports primary lung tumor segmentation.
    \item \textbf{MSD-Pancreas}~\cite{antonelli2022msd}. Portal-venous abdominal CT includes separate annotations of the pancreatic parenchyma and pancreatic masses.
    \item \textbf{MSD-Spleen}~\cite{antonelli2022msd}. Portal-venous abdominal CT supports whole-spleen segmentation across variations in splenic size and shape.
    \item \textbf{NSCLC}~\cite{aerts2014nsclc,kiser2020plethora}. The PleThora annotations on NSCLC-Radiomics chest CT delineate the thoracic cavity and pleural effusions.
    \item \textbf{Pancreas-CT}~\cite{roth2016pancreas}. The NIH collection provides contrast-enhanced abdominal CT with manual pancreas contours for organ segmentation.
    \item \textbf{PARSE2022}~\cite{luo2023parse}. CT pulmonary angiograms support segmentation of the pulmonary arterial tree from central vessels to peripheral branches.
    \item \textbf{PDDCA}~\cite{raudaschl2017pddca}. Head and neck radiotherapy planning scans include contours of organs at risk, including the mandible, optic nerves, and salivary glands.
    \item \textbf{SegRap2023-Task1}~\cite{luo2025segrap}. We use the contrast-enhanced CT series from the nasopharyngeal carcinoma radiotherapy benchmark for head and neck organ segmentation.
    \item \textbf{TotalSegmentator-CT-v2}~\cite{wasserthal2023totalsegmentator}. Routine clinical CT covers multiple body regions and acquisition protocols for segmentation of organs, bones, vessels, and muscles.
    \item \textbf{VerSe}~\cite{sekuboyina2021verse,liebl2021verse}. Spine CT scans with varying anatomical coverage support identification and segmentation of individual vertebrae.
    \item \textbf{WORD}~\cite{luo2022word}. Abdominal CT scans include contours of 16 structures, from the liver and gastrointestinal tract to the bladder and proximal femora.
    \item \textbf{autoPET1-CT}~\cite{gatidis2022autopet}. We use the CT component of lesion-positive whole-body FDG-PET/CT examinations collected for oncological lesion segmentation.
    \item \textbf{autoPET3-CT}~\cite{dexl2026autopet3,jeblick2024psma}. After excluding FDG examinations shared with autoPET1, this source contributes CT from PSMA-PET/CT studies for prostate cancer lesion segmentation.
    \item \textbf{ToothFairy3}~\cite{lumetti2026toothfairy3}. We use 532 dental cone-beam CT volumes from this challenge on segmentation of teeth, jawbones, and neurovascular canals~\cite{bolelli2026toothfairy,bolelli2025maxillofacial,lumetti2024canal}.
    \item \textbf{CT-RATE}~\cite{hamamci2026ctrate}. Non-contrast chest CT volumes were paired with radiology reports for vision--language learning and multi-label thoracic abnormality detection.
\end{itemize}

\input{tables/appendices/overlap_sensitivity}

\paragraph{MRI (10 public sources).}
These collections cover the abdomen, prostate, brain, spine, and other anatomical regions.
\begin{itemize}
    \item \textbf{AMOS22-MRI}~\cite{ji2022amos}. The MRI arm shares the abdominal segmentation targets of AMOS22-CT, enabling comparison across modalities.
    \item \textbf{ATLAS}~\cite{quinton2023atlas}. Contrast-enhanced T1-weighted liver MRI from patients with hepatocellular carcinoma supports segmentation of the liver and tumors across contrast phases.
    \item \textbf{CHAOS-MRI}~\cite{kavur2021chaos}. In-phase and opposed-phase T1-weighted scans and fat-suppressed T2-weighted scans (T2-SPIR) cover the liver, spleen, and kidneys for multi-organ segmentation.
    \item \textbf{MSD-Prostate}~\cite{antonelli2022msd}. T2-weighted images and apparent diffusion coefficient (ADC) maps support segmentation of the peripheral and transition zones.
    \item \textbf{PI-CAI}~\cite{saha2024picai}. T2-weighted images, ADC maps, and high-$b$-value diffusion-weighted images (DWI) support detection and localization of clinically significant prostate cancer.
    \item \textbf{PROMISE12}~\cite{litjens2014promise}. Multi-center T2-weighted MRI acquired with different scanners and coils supports whole-prostate segmentation.
    \item \textbf{PROMIS}~\cite{ahmed2017promis}. This diagnostic study assessed MRI for prostate cancer detection against template mapping biopsy. We use T2-weighted images, ADC maps, and DWI.
    \item \textbf{Prostate158}~\cite{adams2022prostate}. Expert annotations on 3\,T prostate MRI support segmentation of glandular zones and suspicious lesions using T2-weighted images, ADC maps, and DWI.
    \item \textbf{TotalSegmentatorMRI-v2}~\cite{akinci2025totalsegmentatormri}. The collection includes T1-, T2-, and proton density-weighted images for segmentation of organs, muscles, and bones.
    \item \textbf{MR-RATE}~\cite{forithmus2026mrrate}. This collection pairs brain and spine MRI with reports for image--text learning. Its sequences include T1-weighted, T2-weighted, FLAIR, susceptibility-weighted, and MR angiographic acquisitions.
\end{itemize}

\subsection{Robustness to Cross-Cohort Overlap}\label{app:subsec_overlap_audit}

Several public medical imaging datasets draw from the same underlying image collections but define their splits independently.
Consequently, images held out for downstream evaluation, or other images from the same patients, may enter the unlabeled SSL pool through alternative datasets or partitions.
Within each experimental setting, all continued-SSL methods share the same data pool and sampling policy (Appendix~\ref{app:subsec_datasets}) and follow matched downstream evaluation protocols (Appendix~\ref{app:subsec_probing}).
To assess whether the relative gains persist without such overlap, we screen all eight downstream benchmarks against the relevant SSL sources.
Table~\ref{tab:appendix_clean_counterfactual} reports results on two filtered 2D cohorts and an independent chest X-ray benchmark.
\begin{itemize}
    \item \textbf{3D MRI and CT.} We detected no overlap between the SSL pool and the evaluation scans from PI-CAI, ACDC, AMOS22-CT, or TotalSegmentator~v2.
    \item \textbf{ChestMNIST-Clean.} We screen the official ChestMNIST test set against the RSNA-Pneumonia training split and the full COVID-QU-EX-Lung dataset using two-stage normalized cross-correlation (NCC). For each source, we retrieve the strongest match by absolute NCC at $32{\times}32$ and recompute its score at $64{\times}64$. Excluding images with an absolute NCC of at least $0.990$ in either source retains \textbf{17,504} test images ($78.03\%$). The retained set remains identical across thresholds from $0.9865$ to $0.9999$.
    \item \textbf{BreastUS-Clean.} This segmentation cohort comprises \textbf{297 images} from $231$ patient clusters across BUSI, BUS-BRA, and UDIAT. We retained $152$ of the original $542$ validation images and added $145$ held-out test images. We excluded BUID, which draws on QAMEBI, and BUSUC, which shares the Ultrasound Cases archive with HMSS. We further removed image-level near-duplicates identified by perceptual hashing and NCC, and excluded patients represented in any ultrasound SSL source.
    \item \textbf{BUS-BRA Classification.} Under the official five-fold protocol, training, validation, and test patients are mutually disjoint within each fold. All continued-SSL methods share the same unlabeled MedCLIPSeg-BUSBRA training split, comprising $1{,}311$ of $1{,}875$ images ($69.9\%$) from $918$ of $1{,}064$ patients ($86.3\%$). To assess transfer to patients unseen during continued SSL, we restrict each official test fold to patients absent from all 16 ultrasound SSL sources, retaining $212$ images from $146$ patients, including $39$ with malignancy. We reuse the original models without retraining or reselecting classification heads. Each fold contains $26$--$34$ unseen patients, including $6$--$10$ with malignancy. We compute AUROC within each fold and average the five scores equally. Frozen \textbf{PAVE-MoE} ($89.75\%$) and \textbf{PAVE-Dense} ($89.64\%$) achieve the two highest mean AUROCs, followed by directly fine-tuned DINOv3 ($88.29\%$), the jointly trained DINOv3 Recipe baseline ($88.22\%$), and unadapted DINOv3 ($84.20\%$). PAVE-MoE scores higher than the DINOv3 recipe in four of five folds. The mean gains over the DINOv3 recipe are $1.53$\,pp for PAVE-MoE and $1.42$\,pp for PAVE-Dense, although the smaller cohort yields wide $95\%$ confidence intervals ($[-2.92,6.91]$ and $[-2.14,6.16]$\,pp, respectively).
    \item \textbf{QaTa-COV19.} \textbf{PAVE-MoE} retains significant gains over the jointly trained DINOv3 Recipe baseline after both image-level and patient-level overlap filtering. QaTa-COV19 and COVID-QU-EX-Lung share radiographs from BIMCV-COVID19+. While the supervised splits are patient-disjoint, the common unlabeled SSL pool includes $1{,}664$ of $2{,}113$ test radiographs and images from $448$ of $474$ test patients. After filename matching and NCC screening ($|\mathrm{NCC}|\geq0.990$) against all four X-ray SSL sources, $449$ images from $155$ patients remain. On this subset, PAVE-MoE improves Dice over the DINOv3 recipe by $0.95$\,pp ($95\%$ CI $[0.23,1.74]$), closely matching its $1.00$\,pp gain on the full test set, and over PAVE-Dense by $0.59$\,pp ($[0.26,0.93]$). Further excluding patients represented in COVID-QU-EX-Lung leaves $45$ images from $26$ patients, on which PAVE-MoE outperforms the DINOv3 recipe by $3.39$\,pp ($[0.46,7.01]$).
    \item \textbf{MontShen-Lung.} We further evaluate lung-field segmentation on an independent cohort of $141$ chest radiographs from Montgomery and Shenzhen with no detected SSL overlap. \textbf{PAVE-MoE} achieves $95.11\%$ Dice, significantly outperforming the DINOv3 recipe by $0.15$\,pp ($95\%$ CI $[0.09,0.22]$).
\end{itemize}

\paragraph{Architectural Ablations.}
Replacing the two original 2D ablation benchmarks with BreastUS-Clean and ChestMNIST-Clean, \textbf{PAVE} (A6) retains the best average rank (\textbf{1.88}) among A0--A6 and significantly outperforms the DINOv3 recipe (A0) on \textbf{all four tasks}.
A6 improves Dice on BreastUS-Clean by $1.57$\,pp ($95\%$ CI $[0.73,2.43]$) and macro-AUROC on ChestMNIST-Clean by $3.54$\,pp ($[2.91,4.10]$).
The two patch objectives retain their complementary benefits.
Compared with A3 without alignment, A6 achieves significant gains on PI-CAI Zone, BreastUS-Clean ($+1.39$\,pp, $[0.68,2.21]$), and ChestMNIST-Clean ($+0.25$\,pp, $[0.14,0.36]$).
Compared with A5 without masking, A6 significantly improves Dice on both 3D benchmarks and BreastUS-Clean ($+1.90$\,pp, $[0.85,3.03]$).
On the independent MontShen-Lung benchmark, A6 also ranks first among A0--A6 ($95.02\%$ Dice), significantly outperforming A0 ($+0.19$\,pp), A4 ($+0.024$\,pp), and A5 ($+0.11$\,pp).

\paragraph{Unified Adaptation and Expert Routing.}
A single \textbf{PAVE-MoE} encoder (B6) continues to outperform all four modality-specific PAVE encoders (B0) on their respective ablation benchmarks with \textbf{47.5\% fewer parameters} overall.
Gains remain significant on PI-CAI Zone, AMOS22-CT, and ChestMNIST-Clean ($+0.39$\,pp, $95\%$ CI $[0.13,0.64]$).
Across all three 2D sensitivity benchmarks, B6 ranks first among B1--B6.
On BreastUS-Clean, it significantly outperforms the DINOv3 recipe ($+3.46$\,pp, $[2.02,4.96]$) and PAVE-Dense ($+1.50$\,pp, $[0.44,2.86]$).
At nearly identical total parameter counts, B6 activates approximately \textbf{24\% fewer parameters per spatial token} than PAVE-Wide (B2) (Table~\ref{tab:appendix_hparams}), while retaining significant gains on both BreastUS-Clean ($+1.38$\,pp, $[0.41,2.68]$) and ChestMNIST-Clean ($+0.21$\,pp, $[0.04,0.37]$).
Hierarchical routing significantly outperforms token-only routing (B4) on \textbf{all three 2D benchmarks}, improving BreastUS-Clean Dice by $1.08$\,pp, MontShen-Lung Dice by $0.045$\,pp, and ChestMNIST-Clean macro-AUROC by $0.13$\,pp.
B6 also scores higher than uniform \texttt{M+T} routing (B5) on all three benchmarks, with a significant gain on MontShen-Lung ($+0.037$\,pp, $[0.004,0.067]$).
\paragraph{Closing the Fine-Tuning Gap.} Frozen \textbf{PAVE-MoE} closes $64.7\%$ of the gap between unadapted and directly fine-tuned DINOv3 on BreastUS-Clean and $47.4\%$ on ChestMNIST-Clean. These fractions closely match those on the official splits ($61.8\%$ and $48.1\%$, respectively).

\subsection{Self-Supervised Data Augmentation}
\label{app:subsec_ssl_aug}

\paragraph{Global View Sampling.}
For each source image or volumetric slice, we independently sample two global crops and resize them to a common output resolution drawn from the dataset-specific resolution pool.
Each crop covers an area fraction $q \sim \mathcal{U}[q_{\min}, 1.0]$.
The aspect ratio of each crop window is obtained by multiplying the source aspect ratio by a factor $t$ sampled log-uniformly from
$[\max(0.8,q), \min(1.25,1/q)]$.
Crop locations are sampled uniformly over valid positions without a minimum overlap constraint.
All joint SSL methods share the same global-view sampling and augmentation recipes.

For chest X-ray and ultrasound, we typically use $q_{\min}{=}0.40$ to encourage scale diversity. 
For CT and MRI, we generally retain larger portions of each slice to preserve anatomical context and facilitate cross-view patch alignment.
We use $q_{\min}{=}0.70$ for 24 of 34 CT sources and 10 of 11 MRI sources.
At this setting, two independently sampled crop windows share at least $40\%$ of the source plane area before pixel rounding and geometric augmentation, without requiring explicit overlap-dependent sampling.
For selected CT sources, we allow greater variation in spatial coverage by reducing $q_{\min}$ to $0.60$ for AbdomenCT-1K, KiPA22, LUNA16, and SegRap2023-Task1, and to $0.50$ for AMOS22-CT, HaN-Seg, PDDCA, autoPET1-CT, and autoPET3-CT.
For two whole-body datasets, we further adapt $q_{\min}$ to slice geometry to accommodate variations in anatomical coverage.
DAP-Atlas uses $0.70$ for axial slices and $0.50$ for coronal and sagittal slices.
TotalSegmentatorMRI-v2 uses $0.50$ when the longer physical dimension of the slice reaches $500$\,mm and $0.70$ otherwise.

\paragraph{Geometric and Photometric Augmentation.}
To preserve anatomical proportions, we resize each cropped region while maintaining its aspect ratio and apply center padding to match the target resolution.
We track valid image regions for attention masking and patch supervision.
For chest X-ray and ultrasound, we independently apply dataset-specific flips and rotations, small affine perturbations, and weak photometric augmentations, including brightness, contrast, and gamma adjustments.

For CT and MRI, we select a slicing axis and resample along that axis while preserving the in-plane grid.
Both global views originate from the same anatomical slice, preserving a 2D affine correspondence for cross-view patch alignment.
Each view independently undergoes in-plane rotation, resizing that preserves the physical aspect ratio, and weak intensity perturbations on valid regions.
We resample crop locations when a view contains only background.

\paragraph{Intensity Normalization.}
We scale chest X-ray and ultrasound intensities to $[0,1]$ and apply the standard DINOv3 RGB normalization~\cite{simeoni2025dinov3}.
CT intensities are clipped to $[-1000,1000]$\,HU and scaled to $[-1,1]$.
For MRI, we compute normalization statistics independently for each 3D sequence volume (e.g., T2W, ADC, or DWI) after deterministic resampling.
We clip intensities at the 0.5th and 99.5th percentiles and compute the mean and standard deviation of the clipped intensities over valid voxels within the acquired field of view, including zero-valued voxels.
All slices and crops from the same volume share these statistics for z-score normalization.
We use the same volume-level normalization protocol throughout continued SSL and downstream probing.

\subsection{Downstream Probing Data Augmentation}\label{app:subsec_probe_aug}

For each downstream task, we use the same sampling and augmentation protocol across all frozen encoders.

\paragraph{2D Probing (X-ray and Ultrasound).}
For classification on ChestMNIST and BUS-BRA, we uniformly sample the input resolution from $\{192,224,256\}$ pixels per side for each training batch.
Each image has an equal probability of undergoing a mild random crop (area fraction $q \sim \mathcal{U}[0.85,1.0]$, log-uniform aspect ratio $[0.9,1.1]$) or retaining the full field of view with random placement.

For segmentation on pooled breast ultrasound and QaTa-COV19, we alternate equally between full-image batches at $224{\times}224$ and multi-scale local-crop batches (scale $[0.85,2.25]$, foreground-centered sampling probability $0.75$).
Both classification and segmentation use mild affine transformations ($p{=}0.3$, rotation $\pm5^\circ$, translation $\pm5\%$, scale $[0.95,1.0]$) and weak brightness, contrast, and gamma perturbations ($p{=}0.15$ each, range $[0.95,1.05]$), followed by DINOv3 normalization.
All 2D probes use an input resolution of $224{\times}224$ at evaluation.

\paragraph{3D Probing (CT and Cardiac MRI).}
We resample AMOS22-CT, TotalSegmentator~v2, and ACDC to a voxel spacing of $(1,1,3)$\,mm.
Training crops span $288{\times}288{\times}96$ voxels for CT and $288{\times}288{\times}24$ voxels for cardiac MRI.
We center crops on foreground voxels with probability $0.75$ and otherwise sample centers uniformly within the valid field of view.

All three datasets use 3D affine transformations ($p{=}0.3$, rotations $\pm3^\circ/\pm3^\circ/\pm5^\circ$, translation $\pm5\%$, isotropic scale $[0.9,1.1]$), low-resolution simulation ($p{=}0.1$, factor $[1.25,1.75]$), and weak Gaussian noise, blurring, and sharpening ($p{=}0.05$ each).
For cardiac MRI, we additionally apply gamma perturbations ($p{=}0.1$, range $[0.9,1.1]$).

\paragraph{Multi-Sequence Prostate MRI.}
For PI-CAI, we jointly train three heads to segment the whole prostate gland, the peripheral and transition zones, and clinically significant prostate cancer lesions.
We sample $288{\times}288{\times}24$ crops at $(0.5,0.5,3)$\,mm spacing with equal proportions of positive and negative studies.
To increase lesion coverage during training, we sample crops near annotated lesions with probability $0.7$ for positive studies, randomly offsetting the crop center by up to one quarter of the crop extent along each axis.
All remaining crops follow the foreground sampling strategy described above.

To preserve anatomical correspondence, co-registered T2W, ADC, and high-$b$-value DWI sequences share the same crop and affine transformation.
We independently simulate resolution variations across sequences.
To preserve the quantitative interpretation of ADC values, we restrict gamma perturbations, Gaussian noise, blurring, and sharpening to T2W and high-$b$-value DWI.

For all four 3D benchmarks, we evaluate complete volumes using sliding-window inference with $50\%$ overlap and Gaussian-weighted aggregation of predicted probabilities.

%% file: tables/appendices/datasets.tex
\begin{table*}[t]
    \centering
    \small
    \setlength{\tabcolsep}{5pt}
    \begin{tabular}{llrp{11.2cm}}
        \toprule
        Modality & Dim. & Count & Pretraining Datasets and Split Policy \\
        \midrule
        X-ray & 2D & 4 &
        \textbf{Train split:} ChestMNIST-224, PneumoniaMNIST-224, RSNA-Pneumonia.
        \textbf{All splits (SSL-only):} COVID-QU-EX-Lung. \\
        \addlinespace[3pt]
        Ultrasound & 2D & 16 &
        \textbf{Train split:} BreastMNIST-224, BUSI, MedCLIPSeg-BUID, MedCLIPSeg-BUSBRA, MedCLIPSeg-BUSUC, MedCLIPSeg-UDIAT.
        \textbf{All splits (SSL-only):} Breast-Lesions-USG, BreastVid, BUS-UCLM, BUSI-WHU, GDPH-SYSUCC, HMSS, QAMEBI, S1, STU-Hospital, US3M. \\
        \addlinespace[3pt]
        CT & 3D$\to$2D & 34 &
        \textbf{Train split:} AbdomenCT-1K, AMOS22-CT, BTCV, BTCV-Cervix, CHAOS-CT, COVID19-CT-Seg, CT-ORG, CTPelvic1K, DAP-Atlas, FLARE22, FUMPE, HaN-Seg, KiPA22, KiTS23, LNDb, LUNA16, MSD-Colon, MSD-HepaticVessel, MSD-Liver, MSD-Lung, MSD-Pancreas, MSD-Spleen, NSCLC, Pancreas-CT, PARSE2022, PDDCA, SegRap2023-Task1, TotalSegmentator-CT-v2, VerSe, WORD.
        \textbf{All splits (SSL-only):} autoPET1-CT, autoPET3-CT, ToothFairy3.
        \textbf{Training subset:} CT-RATE. \\
        \addlinespace[3pt]
        MRI & 3D$\to$2D & 11 &
        \textbf{Train split:} AMOS22-MRI, ATLAS, CHAOS-MRI,
        MSD-Prostate, PI-CAI, PROMISE12.
        \textbf{All splits (SSL-only):} PROMIS, Prostate158,
        TotalSegmentatorMRI-v2.
        \textbf{Private (SSL-only):} Prostate MRI.
        \textbf{Training subset:} MR-RATE. \\
        \midrule
        \multicolumn{4}{l}{\textbf{Downstream Evaluation Benchmarks (Official Splits, Zero Supervised Train--Test Patient Overlap)}} \\
        \midrule
        X-ray & 2D & 2,113 / 22,433 & COVID-19 infection segmentation (QaTa-COV19 official test set, 2,113 images) and 14-finding multi-label classification (ChestMNIST official test set, 22,433 images; 11,219 val). \\
        Ultrasound & 2D & 542 / 1,875 & Pooled breast lesion segmentation across 5 sources (BUSI, BUID, BUS-BRA, BUSUC, UDIAT; 542 val images) and breast malignancy classification (BUS-BRA official 5-fold patient-disjoint CV; 1,875 images, 1,064 patients). \\
        CT & 3D & 100 / 240 & Multi-organ abdominal segmentation (AMOS22-CT, 16 segmentation targets, 100 scans) and whole-body segmentation (TotalSegmentator~v2, 24 structures, 240 scans), following SAT-DS splits. \\
        MRI & 3D & 299 / 100 & Prostate zonal segmentation (PI-CAI: 299 scans, 295 patients; T2W, ADC, HBV/DWI) and cardiac segmentation (ACDC, SAT-DS 4-class validation split, 100 volumes / 50 patients). \\
        \bottomrule
    \end{tabular}
    \caption{Complete inventory of the 65 pretraining datasets across four broad clinical modalities (top) and the eight downstream benchmarks used in the main paper (bottom). Volumetric CT and MRI datasets are sampled as 2D slices during SSL and evaluated via frozen slice-stacking during 3D probing.}
    \label{tab:appendix_datasets}
\end{table*}

%% file: tables/appendices/overlap_sensitivity.tex
\begin{table*}[t]
  \centering
  \small
  \setlength{\tabcolsep}{3pt}
  \renewcommand{\arraystretch}{1.06}
  \begin{tabular}{llccc}
    \toprule
    Suite & Model / Variant & BreastUS-Clean (Dice) & MontShen-Lung (Dice) & ChestMNIST-Clean (AUROC) \\
    \midrule
    \multirow{5}{*}{Table~\ref{tab:main_results} (2D)}
    & {\color{gray} \textit{DINOv3 (Full Fine-Tuning)}} & {\color{gray} \textit{86.75}} & {\color{gray} \textit{95.50}} & {\color{gray} \textit{84.47}} \\
    & Unadapted DINOv3 & 74.81 & 94.55 & 77.02 \\
    & DINOv3 Recipe (Joint) & 79.06 & 94.96 & \textbf{80.64} \\
    & PAVE-Dense (B1) & \underline{81.02} & \underline{95.08} & 80.35 \\
    & \textbf{PAVE-MoE (B6, Ours)} & \textbf{82.53} & \textbf{95.11} & \underline{80.55} \\
    \midrule
    \multirow{7}{*}{Table~\ref{tab:ablation_arch} (Single)}
    & A0: DINOv3 Recipe & 80.69 & 94.83 & 76.62 \\
    & A1 (In-encoder \texttt{[MASK]}, 0L) & 81.62 & \underline{95.01} & \underline{80.21} \\
    & A2 (In-encoder + Masked Align) & 81.65 & \underline{95.01} & \textbf{80.36} \\
    & A3 (Token drop + predictor) & 80.87 & 94.99 & 79.91 \\
    & A4 (Token drop + Masked Align) & \underline{81.96} & 94.99 & 80.16 \\
    & A5 (No masking + Full Align) & 80.36 & 94.90 & 80.02 \\
    & \textbf{A6 (PAVE, Full Align)} & \textbf{82.26} & \textbf{95.02} & 80.16 \\
    \midrule
    \multirow{6}{*}{Table~\ref{tab:ablation_moe} (Joint)}
    & B1 (PAVE-Dense, 85.6M) & 81.02 & 95.08 & 80.35 \\
    & B2 (PAVE-Wide, 178.9M) & 81.14 & \underline{95.09} & 80.34 \\
    & B3 (MoE, \texttt{M/M/M}) & 82.09 & \underline{95.09} & 80.47 \\
    & B4 (MoE, \texttt{T/T/T}) & 81.44 & 95.07 & 80.42 \\
    & B5 (MoE, \texttt{M+T/M+T/M+T}) & \underline{82.17} & 95.07 & \underline{80.50} \\
    & \textbf{B6 (PAVE-MoE, \texttt{M/M+T/T})} & \textbf{82.53} & \textbf{95.11} & \textbf{80.55} \\
    \bottomrule
  \end{tabular}
  \caption{\textbf{Robustness to cross-cohort overlap on 2D benchmarks (\%).} Among the evaluated frozen encoders, \textbf{PAVE-MoE} achieves the highest Dice on both BreastUS-Clean ($n{=}297$, comprising $152$ validation and $145$ held-out test images) and MontShen-Lung ($141$ external chest radiographs). We report macro-AUROC on the $17{,}504$ test images in ChestMNIST-Clean.}
  \label{tab:appendix_clean_counterfactual}
\end{table*}